\documentclass[11pt,twoside,openright]{book}
\newif\ifPrintLayout
\PrintLayoutfalse
\newif\ifAfourPaper
\AfourPaperfalse
\newif\ifMonochrome
\Monochromefalse
\newif\ifIncludePapers
\IncludePaperstrue
\newif\ifIncludeOptionalFrontmatter
\IncludeOptionalFrontmattertrue
\newif\ifShowDraftNotes
\ShowDraftNotesfalse

\newcommand{\ThesisPreviewChapter}{}
\newcommand{\ThesisPreviewOpening}{}

\ifdefined\PrintEdition\PrintLayouttrue\fi
\ifdefined\AfourEdition\AfourPapertrue\fi
\ifdefined\MonoEdition\Monochrometrue\fi
\ifdefined\ManuscriptEdition\IncludePaperstrue\fi

\newcommand{\ThesisTitle}{Models and Their Worlds}
\newcommand{\ThesisCoverTitle}{Models\hspace{.22em}and\\[-2mm]{\itshape\color{accent}Their\hspace{.22em}Worlds}}
\newcommand{\ThesisSubtitle}{Representation, Generation,\\and Biological Discovery}
\newcommand{\ThesisSubtitlePlain}{Representation, Generation, and Biological Discovery}
\newcommand{\ThesisAuthor}{Andreas Bjerregaard}
\newcommand{\ThesisUniversity}{University of Copenhagen}
\newcommand{\ThesisDepartment}{Department of Computer Science}
\newcommand{\ThesisDegree}{PhD thesis}
\newcommand{\ThesisDate}{November 2026}
\newcommand{\ThesisPrincipalSupervisor}{Anders Krogh}
\newcommand{\ThesisSupervisors}{Wouter Boomsma, Søren Hauberg, Ole Winther}
\newcommand{\ThesisAccent}{9D293E}

\providecommand{\ThesisCoverVariant}{cover}
\usepackage{structure}
\newif\ifThesisChapterPreview
\newif\ifThesisPaperOpeningPreview
\providecommand{\ThesisPreviewOpening}{}
\ifXeTeX
 \ifdefempty{\ThesisPreviewChapter}{}{\ThesisChapterPreviewtrue}
 \ifdefempty{\ThesisPreviewOpening}{}{\ThesisChapterPreviewtrue}
\fi

\newif\ifThesisPreviewFirst
\newcommand{\RenderThesisPreviewChapter}[1]{%
 \ifcsdef{ThesisPreviewNumber@#1}{%
  \clearpage
  \setcounter{chapter}{\numexpr\csuse{ThesisPreviewNumber@#1}-1\relax}%
  \ifThesisPreviewFirst
   \setcounter{page}{\csuse{ThesisPreviewPage@#1}}%
   \ThesisPreviewFirstfalse
  \fi
  \setcounter{part}{\csuse{ThesisPreviewPart@#1}}%
  \edef\CurrentPartTitle{\csuse{ThesisPreviewPartTitle@#1}}%
  \ifnum\value{part}>0\relax
   \xdef\CurrentPartNumber{\Alph{part}}%
  \else
   \gdef\CurrentPartNumber{}%
  \fi
  \input{#1}%
 }{%
  \PackageError{chapter-preview}{Unknown chapter: #1}%
   {Choose chapters listed in main.tex or clear ThesisPreviewChapter in config.tex.}%
 }}
\newcommand{\RenderThesisChapterPreview}{%
 \ifdefempty{\ThesisPreviewOpening}{%
 \mainmatter
 \InputIfFileExists{tools/chapter-preview-references.tex}{}{%
  \PackageError{chapter-preview}{Missing full-thesis reference snapshot}%
   {Run latexmk main.tex once, then compile again.}}%
 \ThesisPreviewFirsttrue
 \edef\ThesisPreviewInputList{%
  \noexpand\forcsvlist{\noexpand\input{}}{\ThesisPreviewChapter}}%
 \ThesisPreviewInputList
 }{%
  \mainmatter
  \ThesisPaperOpeningPreviewtrue
  \input{\ThesisPreviewOpening}%
 }}

\begin{document}
\ifThesisChapterPreview
 \RenderThesisChapterPreview
\else
\pagenumbering{Alph}\hypersetup{pageanchor=false}\thispagestyle{empty}
 \begin{tikzpicture}[remember picture,overlay]
  \fill[stock] (current page.south west) rectangle (current page.north east);
  \ifcsdef{ThesisCoverVariant}{%
\node[anchor=north east,inner sep=0] at
 ([xshift=155.1957mm,yshift=-17mm]current page.north west)
 {\color{accent}\Label{\ThesisAuthor}};
\coordinate (cover-title-origin) at ([yshift=-20mm]current page.north west);
\node[anchor=north east,inner sep=0] at
 ([xshift=156mm,yshift=-49mm]cover-title-origin)
 {\displayfont\fontsize{86}{86}\selectfont Models};
\node[anchor=north,inner sep=0] at
 ([xshift=88mm,yshift=-85mm]cover-title-origin)
 {\displayfont\itshape\fontsize{25}{28}\selectfont
 and\hspace{.22em}Their};
\node[anchor=north west,inner sep=0] (cover-worlds) at
 ([xshift=17mm,yshift=-100mm]cover-title-origin)
 {\displayfont\itshape\color{accent}\fontsize{94}{94}\selectfont Worlds};
\ifMonochrome\else
 \node[anchor=south west,inner sep=0,outer sep=0] at
  ([xshift={.5\pgflinewidth-2bp},yshift=-27.907348bp]cover-worlds.base west)
  {\includegraphics[width=265.65483bp]{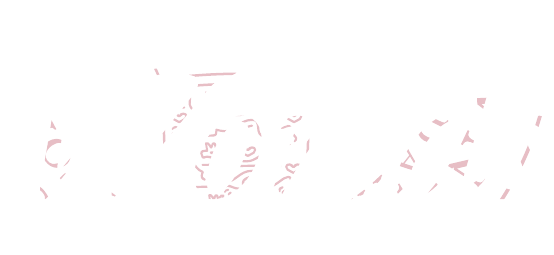}};
\fi
\node[anchor=north west,inner sep=0,text width=110mm] at
 ([xshift=22.5mm,yshift=-136mm]cover-title-origin)
 {\fontsize{15}{20}\selectfont
 \addfontfeatures{Letters=SmallCaps,LetterSpace=2.5}\raggedright
 \spaceskip=0pt\xspaceskip=0pt
 representation, generation, and\\biological discovery\par};
\begin{scope}[overlay=false,transparency group,opacity=0.80]
\node[anchor=south west,inner sep=0,outer sep=0] at
 ([xshift=20mm,yshift=-224.95mm]current page.north west)
 {\includegraphics[height=5.5mm]{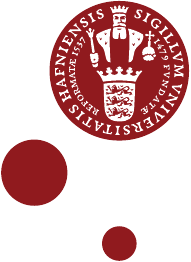}};
\definecolor{coverUniversityRed}{RGB}{144,26,30}
\draw[draw=coverUniversityRed,draw opacity=0.8125,line width=0.10pt,line cap=butt]
 ([xshift=20mm,yshift=-224.564681mm]current page.north west)
 -- ++(31.7147mm,0);
\end{scope}
\pgfresetboundingbox
\node[anchor=base west,inner sep=0pt,outer sep=0pt] at
 ([xshift=19.85390mm,yshift=-228.08444mm]current page.north west)
 {\color{accent}\MicroLabel{\ThesisUniversity}};
\node[anchor=base west,inner sep=0pt,outer sep=0pt] at
 ([xshift=19.95970mm,yshift=-232.01584mm]current page.north west)
 {\displayfont\fontsize{9}{11}\selectfont\spaceskip=0pt\xspaceskip=0pt
  \color{ink!87!stock}{\fontsize{8.25}{11}\selectfont\ThesisDegree}%
  \kern.25em{\itshape submitted to}};
\node[anchor=base west,inner sep=0pt,outer sep=0pt] at
 ([xshift=19.95970mm,yshift=-235.66942mm]current page.north west)
 {\displayfont\fontsize{9}{11}\selectfont\spaceskip=0pt\xspaceskip=0pt
  \color{ink!87!stock}\itshape the Faculty of Science};
  }{%
  \node[anchor=north west,inner sep=0] at
   ([xshift=.115\paperwidth,yshift=-.066\paperheight]current page.north west)
   {\color{accent}\Label{\ThesisAuthor}};
  \node[anchor=north west,inner sep=0,text width=.80\paperwidth]
   (cover-title) at
   ([xshift=.115\paperwidth,yshift=-.151\paperheight]current page.north west)
   {\displayfont\fontsize{50}{53}\selectfont\raggedright
    \spaceskip=0pt\xspaceskip=0pt\ThesisCoverTitle\par};
  \node[anchor=north west,inner sep=0,text width=.75\paperwidth] at
   ([yshift=-9mm]cover-title.south west)
   {\fontsize{15.5}{20}\selectfont\raggedright
    \spaceskip=0pt\xspaceskip=0pt\ThesisSubtitle\par};
  \node[anchor=center,inner sep=0] at
   ([xshift=.32\paperwidth,yshift=-.591\paperheight]current page.north west)
   {\resizebox{.49\paperwidth}{!}{\begin{tikzpicture}[x=1mm,y=1mm,line cap=round,line join=round]
\path[use as bounding box] (-14,-8) rectangle (142,132);
\begin{scope}[cm={1.26,0,0,1.26,(30.04,85.84)},part geometry placement/.try,transform shape]
\input{figures/part-geometry}
\begin{scope}[cm={.9,0.035,-.5,0.75,(28,4.0)}]
\node[transform shape,anchor=base west,inner sep=0pt,text=ink!86!stock,font=\fontsize{12.5}{14}\selectfont\scshape\addfontfeatures{LetterSpace=4}] at (0,0) {geometry};
\end{scope}
\end{scope}
\begin{scope}[cm={1.26,0,0,1.26,(6.039999999999999,45.14)},part context placement/.try,transform shape]
\begin{scope}[line cap=round,line join=round]
\path[draw=ink!11!stock,line width=.23pt,dash pattern=on .65pt off 1.3pt] (34.350,5.286) -- (22.850,18.626);
\path[draw=ink!11!stock,line width=.23pt,dash pattern=on .65pt off 1.3pt] (66.750,9.246) -- (55.250,22.586);
\path[fill=accent!9!stock,draw=none] (39.950,2.252) -- (66.950,5.552) -- (63.850,9.148) -- (36.850,5.848) -- cycle;
\path[draw=ink!20!stock,line width=.28pt] (10.160,15.344) -- (70.640,22.736);
\path[fill=accent!5!stock,draw=ink!34!stock,line width=0.31pt] (12.045,14.196) -- (16.905,14.790) -- (14.755,17.284) -- (9.895,16.690) -- cycle;
\node[anchor=center,inner sep=0pt,text=ink!84!stock,font=\fontsize{8.0}{9}\selectfont] at (13.400,15.740) {A};
\path[fill=accent!5!stock,draw=ink!34!stock,line width=0.31pt] (17.445,14.856) -- (22.305,15.450) -- (20.155,17.944) -- (15.295,17.350) -- cycle;
\node[anchor=center,inner sep=0pt,text=ink!84!stock,font=\fontsize{8.0}{9}\selectfont] at (18.800,16.400) {C};
\path[draw=ink!43!stock,line width=.45pt] (23.165,16.933) -- (25.235,17.186);
\path[fill=accent!5!stock,draw=ink!34!stock,line width=0.31pt] (28.245,16.176) -- (33.105,16.770) -- (30.955,19.264) -- (26.095,18.670) -- cycle;
\node[anchor=center,inner sep=0pt,text=ink!84!stock,font=\fontsize{8.0}{9}\selectfont] at (29.600,17.720) {G};
\path[fill=accent!5!stock,draw=ink!34!stock,line width=0.31pt] (33.645,16.836) -- (38.505,17.430) -- (36.355,19.924) -- (31.495,19.330) -- cycle;
\node[anchor=center,inner sep=0pt,text=ink!84!stock,font=\fontsize{8.0}{9}\selectfont] at (35.000,18.380) {T};
\path[fill=accent!5!stock,draw=ink!34!stock,line width=0.31pt] (39.045,17.496) -- (43.905,18.090) -- (41.755,20.584) -- (36.895,19.990) -- cycle;
\node[anchor=center,inner sep=0pt,text=ink!84!stock,font=\fontsize{8.0}{9}\selectfont] at (40.400,19.040) {A};
\path[fill=accent!5!stock,draw=ink!34!stock,line width=0.31pt] (44.445,18.156) -- (49.305,18.750) -- (47.155,21.244) -- (42.295,20.650) -- cycle;
\node[anchor=center,inner sep=0pt,text=ink!84!stock,font=\fontsize{8.0}{9}\selectfont] at (45.800,19.700) {C};
\path[fill=accent!5!stock,draw=ink!34!stock,line width=0.31pt] (49.845,18.816) -- (54.705,19.410) -- (52.555,21.904) -- (47.695,21.310) -- cycle;
\node[anchor=center,inner sep=0pt,text=ink!84!stock,font=\fontsize{8.0}{9}\selectfont] at (51.200,20.360) {G};
\path[draw=ink!43!stock,line width=.45pt] (55.565,20.893) -- (57.635,21.146);
\path[fill=accent!5!stock,draw=ink!34!stock,line width=0.31pt] (60.645,20.136) -- (65.505,20.730) -- (63.355,23.224) -- (58.495,22.630) -- cycle;
\node[anchor=center,inner sep=0pt,text=ink!84!stock,font=\fontsize{8.0}{9}\selectfont] at (62.000,21.680) {T};
\path[fill=accent!5!stock,draw=ink!34!stock,line width=0.31pt] (66.045,20.796) -- (70.905,21.390) -- (68.755,23.884) -- (63.895,23.290) -- cycle;
\node[anchor=center,inner sep=0pt,text=ink!84!stock,font=\fontsize{8.0}{9}\selectfont] at (67.400,22.340) {A};
\path[draw=ink!20!stock,line width=.28pt] (15.660,8.964) -- (76.140,16.356);
\path[fill=accent!5!stock,draw=ink!34!stock,line width=0.31pt] (17.545,7.816) -- (22.405,8.410) -- (20.255,10.904) -- (15.395,10.310) -- cycle;
\node[anchor=center,inner sep=0pt,text=ink!84!stock,font=\fontsize{8.0}{9}\selectfont] at (18.900,9.360) {A};
\path[fill=accent!5!stock,draw=ink!34!stock,line width=0.31pt] (22.945,8.476) -- (27.805,9.070) -- (25.655,11.564) -- (20.795,10.970) -- cycle;
\node[anchor=center,inner sep=0pt,text=ink!84!stock,font=\fontsize{8.0}{9}\selectfont] at (24.300,10.020) {T};
\path[fill=accent!5!stock,draw=ink!34!stock,line width=0.31pt] (28.345,9.136) -- (33.205,9.730) -- (31.055,12.224) -- (26.195,11.630) -- cycle;
\node[anchor=center,inner sep=0pt,text=ink!84!stock,font=\fontsize{8.0}{9}\selectfont] at (29.700,10.680) {C};
\path[fill=accent!5!stock,draw=ink!34!stock,line width=0.31pt] (33.745,9.796) -- (38.605,10.390) -- (36.455,12.884) -- (31.595,12.290) -- cycle;
\node[anchor=center,inner sep=0pt,text=ink!84!stock,font=\fontsize{8.0}{9}\selectfont] at (35.100,11.340) {G};
\path[draw=ink!43!stock,line width=.45pt] (39.465,11.873) -- (41.535,12.127);
\path[fill=accent!5!stock,draw=ink!34!stock,line width=0.31pt] (44.545,11.116) -- (49.405,11.710) -- (47.255,14.204) -- (42.395,13.610) -- cycle;
\node[anchor=center,inner sep=0pt,text=ink!84!stock,font=\fontsize{8.0}{9}\selectfont] at (45.900,12.660) {A};
\path[fill=accent!5!stock,draw=ink!34!stock,line width=0.31pt] (49.945,11.776) -- (54.805,12.370) -- (52.655,14.864) -- (47.795,14.270) -- cycle;
\node[anchor=center,inner sep=0pt,text=ink!84!stock,font=\fontsize{8.0}{9}\selectfont] at (51.300,13.320) {C};
\path[fill=accent!5!stock,draw=ink!34!stock,line width=0.31pt] (55.345,12.436) -- (60.205,13.030) -- (58.055,15.524) -- (53.195,14.930) -- cycle;
\node[anchor=center,inner sep=0pt,text=ink!84!stock,font=\fontsize{8.0}{9}\selectfont] at (56.700,13.980) {G};
\path[fill=accent!5!stock,draw=ink!34!stock,line width=0.31pt] (60.745,13.096) -- (65.605,13.690) -- (63.455,16.184) -- (58.595,15.590) -- cycle;
\node[anchor=center,inner sep=0pt,text=ink!84!stock,font=\fontsize{8.0}{9}\selectfont] at (62.100,14.640) {T};
\path[fill=accent!5!stock,draw=ink!34!stock,line width=0.31pt] (66.145,13.756) -- (71.005,14.350) -- (68.855,16.844) -- (63.995,16.250) -- cycle;
\node[anchor=center,inner sep=0pt,text=ink!84!stock,font=\fontsize{8.0}{9}\selectfont] at (67.500,15.300) {T};
\path[fill=accent!5!stock,draw=ink!34!stock,line width=0.31pt] (71.545,14.416) -- (76.405,15.010) -- (74.255,17.504) -- (69.395,16.910) -- cycle;
\node[anchor=center,inner sep=0pt,text=ink!84!stock,font=\fontsize{8.0}{9}\selectfont] at (72.900,15.960) {A};
\path[draw=ink!20!stock,line width=.28pt] (21.660,2.004) -- (82.140,9.396);
\path[fill=ink!4!stock,draw=ink!29!stock,line width=0.31pt] (23.545,0.856) -- (28.405,1.450) -- (26.255,3.944) -- (21.395,3.350) -- cycle;
\node[anchor=center,inner sep=0pt,text=ink!88!stock,font=\fontsize{8.0}{9}\selectfont] at (24.900,2.400) {A};
\path[fill=ink!4!stock,draw=ink!29!stock,line width=0.31pt] (28.945,1.516) -- (33.805,2.110) -- (31.655,4.604) -- (26.795,4.010) -- cycle;
\node[anchor=center,inner sep=0pt,text=ink!88!stock,font=\fontsize{8.0}{9}\selectfont] at (30.300,3.060) {T};
\path[fill=ink!4!stock,draw=ink!29!stock,line width=0.31pt] (34.345,2.176) -- (39.205,2.770) -- (37.055,5.264) -- (32.195,4.670) -- cycle;
\node[anchor=center,inner sep=0pt,text=ink!88!stock,font=\fontsize{8.0}{9}\selectfont] at (35.700,3.720) {C};
\path[fill=accent!13!stock,draw=accent!36!stock,line width=0.34pt] (39.745,2.836) -- (44.605,3.430) -- (42.455,5.924) -- (37.595,5.330) -- cycle;
\node[anchor=center,inner sep=0pt,text=accent!86!ink,font=\fontsize{8.0}{9}\selectfont] at (41.100,4.380) {G};
\path[fill=accent!13!stock,draw=accent!36!stock,line width=0.34pt] (45.145,3.496) -- (50.005,4.090) -- (47.855,6.584) -- (42.995,5.990) -- cycle;
\node[anchor=center,inner sep=0pt,text=accent!86!ink,font=\fontsize{8.0}{9}\selectfont] at (46.500,5.040) {T};
\path[fill=stock,draw=accent,line width=0.78pt] (50.545,4.156) -- (55.405,4.750) -- (53.255,7.244) -- (48.395,6.650) -- cycle;
\node[anchor=center,inner sep=0pt,text=accent,font=\fontsize{8.2}{9}\selectfont] at (51.900,5.700) {?};
\path[fill=accent!13!stock,draw=accent!36!stock,line width=0.34pt] (55.945,4.816) -- (60.805,5.410) -- (58.655,7.904) -- (53.795,7.310) -- cycle;
\node[anchor=center,inner sep=0pt,text=accent!86!ink,font=\fontsize{8.0}{9}\selectfont] at (57.300,6.360) {C};
\path[fill=accent!13!stock,draw=accent!36!stock,line width=0.34pt] (61.345,5.476) -- (66.205,6.070) -- (64.055,8.564) -- (59.195,7.970) -- cycle;
\node[anchor=center,inner sep=0pt,text=accent!86!ink,font=\fontsize{8.0}{9}\selectfont] at (62.700,7.020) {G};
\path[fill=ink!4!stock,draw=ink!29!stock,line width=0.31pt] (66.745,6.136) -- (71.605,6.730) -- (69.455,9.224) -- (64.595,8.630) -- cycle;
\node[anchor=center,inner sep=0pt,text=ink!88!stock,font=\fontsize{8.0}{9}\selectfont] at (68.100,7.680) {T};
\path[fill=ink!4!stock,draw=ink!29!stock,line width=0.31pt] (72.145,6.796) -- (77.005,7.390) -- (74.855,9.884) -- (69.995,9.290) -- cycle;
\node[anchor=center,inner sep=0pt,text=ink!88!stock,font=\fontsize{8.0}{9}\selectfont] at (73.500,8.340) {T};
\path[fill=ink!4!stock,draw=ink!29!stock,line width=0.31pt] (77.545,7.456) -- (82.405,8.050) -- (80.255,10.544) -- (75.395,9.950) -- cycle;
\node[anchor=center,inner sep=0pt,text=ink!88!stock,font=\fontsize{8.0}{9}\selectfont] at (78.900,9.000) {A};
\path[draw=ink!43!stock,line width=.35pt] (16.070,7.219) -- (14.540,7.032) -- (6.240,16.660) -- (7.770,16.847);
\node[anchor=south,rotate=-49,inner sep=.15mm,text=ink!80!stock,font=\fontsize{7.7}{9}\selectfont] at (7.330,11.472) {retrieved};
\path[draw=accent!65!stock,line width=.4pt] (41.150,2.014) -- (41.700,1.376) -- (66.900,4.456) -- (66.350,5.094);
\node[anchor=north,rotate=7,inner sep=.45mm,text=ink!80!stock,font=\fontsize{7.7}{9}\selectfont] at (54.750,2.394) {local};
\end{scope}

\begin{scope}[cm={.9,0.11,-.5,0.58,(26.6,-2.5)}]
\node[transform shape,anchor=base west,inner sep=0pt,text=ink!86!stock,font=\fontsize{12.5}{14}\selectfont\scshape\addfontfeatures{LetterSpace=4}] at (0,0) {context};
\end{scope}
\end{scope}
\begin{scope}[cm={1.26,0,0,1.26,(-26.48,0.13999999999999968)},part dependence placement/.try,transform shape]
\input{figures/part-dependence}
\begin{scope}[cm={.9,0.11,-.5,0.58,(33.8,-2)}]
\node[transform shape,anchor=base west,inner sep=0pt,text=ink!86!stock,font=\fontsize{12.5}{14}\selectfont\scshape\addfontfeatures{LetterSpace=4}] at (0,0) {dependence};
\end{scope}
\end{scope}
\end{tikzpicture}
}};
  \node[anchor=center,inner sep=0] at
   ([xshift=.68\paperwidth,yshift=-.723\paperheight]current page.north west)
   {\resizebox{.49\paperwidth}{!}{\input{figures/part-instruments}}};
  \node[anchor=west,inner sep=0] at
   ([xshift=.11\paperwidth,yshift=-.673\paperheight]current page.north west)
   {{\displayfont\color{accent}\fontsize{11}{13}\selectfont Side A}};
  \node[anchor=east,inner sep=0] at
   ([xshift=.895\paperwidth,yshift=-.816\paperheight]current page.north west)
   {{\displayfont\color{accent}\fontsize{11}{13}\selectfont Side B}};
  \node[anchor=north west,inner sep=0,text width=.7\paperwidth] at
   ([xshift=.115\paperwidth,yshift=-.904\paperheight]current page.north west)
   {\color{accent}\MicroLabel{\ThesisUniversity}\par\vspace{1.8mm}
    \color{ink}\sffamily\fontsize{8.5}{10}\selectfont\ThesisDegree};
  }%
 \end{tikzpicture}\null\clearpage
 \ifPrintLayout\thispagestyle{empty}\null\clearpage\fi
 \hypersetup{pageanchor=true}
\frontmatter
\thispagestyle{empty}
\begingroup
\setlength{\parindent}{0pt}
\raggedright
\noindent\begin{tikzpicture}[remember picture,overlay]
 \node[inner sep=0] at (current page.east)
  {\includegraphics[width=.84\paperwidth]{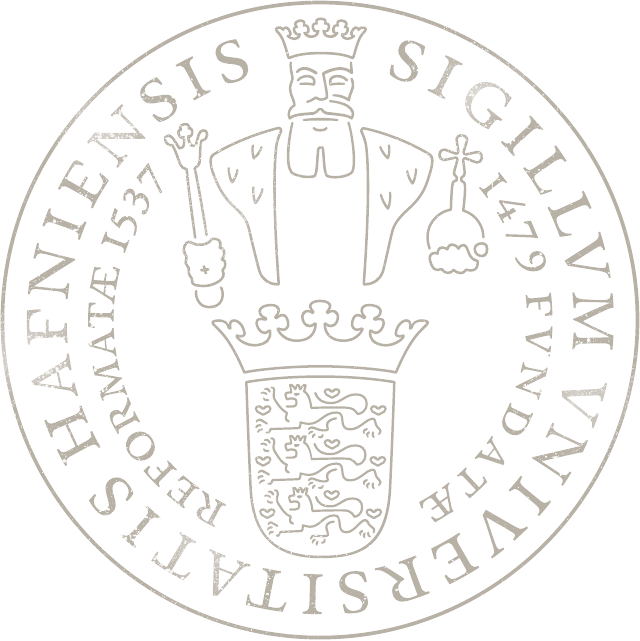}};
\end{tikzpicture}%
\textcolor{accent}{\Label{\ThesisUniversity}}\par
\vspace{2mm}
\noindent{\sffamily\small\ThesisDepartment\par}
\vspace*{29.5mm}
\noindent\hspace*{-2.31mm}\scalebox{.42}{%
 \begin{tikzpicture}
  \node[anchor=north east,inner sep=0] at (156mm,-49mm)
   {\displayfont\fontsize{86}{86}\selectfont Models};
  \node[anchor=north,inner sep=0] at (88mm,-85mm)
   {\displayfont\itshape\fontsize{25}{28}\selectfont
    and\hspace{.22em}Their};
  \node[anchor=north west,inner sep=0] at (17mm,-100mm)
   {\displayfont\itshape\fontsize{94}{94}\selectfont Worlds};
 \end{tikzpicture}}\par
\vspace{4.5mm}
\begin{minipage}{60mm}
 \raggedright\color{muted}\linespread{1}\fontsize{9}{12.5}\selectfont
 \addfontfeatures{Letters=SmallCaps,LetterSpace=2}
 \spaceskip=0pt\xspaceskip=0pt
 representation, generation, and\\biological discovery\par
\end{minipage}\par
\vspace{14mm}
{\fontsize{12}{15}\selectfont\ThesisAuthor\par}
\vfill
{\sffamily\small\ThesisDegree\par\ThesisDate\par}
\endgroup
\clearpage
\thispagestyle{empty}
\vspace*{\fill}
\begingroup
\small
\setlength{\parindent}{0pt}
{\color{muted}\textit{Publication details}\par}
\ThesisDegree, \ThesisDate\par
\ThesisDepartment\par
Faculty of Science, \ThesisUniversity\par
\ifdefempty{\ThesisPrincipalSupervisor}{}{%
 \vspace{4mm}
 {\color{muted}\textit{Principal supervisor}\par}
 \ThesisPrincipalSupervisor\par}
\vspace{4mm}
{\color{muted}\textit{Co-supervisors}\par}
\ThesisSupervisors\par
\endgroup
\clearpage

\ifIncludeOptionalFrontmatter
 \cleardoublepage
\thispagestyle{quiet}
\markboth{}{}
\begingroup
\linespread{1}\fontsize{10.5}{13.6}\selectfont
\setlength{\parindent}{0pt}
\setlength{\parskip}{4pt}
{\fontsize{10}{12}\selectfont\color{muted}%
 \addfontfeatures{Letters=SmallCaps,LetterSpace=5}%
 acknowledgements\par}
\vspace{3mm}

The world is changing. This thesis was written exactly on a tipping point: after research has gotten much faster, but before it is highly automatic. Were my PhD to start today, the process would have been so much different.

That is why I'm happy to say that this thesis was shaped by many. In the future, research may become more solitary, with students mainly relying on their seemingly always-on, always-correct, and instant machine intelligence.

So it makes me happy to say that some of you gave me ideas. Some gave me feedback. Some gave me time, patience, perspective, coffee, or a reason for closing the laptop and looking elsewhere for a while. All of it has found its way into these pages somehow.

To my supervisor: thank you for being an incredible person and giving enough room to let me figure things out.  

To my colleagues and collaborators: thank you for making it feel less like a solitary pursuit and more like a long conversation which we have together.

To my friends, family, and my dearest: thank you for the dinners, distractions, humour, patience, and for being a steady presence throughout the years. Thank you, too, for reminding me that there's always a world beyond the work. 

To NNF through MLLS, and HeaDS: thanks for funding me and enabling numerous collaborations, and thanks everyone involved for providing me a warm and friendly place to work.  

For all of it, I am grateful.
\par
\endgroup
\clearpage

\fi
\cleardoublepage
\thispagestyle{quiet}
\markboth{Abstract}{Abstract}
\phantomsection
\addcontentsline{toc}{chapter}{Abstract}
\begingroup
\newcommand{\ThesisBilingualAbstract}{}
\linespread{1}\fontsize{10.5}{13.8}\selectfont
\setlength{\parindent}{0pt}
\setlength{\parskip}{3pt}
\hyphenpenalty=500
\exhyphenpenalty=500
\newcommand{\AbstractHeading}[1]{%
 \noindent{\displayfont\fontsize{15}{18}\selectfont\color{ink}%
  #1\par}%
 \vspace{2.5mm}}
\begin{adjustwidth*}{0pt}{-23mm}
\AbstractHeading{Abstract}

\noindent
When we fit a model to data, we build a mathematical world: a space of
possible observations and the relationships between them. This thesis is
about both building such worlds and using them to study biology.

The first part concerns how models represent and generate data. Because
latent geometry shapes the patterns a model can express, we develop a
method for learning representations directly on chosen manifolds. For
genomic sequences, we design attention mechanisms that let long DNA
queries draw on aligned relatives across species. For discrete diffusion
language models, we learn a lightweight joint distribution over missing
tokens so parallel generation stays coherent in fewer steps, giving
nearly a twofold speedup in practice.

The second part uses trained models as scientific instruments. Following
decoder gradients lets us trace gene-expression changes across cell
states, embryonic development, and cancer survival risk, and we test
whether the risk-linked genes hold up in independent patient cohorts.
Finally, we benchmark genomic models on DNA design and find that accurate
average predictions can mask weak performance on the cell-type
differences and genetic interactions that design requires.
\par\nobreak\vspace{3mm}
\noindent\makebox[\linewidth][c]{%
 \begin{tikzpicture}[x=1mm,y=1mm,baseline=0pt,line cap=round]
  \useasboundingbox (-48,-2) rectangle (48,2);
  \begin{scope}[xscale=-1]
   \draw[muted!68!white,line width=.27pt]
    (-45,0) .. controls (-39.5,0) and (-37.8,1.65) .. (-34.2,1.65)
    .. controls (-30.4,1.65) and (-28.3,-1.65) .. (-32,-1.65)
    .. controls (-34.8,-1.65) and (-32.1,.38) .. (-27.2,.38)
    .. controls (-23,.38) and (-20.6,-.38) .. (-15.5,-.38)
    .. controls (-8,-.38) and (0,0) .. (8,0) -- (45,0);
   \fill[muted!68!white]
    (-44,0) .. controls (-39,0) and (-37.8,1.65) .. (-34.2,1.65)
    .. controls (-36.5,1.45) and (-38.6,-.14) .. (-44,0);
   \fill[muted!68!white]
    (-28.75,.05) .. controls (-29.4,-1.05) and (-30.35,-1.65) .. (-32,-1.65)
    .. controls (-30.45,-1.42) and (-29.6,-.72) .. (-28.75,.05);
  \end{scope}
 \end{tikzpicture}}\par\nobreak
\vspace{2mm}
\ifdefined\ThesisBilingualAbstract\else
 \chapter*{Resumé}
 \thispagestyle{quiet}
\fi
\begin{otherlanguage}{danish}

\ifdefined\ThesisBilingualAbstract
 \AbstractHeading{Abstrakt}\noindent
\fi%
Når vi træner en model på data, skaber vi en matematisk verden: et rum
af mulige observationer og sammenhængene mellem dem. Denne afhandling
handler både om at bygge sådanne verdener og om at bruge dem til at
studere biologi.

Første del handler om, hvordan modeller repræsenterer og genererer data.
Fordi geometrien i det latente rum former de mønstre, en model kan
udtrykke, udvikler vi en metode til at lære repræsentationer direkte på
valgte mangfoldigheder. For genomiske sekvenser udvikler vi
attention-mekanismer, der lader lange DNA-sekvenser inddrage alignede
slægtninge på tværs af arter. For sprogmodeller baseret på diskret diffusion lærer vi en effektiv fælles fordeling over manglende
tokens, så parallel generering forbliver stærk i færre trin,
hvilket i praksis giver næsten en fordobling af hastigheden.

Anden del bruger trænede modeller som videnskabelige redskaber. Ved at
følge dekodergradienter sporer vi ændringer i genekspression på tværs af
celletilstande, fosterudvikling og overlevelsesrisiko ved kræft, og vi
tester, om de risikokoblede gener holder i uafhængige patientkohorter.
Til sidst udvikler vi et benchmark for DNA-design og viser, at gode
gennemsnitlige forudsigelser kan skjule svagere forudsigelser af de
celletypespecifikke forskelle og genetiske interaktioner, som design
kræver.

\end{otherlanguage}

\end{adjustwidth*}
\endgroup
\clearpage

\begingroup
 \let\cleardoublepage\clearpage
 {\hypersetup{linkcolor=ink,linktoc=all}\tableofcontents\label{toc:thesis}}
 \thispagestyle{quiet}
 \chapter*{Publications}
\thispagestyle{quiet}
\addcontentsline{toc}{chapter}{Publications}

\PublicationGroup[Introduction]{}

\Publication[ch:introduction]{I}{Foundation Models of Protein Sequences: A Brief Overview}
 {Andreas~Bjerregaard*, Peter M\o rch Groth*, S\o ren Hauberg, Anders Krogh, and Wouter Boomsma}
 {\emph{Current Opinion in Structural Biology}, 2025}{}

\vspace{8mm}
\PublicationGroup[Side A]{The design of models}

\Publication[ch:rgd]{II}{Riemannian Generative Decoder}
 {Andreas~Bjerregaard, S\o ren Hauberg, and Anders Krogh}
 {\emph{Transactions on Machine Learning Research}, 2026}{}

\Publication[ch:ragenome]{III}{RAGenome: Scaling Retrieval-Based\\Genomic Language Models to Long Contexts}
 {Frederikke Isa Marin*, Panagiotis Antoniadis*, Dionysia Danai Brilli, Andreas~Bjerregaard,
 Rachael DeVries, Yan Li, Ole Winther, and Wouter Boomsma}
 {\emph{International Conference on Learning Representations}, 2027}{}

\Publication[ch:jodd]{IV}{Joint Discrete Diffusion}
 {Andreas~Bjerregaard and Ole Winther}
 {\emph{International Conference on Learning Representations}, 2027}{}

\clearpage\thispagestyle{quiet}
\vspace*{3mm}
\PublicationGroup[Side B]{Models as scientific instruments}

\Publication[ch:single-cell]{V}{What Do Single-Cell Models\\Already Know About Perturbations?}
 {Andreas~Bjerregaard, I\~nigo~Prada-Luengo, Vivek Das, and Anders Krogh}
 {\emph{Genes}, 2025}{}

\Publication[ch:oncodgd]{}{\textsl{OncoDGD: A General Purpose\\Deep Generative Model for Oncology}}
 {}
 {\emph{In preparation}}{}
\setlength{\PublicationEntryGap}{8mm}

\Publication[ch:bend2]{VI}{\lf{BEND~2.0}: Benchmarking the\\Capabilities Needed to Design DNA}
 {Andreas~Bjerregaard, Rachael DeVries, Dionysia Danai Brilli, Panagiotis Antoniadis,
 Yan Li, Anders Krogh, Wouter Boomsma, Ole Winther, and Frederikke Isa Marin}
 {\emph{International Conference on Learning Representations}, 2027}{}

\endgroup
\mainmatter
\chapter{Introduction}
\label{ch:introduction}
\ChapterLead{Learning from variation.}

\noindent We learn from how things vary, and from how they vary together. Across observations, some variations follow a continuous progression, while others form branches or recurring combinations. These patterns give us something to learn and something to investigate.

\medskip
\noindent Learning a model of the data lets us describe these patterns and use them to compare observations. We can represent observations as points in a space, relate movement through that space to changes in their features, and generate new observations whose features vary together. Together, they define the world a model can represent. This thesis asks how to design and train such models efficiently, and how to use the relationships they learn to investigate biological systems.

\section{Variation gives us scientific information}

In biology, variation carries information about how living systems
work. Across cells, patterns of gene expression reveal changes during development, treatment, and disease. Across biological sequences, conservation and substitutions give clues to molecular function.

Single-cell RNA sequencing (scRNA-seq) gives us an expression profile
for each measured cell: a vector of counts recording the RNA detected
from its genes \parencite{luecken2019current}. These profiles form the
rows of the count matrix in \cref{fig:intro-data}. Comparing rows tells
us which cells have similar profiles; comparing columns shows which
genes tend to vary together. We can ask, for example, which groups of
genes change together as cells mature or progress through the cell cycle.
A sample can contain cells at many stages of this process. Their
profiles are snapshots of those stages, so variation across cells
lets us study how expression changes over time.

\begin{figure}[!ht]
 \centering
\begingroup
\newlength{\introCodeUnit}
\settowidth{\introCodeUnit}{{\ttfamily\fontsize{11.5}{13.5}\selectfont m}}
\begin{tikzpicture}[x=1mm,y=1mm,
  >={Stealth[length=1.2mm,width=.8mm]},
  line cap=round,line join=round,
  font=\sffamily\fontsize{10.5}{12.5}\selectfont,text=ink,
  every node/.style={inner sep=0pt},
  data label/.style={anchor=base west},
  data mono/.style={font=\ttfamily\fontsize{11.5}{13.5}\selectfont},
  data heading/.style={anchor=base,font=\sffamily\fontsize{10.7}{12}\selectfont},
  data note/.style={anchor=base west,font=\sffamily\fontsize{9.5}{11.5}\selectfont,text=muted}]

  \definecolor{introCount}{HTML}{927D6D}
  \definecolor{introClay}{HTML}{9B7768}

  \node[data heading] at (24.7,64) {Single-cell RNA-seq};

  \begin{scope}[yshift=-7.4mm]
  \node[text=muted] at (29.65,65.2) {genes};
  \node[rotate=90,anchor=center,text=muted,font=\sffamily\fontsize{9.5}{11.5}\selectfont] at (1.4,38.25) {cells};

  \foreach \row/\values in {
    1/{7,5,6,1,0,0},
    2/{5,8,4,0,1,0},
    3/{6,4,7,1,0,1},
    4/{4,5,3,2,1,0},
    5/{3,2,4,3,2,1},
    6/{1,2,1,4,5,3},
    7/{0,1,0,6,4,7},
    8/{1,0,1,5,8,4},
    9/{0,0,1,7,5,6},
    10/{1,1,0,4,6,5}}{
    \pgfmathsetmacro{\rowY}{59.4-4.7*(\row-1)}
    \pgfmathsetmacro{\cellRadius}{1.98+.15*sin(37*\row)}
    \pgfmathsetmacro{\cellPhase}{29*\row}
    \pgfmathsetmacro{\cellAspect}{.88+.08*cos(23*\row)}
    \pgfmathsetmacro{\nucleusX}{.12*\cellRadius*cos(47*\row)}
    \pgfmathsetmacro{\nucleusY}{.12*\cellRadius*sin(31*\row)}
    \begin{scope}[shift={(5.8,\rowY)},rotate={13*sin(41*\row)}]
      \path[shade,shading=radial,inner color=white,outer color=introClay!22,
        draw=introClay!55,line width=.3pt]
        plot[domain=0:360,samples=40,smooth,variable=\angle]
         ({\cellRadius*(1+.035*cos(2*\angle+\cellPhase))*cos(\angle)},
          {\cellAspect*\cellRadius*(1+.035*sin(\angle-\cellPhase))*sin(\angle)})
         -- cycle;
      \path[shade,shading=radial,inner color=introClay!30,outer color=introClay!45]
        (\nucleusX,\nucleusY) ellipse ({.32*\cellRadius} and {.27*\cellRadius});
    \end{scope}
    \foreach \countValue [count=\col] in \values{
      \pgfmathsetmacro{\columnX}{14.4+6.1*(\col-1)}
      \pgfmathsetmacro{\countShade}{6.3*\countValue}
      \fill[introCount!\countShade]
        ({\columnX-2.7},{\rowY-2.05}) rectangle
        ({\columnX+2.7},{\rowY+2.05});
      \node at (\columnX,\rowY) {\countValue};
    }
  }
  \end{scope}

  \node[data heading] at (82.3,64) {DNA};
  \begin{scope}[shift={(54.6,44.4)},scale=1.22,shift={(-62.8,-69.75)},transform shape]
    \colorlet{ink}{ink!80!introClay}
    \input{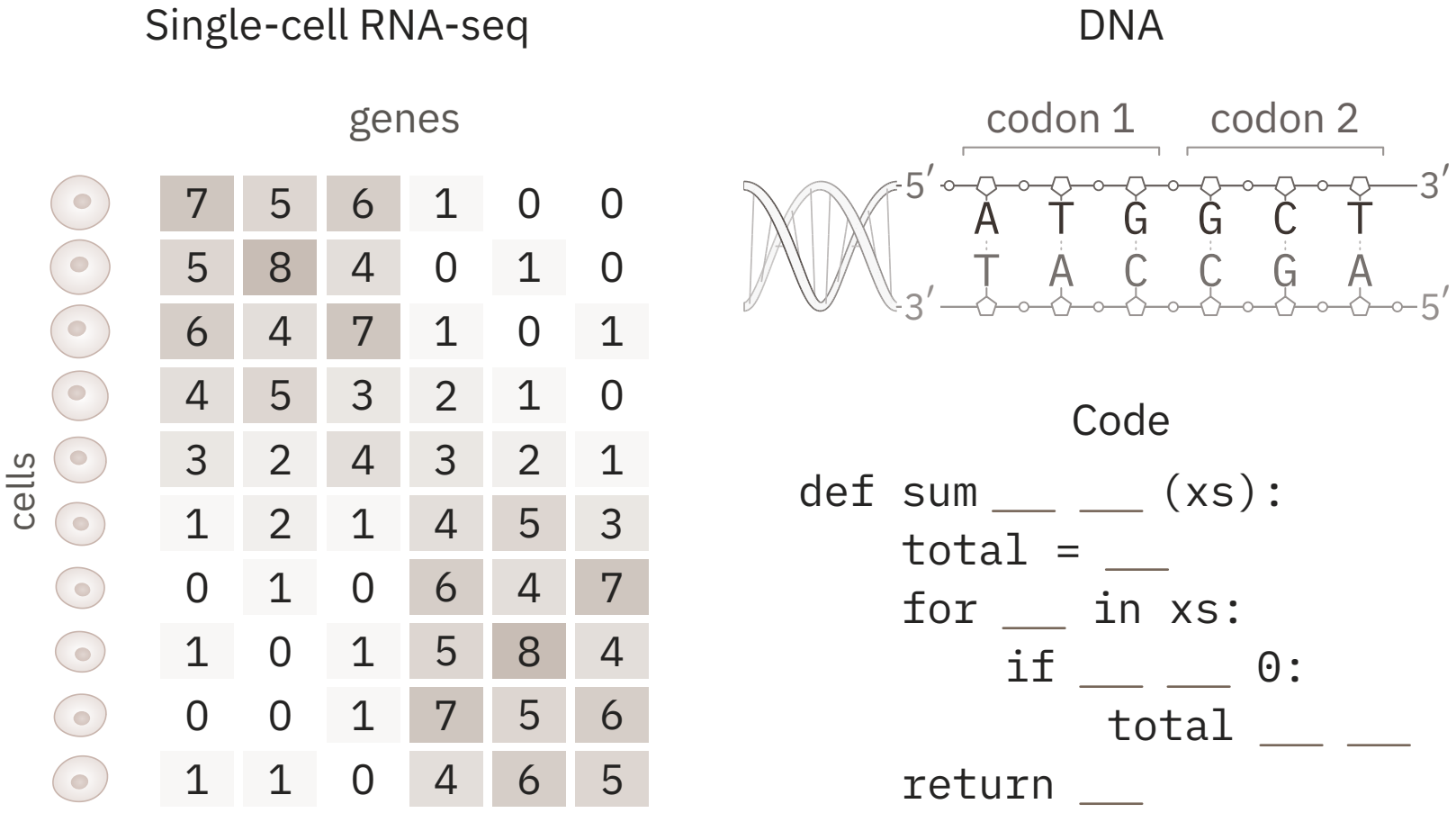}
  \end{scope}

  \node[data heading] at (82.3,35) {Code};

  \newcommand{\IntroCodeText}[3]{%
    \node[data label,data mono]
      at ([xshift=#1\introCodeUnit]58.5,#2) {\detokenize{#3}};}
  \newcommand{\IntroCodeBlank}[2]{%
    \draw[introCount!75!ink,line width=.5pt,line cap=round]
      ([xshift=#1\introCodeUnit,yshift=-.40mm]58.5,#2)
      -- ++(2.4\introCodeUnit,0);}

  \IntroCodeText{0}{29.8}{def sum}
  \IntroCodeBlank{7.6}{29.8} 
  \IntroCodeBlank{11}{29.8} 
  \IntroCodeText{14}{29.8}{(xs):}
  \IntroCodeText{4}{25.5}{total =}
  \IntroCodeBlank{12}{25.5} 
  \IntroCodeText{4}{21.2}{for}
  \IntroCodeBlank{8}{21.2} 
  \IntroCodeText{11.4}{21.2}{in xs:}
  \IntroCodeText{8}{16.9}{if}
  \IntroCodeBlank{11}{16.9} 
  \IntroCodeBlank{14.4}{16.9} 
  \IntroCodeText{17.8}{16.9}{0:}
  \IntroCodeText{12}{12.6}{total}
  \IntroCodeBlank{18}{12.6} 
  \IntroCodeBlank{21.4}{12.6} 
  \IntroCodeText{4}{8.3}{return}
  \IntroCodeBlank{11}{8.3} 

  \pgfresetboundingbox
  \path[use as bounding box] (0,4) rectangle (107,69);
\end{tikzpicture}%
\endgroup%
 \caption{Expression profiles and sequences. Each row of the synthetic
 count matrix represents one cell. The DNA segment shows paired
 nucleotides and two codons on the upper coding strand; pentagons
 and circles denote sugars and phosphates. We also model code, here shown together with masked tokens.}
 \label{fig:intro-data}
\end{figure}

\needspace{7\baselineskip}
\noindent One way to investigate what controls expression is to edit a
regulatory DNA sequence and measure the response. The edit may replace
just one of the sequence's nucleotide bases, written as $\mathrm A$,
$\mathrm C$, $\mathrm G$ or $\mathrm T$. Repeating the experiment in
different cell types lets us study how the effect of the same edit
depends on the cell in which the sequence is active.
In \cref{ch:bend2}, we test whether models can predict these
differences well enough to guide DNA design.

The effect of an edit can also depend on the other bases in the
sequence. Related organisms provide different versions of sequences
inherited from a common ancestor. Aligning these sequences lets us
examine conserved positions and recurring combinations of bases.
The variation accumulated during evolution gives us clues to which
changes a sequence can tolerate without losing its function
\parencite{ragenome2026}.

\needspace{15\baselineskip}
\section{Representing and exploring variation}

Each cell has a measured expression profile $x$, with one value per
gene. We represent the cell by a position $z$ in a latent space.
A decoder $f_\theta$, with learned parameters $\theta$ shared across
cells, maps this position to a predicted profile $\widehat{x}$
\parencite{lopez2018deep,schuster2023deep}:
\begin{equation}
 \widehat{x}=f_\theta(z).
 \label{eq:intro-decoder}
\end{equation}
The space itself is a modelling choice. For the cell cycle, one could pick a circular space. The individual cell positions and the decoder are learned from the measured profiles. We develop a method for learning on such spaces in \cref{ch:rgd}.

\medskip
\noindent After fitting, the decoder also predicts expression at positions between
the observed cells. A path through the latent space therefore
follows a sequence of predicted profiles
(\cref{fig:intro-cell-space}). Along this path, we can examine which
genes rise or fall together and where their predictions change most.
We return to these questions in \cref{ch:single-cell}, where we study
gene-expression changes in diabetes and embryonic development.

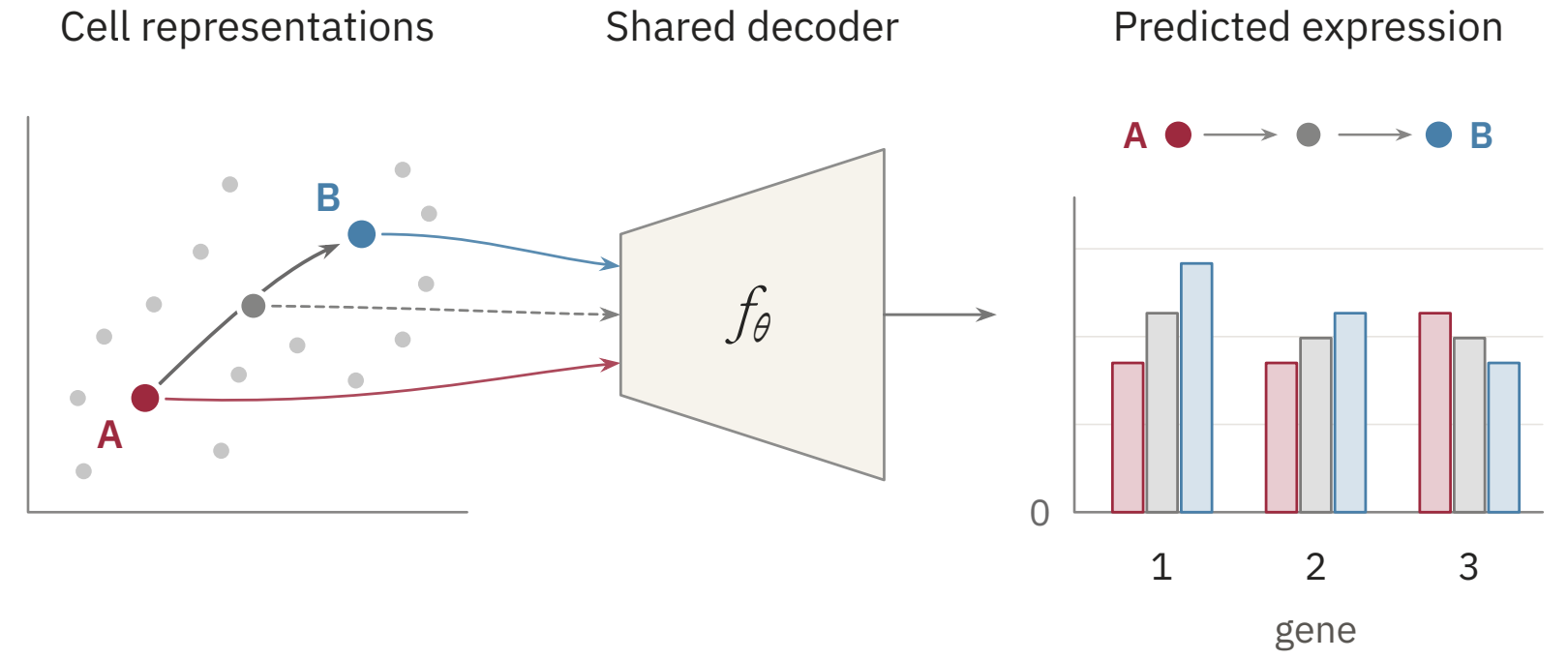
\begin{figure}[!ht]
 \centering
 \noindent\makebox[\linewidth][c]{
\begin{tikzpicture}[x=1mm,y=1mm,
  >={Stealth[length=1.45mm,width=1.0mm]},
  line cap=round,line join=round,
  font=\sffamily\fontsize{9.6}{11}\selectfont,text=ink]
 \definecolor{cellslate}{HTML}{487FA9}

 \node[anchor=base] at (17.0,44.2) {Cell representations};
 \node[anchor=base] at (51.5,44.2) {Shared decoder};
 \node[anchor=base] at (89.5,44.2) {Predicted expression};

 \draw[ink!55,line width=.5pt] (2,39) -- (2,12) -- (32,12);

 \foreach \x/\y in {
   5.4/19.8, 7.2/24.0, 5.8/14.8, 10.6/26.2,
   15.2/16.2, 13.8/29.8, 16.4/21.4, 15.8/34.4,
   20.4/23.4, 27.6/35.4, 27.6/23.8,
   29.2/27.6, 29.4/32.4, 24.4/21.0}{
   \fill[ink!26] (\x,\y) circle (.55);
 }

 \draw[ink!68,line width=.7pt,->,shorten <=1.4mm,shorten >=1.6mm]
   (10.0,19.8) .. controls (14.5,24.2) and (19.0,28.4) .. (24.8,31.0);

 \draw[accent!85,line width=.52pt,->,shorten <=1.4mm]
   (10.0,19.8) .. controls (25.5,19.2) and (34.5,21.4) .. (42.5,22.2);
 \draw[ink!58,line width=.52pt,dash pattern=on 1.6pt off 1.2pt,->,shorten <=1.3mm]
   (17.4,26.1) .. controls (28.5,26.0) and (35.5,25.6) .. (42.5,25.5);
 \draw[cellslate!90,line width=.52pt,->,shorten <=1.4mm]
   (24.8,31.0) .. controls (32.5,31.0) and (36.8,29.5) .. (42.5,28.8);

 \fill[white] (10.0,19.8) circle (1.35);
 \fill[accent] (10.0,19.8) circle (.95);
 \node[text=accent,anchor=north east,inner sep=1.2pt,
       font=\sffamily\fontsize{9.2}{10}\selectfont\bfseries] at (9.0,18.8) {A};

 \fill[white] (17.4,26.1) circle (1.2);
 \fill[ink!56] (17.4,26.1) circle (.82);

 \fill[white] (24.8,31.0) circle (1.35);
 \fill[cellslate] (24.8,31.0) circle (.95);
 \node[text=cellslate,anchor=south east,inner sep=1.2pt,
       font=\sffamily\fontsize{9.2}{10}\selectfont\bfseries] at (23.9,32.1) {B};

 \path[draw=ink!52,fill=stock!85,line width=.52pt,line join=round]
   (42.5,20.0) -- (42.5,31.0) -- (60.5,36.8) -- (60.5,14.2) -- cycle;
 \node[font=\normalfont\fontsize{11.5}{12}\selectfont,text=ink] at (51.5,25.5) {$f_\theta$};

 \draw[ink!62,line width=.55pt,->] (60.5,25.5) -- (68.2,25.5);

 \foreach \h in {6,12,18}{
   \draw[rulegray!55,line width=.3pt] (73.5,{12+\h}) -- (105.5,{12+\h});
 }
 \draw[ink!55,line width=.5pt] (73.5,33.5) -- (73.5,12) -- (105.5,12);
 \node[text=ink!68,anchor=east,inner sep=1.2pt,font=\sffamily\fontsize{8.5}{10}\selectfont]
   at (72.4,12) {0};

 \node[text=accent,anchor=east,inner sep=0pt,
       font=\sffamily\fontsize{8.6}{10}\selectfont\bfseries] at (78.6,37.8) {A};
 \fill[accent] (80.6,37.8) circle (.9);
 \draw[ink!55,line width=.48pt,>={Stealth[length=1.15mm,width=0.85mm]},->]
   (82.4,37.8) -- (87.4,37.8);
 \fill[ink!56] (89.5,37.8) circle (.82);
 \draw[ink!55,line width=.48pt,>={Stealth[length=1.15mm,width=0.85mm]},->]
   (91.6,37.8) -- (96.6,37.8);
 \fill[cellslate] (98.4,37.8) circle (.9);
 \node[text=cellslate,anchor=west,inner sep=0pt,
       font=\sffamily\fontsize{8.6}{10}\selectfont\bfseries] at (100.4,37.8) {B};

 \foreach \centre/\hA/\hM/\hB/\gene in
   {79.5/10.2/13.6/17.0/1, 90.0/10.2/11.9/13.6/2, 100.5/13.6/11.9/10.2/3}{
   \fill[accent!24] ({\centre-3.4},12) rectangle ({\centre-1.3},{12+\hA});
   \draw[accent,line width=.52pt] ({\centre-3.4},12) rectangle ({\centre-1.3},{12+\hA});
   \fill[ink!14] ({\centre-1.05},12) rectangle ({\centre+1.05},{12+\hM});
   \draw[ink!60,line width=.52pt] ({\centre-1.05},12) rectangle ({\centre+1.05},{12+\hM});
   \fill[cellslate!22] ({\centre+1.3},12) rectangle ({\centre+3.4},{12+\hB});
   \draw[cellslate,line width=.52pt] ({\centre+1.3},12) rectangle ({\centre+3.4},{12+\hB});
   \node[inner sep=0pt,font=\sffamily\fontsize{8.8}{10}\selectfont] at (\centre,8.3) {\gene};
 }
 \node[text=muted,inner sep=0pt,font=\sffamily\fontsize{8.8}{10}\selectfont] at (90.0,3.6) {gene};

 \pgfresetboundingbox
 \path[use as bounding box] (0,2) rectangle (107,48.5);
\end{tikzpicture}%
}\par
 \caption{A shared decoder $f_\theta$ maps latent cell representations to predicted expression. Moving along a path from A to B (through an intermediate point, dashed) gives predicted profiles in which genes 1 and 2 rise while gene 3 falls.}
 \label{fig:intro-cell-space}
\end{figure}

\medskip
\noindent By itself, however, fitting latent positions and a decoder does not yet
give a generative model. We can reconstruct observed cells and follow
paths between them, but we still have no way to draw a new cell without
knowing where in the latent space realistic cells lie.

\needspace{11\baselineskip}
To turn this setup into a \textit{latent-variable generative model}, we
make both parts probabilistic.\marginpar{\vspace*{-0.5mm}%
 \begin{tikzpicture}[x=1mm,y=1mm,line cap=round,line join=round]
 \node[anchor=south west,inner sep=0pt,font=\sffamily\fontsize{8}{9.2}\selectfont,text=ink]
   at (0,21.2) {Latent density $p(z)$};

 \draw[rulegray,line width=.35pt] (0,19.4) -- (0,1.2) -- (29.5,1.2);

 \fill[accent!8]  (9.6,8.4) ellipse [x radius=7.2, y radius=4.8, rotate=16];
 \fill[accent!16] (9.6,8.4) ellipse [x radius=4.4, y radius=2.9, rotate=16];
 \draw[accent!45,line width=.35pt] (9.6,8.4) ellipse [x radius=7.2, y radius=4.8, rotate=16];
 \draw[accent!65,line width=.35pt] (9.6,8.4) ellipse [x radius=4.4, y radius=2.9, rotate=16];

 \fill[accent!8]  (21.4,13.2) ellipse [x radius=6.4, y radius=4.2, rotate=-14];
 \fill[accent!16] (21.4,13.2) ellipse [x radius=3.8, y radius=2.5, rotate=-14];
 \draw[accent!45,line width=.35pt] (21.4,13.2) ellipse [x radius=6.4, y radius=4.2, rotate=-14];
 \draw[accent!65,line width=.35pt] (21.4,13.2) ellipse [x radius=3.8, y radius=2.5, rotate=-14];

 \foreach \x/\y in {
   5.6/6.9, 7.1/9.6, 8.0/5.6, 9.2/10.9, 12.2/9.9, 13.5/8.5, 11.2/5.8,
   18.0/13.8, 19.8/12.2, 22.0/14.6, 23.4/12.0, 24.6/13.4, 20.4/14.4, 22.5/10.8
 }{
   \fill[ink!42] (\x,\y) circle (.42);
 }

 \fill[accent] (9.2,8.1) circle (.8);
 \draw[white,line width=.35pt] (9.2,8.1) circle (.8);
 \node[anchor=west,inner sep=1.1pt,font=\normalfont\fontsize{8}{8.8}\selectfont,text=accent]
   at (10.1,8.0) {$z$};
\end{tikzpicture}%
\par
 \vspace{1.2mm}%
 \NoteTextStyle\hyphenpenalty=50\exhyphenpenalty=50
 A density $p(z)$ over observed cells (grey) lets us sample $z$ (red).
 It can be learned jointly in a deep generative decoder, matched via an
 encoder in a variational autoencoder, or estimated after training.\par}
First, we model the latent positions with a density $p(z)$, learned
during training or estimated from the fitted points. Second, we replace
$\widehat{x}=f_\theta(z)$ with a probabilistic decoder $p_\theta(x\mid z)$
over expression profiles at $z$. Generating a cell then takes two steps:
\begin{equation}
 z\sim p(z),\qquad x\sim p_\theta(x\mid z),
 \label{eq:intro-generation}
\end{equation}
where $\sim$ denotes ``is sampled from''. Repeating these steps generates
new profiles whose variation comes from both $p(z)$ and
$p_\theta(x\mid z)$.

\medskip
\noindent The same idea applies to sequences of tokens (nucleotide bases, amino
acids, words, word pieces or code symbols). Beyond individual token
frequencies, a generative model must learn how choices at different
positions depend on one another so it can sample coherent sequences.

\section{Variation depends on context}

Suppose a gene has low, consistent expression in one cell type and
higher, more variable expression in another. Pooling all cells mixes
the two patterns into a broader distribution
(\cref{fig:intro-context-distributions}). Conditioning on cell type $c$
separates them again through $p(x\mid c)$, where $x$ is normalised
expression.

\begin{figure}[!ht]
 \centering
\begingroup
\input{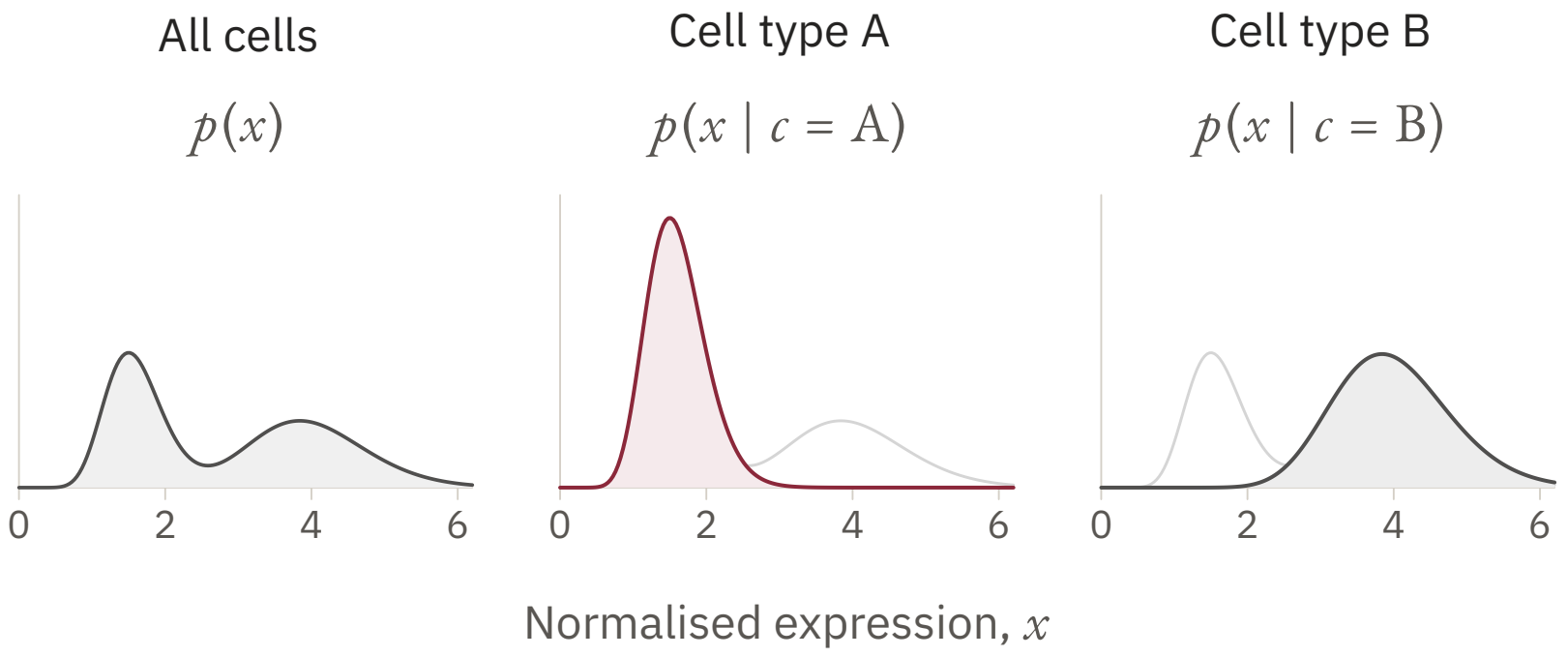}
\begin{tikzpicture}[x=1mm,y=1mm,line cap=round,line join=round,
 font=\sffamily\fontsize{10.7}{12}\selectfont,text=ink]
 \foreach \offset/\title/\formula in {
  0/All cells/{p(x)},
  37/Cell type A/{p(x\mid c=\mathrm A)},
  74/Cell type B/{p(x\mid c=\mathrm B)}}{
  \begin{scope}[shift={(\offset,0)}]
   \node[inner sep=0] at (16,36) {\title};
   \node[inner sep=0,text=muted] at (16,29.5) {$\formula$};
   \draw[rulegray,line width=.35pt] (1,25) -- (1,5) -- (32,5);
   \foreach \x in {0,2,4,6}{
    \draw[rulegray,line width=.35pt] ({1+5*\x},5) -- ++(0,-.8);
    \node[font=\sffamily\fontsize{9}{10}\selectfont,text=muted,
      anchor=north,inner sep=0] at ({1+5*\x},3.5) {\x};
   }
  \end{scope}
 }
 \path[fill=ink!7] (1,5)
  -- plot coordinates {\IntroContextPooled}
  -- (32,5) -- cycle;
 \draw[ink!80,line width=.7pt]
  plot coordinates {\IntroContextPooled};
 \foreach \offset in {37,74}{
  \draw[ink!19,line width=.55pt,shift={(\offset,0)}]
   plot coordinates {\IntroContextPooled};
 }
 \begin{scope}[shift={(37,0)}]
  \path[fill=accent!10] (1,5)
   -- plot coordinates {\IntroContextA} -- (32,5) -- cycle;
  \draw[accent!85!ink,line width=.75pt]
   plot coordinates {\IntroContextA};
 \end{scope}
 \begin{scope}[shift={(74,0)}]
  \path[fill=ink!8] (1,5)
   -- plot coordinates {\IntroContextB} -- (32,5) -- cycle;
  \draw[ink!80,line width=.75pt]
   plot coordinates {\IntroContextB};
 \end{scope}
 \node[inner sep=0,text=muted] at (53.5,-4.5)
   {Normalised expression, $x$};
 \pgfresetboundingbox
 \path[use as bounding box] (0,-7) rectangle (107,39);
\end{tikzpicture}
\endgroup
 \caption{Pooling two cell types produces a broad mixture $p(x)$ (left);
 conditioning on cell type separates it into distinct expression
 distributions (middle and right, with the pooled density repeated
 faintly for comparison; schematic).}
 \label{fig:intro-context-distributions}
\end{figure}

\needspace{7\baselineskip}
\noindent In masked sequence modelling, the visible tokens condition what can
fill the gaps. In the code snippet from \cref{fig:intro-data}, the
surrounding statements and variable names narrow down each missing
token, yet the masked positions still have to be consistent with one
another. In \cref{ch:jodd}, we model those missing tokens jointly so
they can be sampled together in fewer steps.

Context can also come from outside the sequence itself, as in the
evolutionary alignments we use for DNA in \cref{ch:ragenome}. For a
protein, aligned homologues show which amino acids are conserved in
that family: in \cref{fig:intro-context}, both relatives carry alanine
($\mathrm A$) at the masked site, giving the model family-specific cues
on top of what it learned during training.

Conditioning on a three-dimensional backbone shifts the task again:
instead of filling in a single residue, the model generates a whole
sequence that folds into that structure. Paper~I reviews how these
different forms of context organise protein sequence modelling
\parencite{protein2025}.

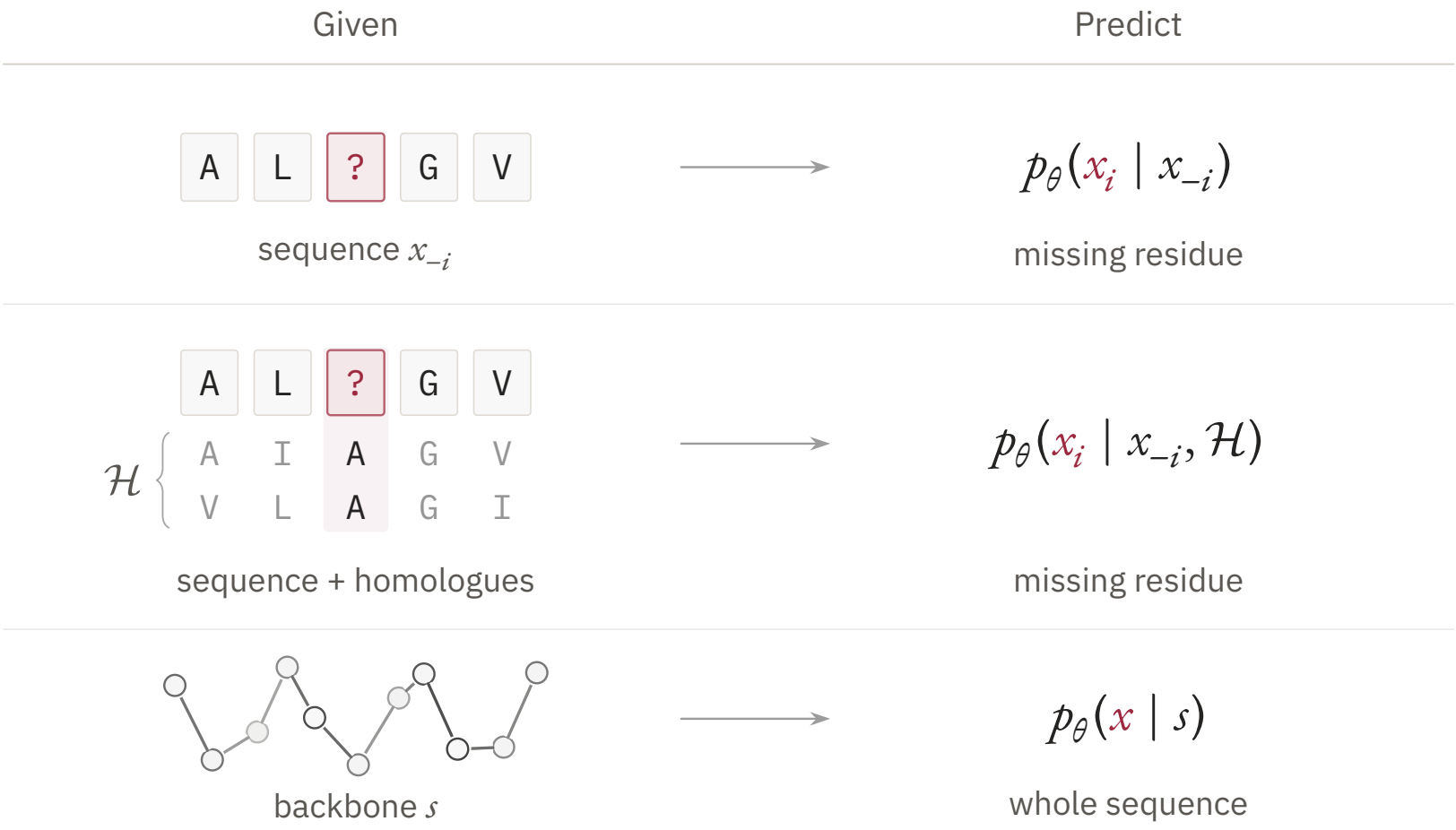
\begin{figure}[!ht]
 \strictpagecheck\checkoddpage
 \centering
 \begin{tikzpicture}
  \node[anchor=north west,inner sep=0] (contextfigure) at (0,0)
   {
\begin{tikzpicture}[x=1mm,y=1mm,line cap=round,line join=round,
  every node/.style={anchor=center},
  >={Stealth[length=1.5mm,width=1.0mm]},
  col head/.style={font=\sffamily\fontsize{8.5}{10}\selectfont,
    text=muted,inner sep=0pt},
  sub label/.style={font=\sffamily\fontsize{8.2}{9.5}\selectfont,
    text=muted,inner sep=0pt},
  res/.style={font=\ttfamily\fontsize{9.6}{10.5}\selectfont,
    text=ink,inner sep=0pt},
  hom/.style={font=\ttfamily\fontsize{9.2}{10}\selectfont,
    text=ink!48,inner sep=0pt},
  hom match/.style={font=\ttfamily\fontsize{9.2}{10}\selectfont,
    text=ink,inner sep=0pt},
  prob math/.style={font=\fontsize{10.5}{12}\selectfont,
    text=ink,inner sep=0pt}]

  \node[col head] at (26,59.5) {Given};
  \node[col head] at (83,59.5) {Predict};
  \draw[rulegray,line width=.35pt] (0,56.5) -- (107,56.5);

  \foreach \offset/\letter in {-10.8/A,-5.4/L,5.4/G,10.8/V}{
    \draw[rulegray!75,line width=.3pt,fill=ink!3,rounded corners=.7pt]
      ({26+\offset-2.1},46.4) rectangle ({26+\offset+2.1},51.4);
    \node[res] at ({26+\offset},48.9) {\letter};
  }
  \draw[accent!75,line width=.45pt,fill=accent!10,rounded corners=.7pt]
    (23.9,46.4) rectangle (28.1,51.4);
  \node[res,text=accent] at (26,48.9) {?};
  \node[sub label] at (26,42.3) {sequence $x_{-i}$};

  \draw[ink!45,line width=.45pt,->] (50,48.9) -- (61,48.9);
  \node[prob math] at (83,48.9) {$p_\theta({\color{accent}x_i}\mid x_{-i})$};
  \node[sub label] at (83,42.3) {missing residue};

  \draw[rulegray!55,line width=.25pt] (0,38.8) -- (107,38.8);

  \fill[accent!6,rounded corners=.9pt] (23.6,22.0) rectangle (28.4,35.6);

  \foreach \offset/\letter in {-10.8/A,-5.4/L,5.4/G,10.8/V}{
    \draw[rulegray!75,line width=.3pt,fill=ink!3,rounded corners=.7pt]
      ({26+\offset-2.1},30.6) rectangle ({26+\offset+2.1},35.4);
    \node[res] at ({26+\offset},33.0) {\letter};
  }
  \draw[accent!75,line width=.45pt,fill=accent!11,rounded corners=.7pt]
    (23.9,30.6) rectangle (28.1,35.4);
  \node[res,text=accent] at (26,33.0) {?};

  \foreach \offset/\letter in {-10.8/A,-5.4/I,5.4/G,10.8/V}{
    \node[hom] at ({26+\offset},27.8) {\letter};
  }
  \node[hom match] at (26,27.8) {A};

  \foreach \offset/\letter in {-10.8/V,-5.4/L,5.4/G,10.8/I}{
    \node[hom] at ({26+\offset},23.8) {\letter};
  }
  \node[hom match] at (26,23.8) {A};

  \draw[ink!40,line width=.35pt,decorate,
    decoration={brace,mirror,amplitude=.9mm}]
    (12.2,29.3) -- (12.2,22.3);
  \node[font=\fontsize{9.5}{11}\selectfont,text=muted] at (8.8,25.8) {$\mathcal H$};

  \node[sub label] at (26,18.2) {sequence + homologues};

  \draw[ink!45,line width=.45pt,->] (50,28.5) -- (61,28.5);
  \node[prob math] at (83,28.5) {$p_\theta({\color{accent}x_i}\mid x_{-i},\mathcal H)$};
  \node[sub label] at (83,18.2) {missing residue};

  \draw[rulegray!55,line width=.25pt] (0,14.8) -- (107,14.8);

  \begin{scope}[shift={(0,0.0)}]
    \fill[white] (18.74,7.23) circle (1.00);
    \fill[ink!7] (18.74,7.23) circle (0.78);
    \draw[ink!32,line width=.45pt] (18.74,7.23) circle (0.78);
    \fill[white] (29.16,9.73) circle (1.00);
    \fill[ink!6] (29.16,9.73) circle (0.78);
    \draw[ink!42,line width=.45pt] (29.16,9.73) circle (0.78);
    \draw[white,line width=1.8pt,line cap=butt] (19.07,7.93) -- (20.61,11.29);
    \draw[ink!41,line width=0.62pt,line cap=round] (19.07,7.93) -- (20.61,11.29);
    \draw[white,line width=1.8pt,line cap=butt] (16.07,5.58) -- (18.08,6.82);
    \draw[ink!45,line width=0.62pt,line cap=round] (16.07,5.58) -- (18.08,6.82);
    \draw[white,line width=1.8pt,line cap=butt] (26.58,5.47) -- (28.76,9.06);
    \draw[ink!47,line width=0.62pt,line cap=round] (26.58,5.47) -- (28.76,9.06);
    \fill[white] (36.90,6.11) circle (1.00);
    \fill[ink!5] (36.90,6.11) circle (0.78);
    \draw[ink!53,line width=.45pt] (36.90,6.11) circle (0.78);
    \fill[white] (20.94,12.00) circle (1.00);
    \fill[ink!5] (20.94,12.00) circle (0.78);
    \draw[ink!53,line width=.45pt] (20.94,12.00) circle (0.78);
    \fill[white] (26.18,4.80) circle (1.00);
    \fill[ink!5] (26.18,4.80) circle (0.78);
    \draw[ink!57,line width=.45pt] (26.18,4.80) circle (0.78);
    \draw[white,line width=1.8pt,line cap=butt] (37.22,6.82) -- (39.03,10.89);
    \draw[ink!55,line width=0.62pt,line cap=round] (37.22,6.82) -- (39.03,10.89);
    \draw[white,line width=1.8pt,line cap=butt] (29.72,10.26) -- (30.46,10.96);
    \draw[ink!58,line width=0.62pt,line cap=round] (29.72,10.26) -- (30.46,10.96);
    \fill[white] (39.35,11.60) circle (1.00);
    \fill[ink!5] (39.35,11.60) circle (0.78);
    \draw[ink!62,line width=.45pt] (39.35,11.60) circle (0.78);
    \fill[white] (15.41,5.17) circle (1.00);
    \fill[ink!5] (15.41,5.17) circle (0.78);
    \draw[ink!63,line width=.45pt] (15.41,5.17) circle (0.78);
    \draw[white,line width=1.8pt,line cap=butt] (13.00,9.96) -- (15.06,5.86);
    \draw[ink!63,line width=0.62pt,line cap=round] (13.00,9.96) -- (15.06,5.86);
    \draw[white,line width=1.8pt,line cap=butt] (21.31,11.31) -- (22.59,8.97);
    \draw[ink!66,line width=0.62pt,line cap=round] (21.31,11.31) -- (22.59,8.97);
    \fill[white] (12.65,10.66) circle (1.00);
    \fill[ink!4] (12.65,10.66) circle (0.78);
    \draw[ink!68,line width=.45pt] (12.65,10.66) circle (0.78);
    \draw[white,line width=1.8pt,line cap=butt] (34.29,5.99) -- (36.12,6.07);
    \draw[ink!67,line width=0.62pt,line cap=round] (34.29,5.99) -- (36.12,6.07);
    \draw[white,line width=1.8pt,line cap=butt] (23.49,7.71) -- (25.65,5.37);
    \draw[ink!68,line width=0.62pt,line cap=round] (23.49,7.71) -- (25.65,5.37);
    \fill[white] (31.02,11.50) circle (1.00);
    \fill[ink!4] (31.02,11.50) circle (0.78);
    \draw[ink!78,line width=.45pt] (31.02,11.50) circle (0.78);
    \draw[white,line width=1.8pt,line cap=butt] (31.34,10.79) -- (33.20,6.67);
    \draw[ink!80,line width=0.62pt,line cap=round] (31.34,10.79) -- (33.20,6.67);
    \fill[white] (22.96,8.28) circle (1.00);
    \fill[ink!3] (22.96,8.28) circle (0.78);
    \draw[ink!82,line width=.45pt] (22.96,8.28) circle (0.78);
    \fill[white] (33.51,5.96) circle (1.00);
    \fill[ink!3] (33.51,5.96) circle (0.78);
    \draw[ink!86,line width=.45pt] (33.51,5.96) circle (0.78);
  \end{scope}

  \node[sub label] at (26,1.8) {backbone $s$};

  \draw[ink!45,line width=.45pt,->] (50,8.2) -- (61,8.2);
  \node[prob math] at (83,8.2) {$p_\theta({\color{accent}x}\mid s)$};
  \node[sub label] at (83,1.8) {whole sequence};

  \pgfresetboundingbox
  \path[use as bounding box] (0,0) rectangle (107,62);
\end{tikzpicture}};
  \ifoddpage
   \def\paperanchor{north west}
   \coordinate (paperposition) at
    ([xshift=\marginparsep,yshift=-1.5mm]contextfigure.north east);
  \else
   \def\paperanchor{north east}
   \coordinate (paperposition) at
    ([xshift=-\marginparsep,yshift=-1.5mm]contextfigure.north west);
  \fi
   \node[anchor=\paperanchor,inner sep=0,text width=\marginparwidth]
    at (paperposition)
    {\NoteTextStyle\setlength{\parskip}{0pt}%
     \noindent\hyperref[pub:I]{\textcolor{accent!85!ink}{%
      {\scshape\fontsize{8.5}{11}\selectfont Paper}\hspace{1.6mm}%
      {\displayfont\itshape\fontsize{21}{21}\selectfont I}}}%
     \hspace{1.5mm}\hyperref[paper:I]{\textcolor{ink!55}{%
      {\normalfont\fontsize{8}{11}\selectfont (p.~\pageref*{paper:I})}}}\par
     \vspace{1.8mm}
     {\color{ink}\upshape\fontsize{10}{13}\selectfont
      \spaceskip=0pt\xspaceskip=0pt
      \hyphenpenalty=10000\exhyphenpenalty=10000
      \mbox{Foundation Models}\\%
      \mbox{of Protein Sequences:}\\%
      \mbox{A Brief Overview}\par}
     \vspace{2.2mm}
     {\itshape\fontsize{8.8}{11}\selectfont
      \spaceskip=0pt\xspaceskip=0pt
      \mbox{Current Opinion in}\\%
      \mbox{Structural Biology{\addfontfeatures{Numbers=Lining}\ (2025)}}\par}};
  \pgfresetboundingbox
  \path[use as bounding box] (contextfigure.south west)
    rectangle (contextfigure.north east);
 \end{tikzpicture}
 \caption{Three forms of conditioning in protein modelling: predicting
 a masked residue (red) from its surrounding sequence alone, from the
 sequence with aligned homologues $\mathcal H$, or designing a whole
 sequence $x$ from a three-dimensional backbone $s$.
 Schematic examples from Paper~I.}
 \label{fig:intro-context}
\end{figure}

\needspace{19\baselineskip}
\section{From models to hypotheses}

A model trained on both tumour gene expression and patient survival
places each tumour in a shared latent space, and predicts expression
and survival risk from that same position. We can then ask which genes
move with risk inside the model.

At a tumour's latent position, the gradient of predicted risk points in
the direction where risk rises fastest. We can check whether a gene's
predicted expression rises or falls along that direction
(\cref{fig:intro-model-evidence}). Doing this across tumours ranks the
genes the model consistently links to higher or lower risk.

\medskip
\noindent That still only tells us what the model learned from its training data.
In \mbox{OncoDGD} (\cref{ch:oncodgd}), we check these rankings against
independent patients: if the model links a gene to higher risk, does
higher measured expression also correspond to poorer survival in a
separate cohort?

\begin{figure}[!hb]
 \centering
 \input{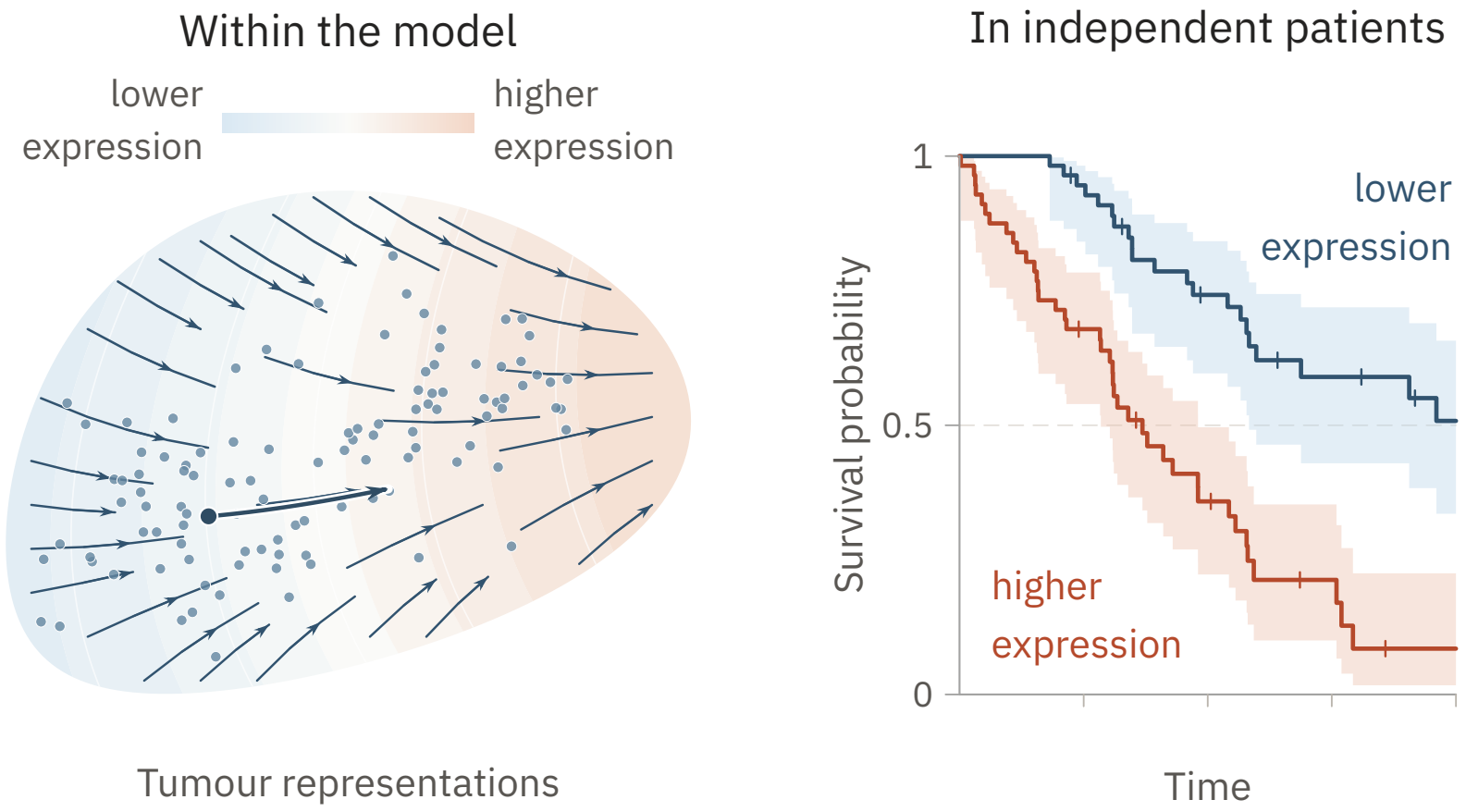}
 \caption{Directions of increasing predicted risk in a tumour space
 (arrows), here pointing towards higher predicted expression for one gene
 (background colour). The survival curves show how this association could
 appear in independent patients grouped by observed expression. Both panels
 are schematic.}
 \label{fig:intro-model-evidence}
\end{figure}

\needspace{19\baselineskip}
\section{How the thesis is organised}

The research chapters are organised into two sides.

\par\addvspace{3mm}
\noindent\emph{Side A---The design of models.}\hspace{0.55em}These chapters
(Papers~II--IV) develop methods for learning representations and
generating sequences. In \cref{ch:rgd}, the Riemannian generative decoder
learns latent representations directly on a chosen manifold. In
\cref{ch:ragenome}, the attention mechanisms I helped develop for
RAGenome let long DNA queries draw on aligned homologues. Finally, joint
discrete diffusion (\cref{ch:jodd}) uses an efficient pairwise
distribution to coordinate nearby tokens, speeding up parallel generation
in diffusion language models.

\par\addvspace{3mm}
\noindent\emph{Side B---Models as scientific instruments.}\hspace{0.55em}These
chapters (Papers~V--VI and \mbox{OncoDGD}) use trained models to study
biological variation. The first two rely on decoder gradients. In
\cref{ch:single-cell}, we use them to trace gene-expression changes
across cell populations and embryonic development; in \cref{ch:oncodgd},
the ongoing \mbox{OncoDGD} project connects expression gradients with
predicted survival risk and checks the resulting gene rankings in
independent patient cohorts. Finally, \lf{BEND~2.0} (\cref{ch:bend2})
uses experimental data to test whether genomic foundation models can
select DNA sequences with a desired functional response.

\par\addvspace{3mm}
\noindent \Cref{ch:perspectives} closes with a few broader reflections
across these projects. For easy navigation, use the
\hyperref[toc:thesis]{table of contents} to move between chapters and
the accompanying papers.

\ThesisPart
 {The design of models}
 {The design\\{\itshape of models}}
 {part:design}
 {design}
 {}
 {}
 {\PartRoute{ch:rgd}{Riemannian generative decoder}
  \PartRoute{ch:ragenome}{Attention across genomes}
  \PartRoute{ch:jodd}{Joint discrete diffusion}}

\ChapterPaper{II}
\chapter[Riemannian generative decoder]{Riemannian\\generative decoder}
\label{ch:rgd}
\ChapterLead{Learning latent points directly on a manifold.}

\noindent A low-dimensional representation is often where we begin to
understand a complex dataset. We look for groups, follow trajectories,
and interpret distances between observations. Yet these patterns depend
on the geometry in which the representation is learned. Choosing that
geometry gives us a way to investigate the data under different assumptions
about their underlying structure. The aim of this work is to make such
exploration possible with one method for learning representations on
arbitrary \mbox{Riemannian manifolds}.

\medskip
\noindent In Paper~II, we introduce the Riemannian generative decoder (RGD),
which jointly learns latent positions on the chosen manifold and a decoder
that reconstructs the observations \parencite{rgd2026}.
Optimising these positions directly avoids the need for a variational
encoder and its density approximations (\cref{fig:rgd-method}).
Geometric regularisation additionally encourages the decoder's local geometry
to follow that of the latent~space.

\enlargethispage{22pt}
\par\addvspace{6pt}\noindent
\strictpagecheck
\begin{adjustwidth*}{0pt}{-\dimexpr\marginparwidth+\marginparsep\relax}
\begin{minipage}{\linewidth}
\centering
\captionsetup{type=figure,width=\linewidth,skip=4pt}
\resizebox{0.71\linewidth}{!}{\input{figures/rgd/rgd-method}}
\caption{Jointly learning points and a decoder. The sphere illustrates
the chosen manifold $\M$; the right-hand surface is its decoder image
$f_\theta(\M)$. Matching colours pair latent points with reconstructions;
dashed contours show a local neighbourhood. Black crosses mark
observations, and segments show reconstruction errors.}
\label{fig:rgd-method}
\end{minipage}
\end{adjustwidth*}\par
\clearpage

\section{Learning points and a decoder}
\label{sec:rgd-fitting}

For observations $x_i\in\R^D$, we learn points $Z=(z_1,\ldots,z_N)$
on $\M$ and a shared decoder $f_\theta:\M\to\R^D$. This extends the
deep generative decoder \parencite{schuster2023deep} to manifolds.
Given an observation model $p_\theta(x\mid z)$ and priors $p(z)$ and
$p(\theta)$, fitting minimises the negative log posterior over
$\theta$ and $Z\in\M^N$:
\begin{equation}
 \mathcal L(\theta,Z)
 =-\sum_{i=1}^N\bigl[\log p_\theta(x_i\mid z_i)+\log p(z_i)\bigr]
  -\log p(\theta).
 \label{eq:rgd-objective}
\end{equation}
\marginpar{\footnotesize\raggedright
 \textbf{Likelihood and prior.}
 With fixed isotropic Gaussian observation noise, the likelihood
 contributes a squared reconstruction error. On a compact manifold,
 a uniform prior makes the latent-prior term constant.}

\medskip
\noindent The decoder weights take ordinary gradient steps. The latent points take steps
in their tangent spaces and are then mapped back onto the manifold:
\begin{equation}
 \theta^+ = \theta-\eta_\theta\nabla_\theta\mathcal L,
 \qquad
 z_i^+ = R_{z_i}\!\left(-\eta_z\grad_{z_i}\mathcal L\right).
 \label{eq:rgd-updates}
\end{equation}
Here $\grad\mathcal L$ is the gradient measured using the manifold's
metric, and $R_z$ retracts the step onto $\M$. On the unit sphere,
$R_z(v)=(z+v)/\|z+v\|$. The experiments use the adaptive versions,
Adam and RiemannianAdam.
For a new observation, we fit a latent point with the decoder held fixed.

\section{Geometric regularisation}
\label{sec:rgd-noise}
The latent points lie on the chosen manifold, but the decoder can still
distort its geometry. A short step on the manifold may produce a large
change in the reconstructed observation. We therefore perturb each latent
point during training while keeping the reconstruction target fixed.
The manifold metric determines how these perturbations are scaled, and
the decoder learns to reconstruct the observation from a neighbourhood
around its latent point. For Gaussian observations, the reconstruction
term becomes
\begin{equation}
 \begin{gathered}
  \epsilon_i\sim\mathcal N(0,I),
  \qquad\widetilde z_i=R_{z_i}\!\left(\sigma B_{z_i}\epsilon_i\right),\\[3pt]
  \mathcal L_\sigma(\theta,Z)
   =\sum_{i=1}^N\mathbb E_{\epsilon_i}
     \left\|x_i-f_\theta(\widetilde z_i)\right\|_2^2.
 \end{gathered}
 \label{eq:rgd-noisy-reconstruction}
\end{equation}
Here $\sigma$ sets the noise scale and $B_z$ maps Euclidean gradients
to Riemannian gradients; the prior terms from \cref{eq:rgd-objective} stay the same.

\medskip
\noindent The decoder's induced metric $G_f(z)=J_f(z)^{\mathsf T}J_f(z)$
measures how much small latent displacements change the reconstruction;
$J_f$ is the decoder Jacobian. For small noise, the expected squared change
is approximately
\begin{equation}
 \sigma^2\|J_f(z)B_z\|_F^2
 =\sigma^2\operatorname{tr}\!\left(B_z^{\mathsf T}G_f(z)B_z\right).
 \label{eq:rgd-induced-metric}
\end{equation}
The regularisation therefore penalises large output changes from small
latent steps, keeping nearby latent points close after decoding. The
reconstruction loss balances this smoothing against the need to
distinguish different observations.

\begingroup
\newcommand{\RGDResultBlock}[4]{%
 \par\addvspace{7pt}\noindent
 \begin{minipage}{\linewidth}
 \centering
 \captionsetup{type=#1,font=footnotesize,width=\linewidth,skip=6pt}%
 #2\par
 \caption{#3}\label{#4}%
 \end{minipage}\par\addvspace{11pt}}
\newcommand{\RGDWideBlock}[4]{%
 \par\addvspace{5pt}\noindent
 \strictpagecheck
 \begin{adjustwidth*}{0pt}{-\dimexpr\marginparwidth+\marginparsep\relax}
 \begin{minipage}{\linewidth}
 \centering
 \captionsetup{type=#1,font=footnotesize,width=\linewidth,skip=4pt}%
 #2\par
 \caption{#3}\label{#4}%
 \end{minipage}
 \end{adjustwidth*}\par\addvspace{6pt}}

\section{Cell-cycle expression}
\label{sec:rgd-cell-cycle}
\enlargethispage{0.8\baselineskip}

Gene expression changes as cells progress through the division cycle.
We explore whether distances in a learned representation reflect how far
apart cells are in that cycle. We fit RGD to expression profiles for 189
cell-cycle genes in 5,367 fibroblasts from the DeepCycle study
\parencite{riba2022cell}, using the Euclidean plane $\R^2$,
sphere $\mathbb{S}^2$ and torus $\mathbb{S}^1\times\mathbb{S}^1$ as latent
spaces. \Cref{fig:rgd-cell-cycle} compares these representations with a
UMAP projection; the colours show DeepCycle's estimated phase.

\RGDResultBlock{figure}{\includegraphics[width=80mm]{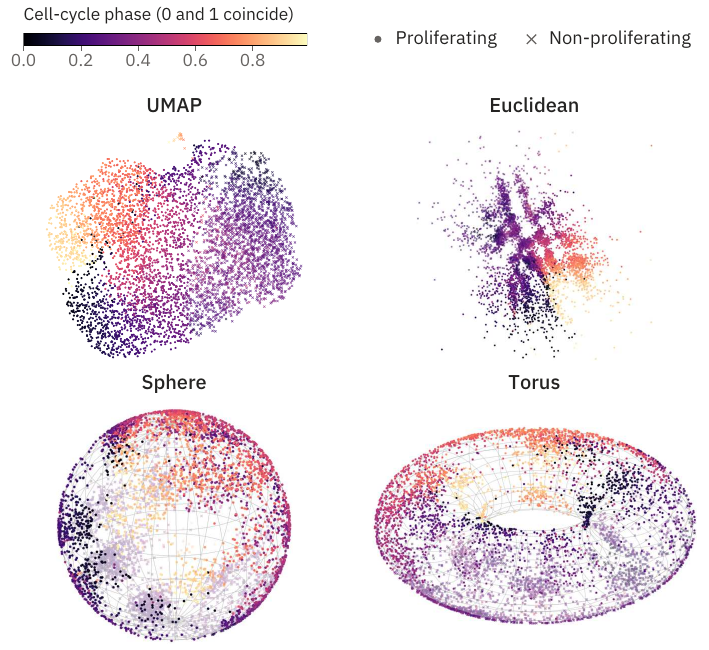}}{Latent representations of 5,367 fibroblasts from two-dimensional RGD on
$\R^2$, $\mathbb{S}^2$ and $\mathbb{S}^1\times\mathbb{S}^1$, alongside
the DeepCycle UMAP embedding (all splits combined). Unlike the plane, the
closed manifolds let the cyclic phase (colour) wrap continuously without
cutting the loop; markers separate proliferating from non-proliferating
cells. Paper~II, Figure~2.}{fig:rgd-cell-cycle}

\noindent The spherical model gives closer agreement with the estimated
phase distances than the plane or torus, with similar reconstruction
accuracy. Test Pearson correlation between latent and cyclic phase
distances is $0.60\pm0.03$ on the sphere, compared with $0.52\pm0.03$
on the plane and $0.52\pm0.07$ on the torus. Test reconstruction MSE
rounds to $0.18$ for all three models (five initialisations;
Paper~II, Table~1).

\clearpage
\section{Mitochondrial lineages}
\label{sec:rgd-mitochondria}
\enlargethispage{1.2\baselineskip}

Human mitochondrial DNA is special: it passes from mother to child without being mixed with paternal DNA. Over generations, mutations accumulate along these maternal lineages. Groups of related sequences, called haplogroups, record this branching history. That tree-like structure motivates our choice of a \textit{hyperbolic} latent space, which can be viewed as a smooth, continuous counterpart to a tree because its volume grows exponentially with radius, matching how branches multiply with depth \parencite{krioukov2010hyperbolic}.

\medskip
\noindent We encode each sequence by its mutations relative to a reference genome
and train RGD to reconstruct these encodings. \Cref{fig:rgd-mitochondrial-comparison}
compares UMAP, Euclidean RGD and hyperbolic RGD.

\RGDResultBlock{figure}{\includegraphics[width=76mm]{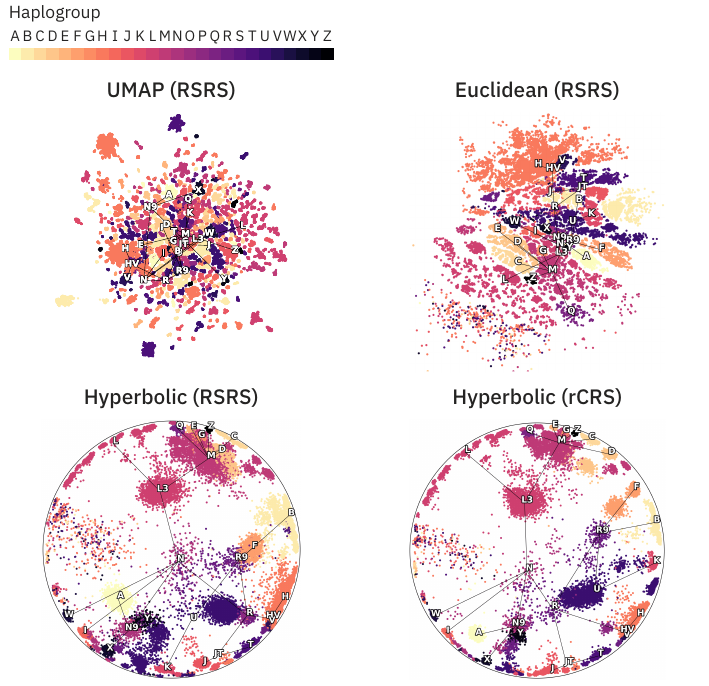}}{Haplogroup labels mark medians; reference lineage edges are overlaid
after fitting. The disks show projections of Lorentz latents
(curvature $-0.2$, $\sigma=0.5$). Paper~II, Figure~5.}{fig:rgd-mitochondrial-comparison}

\noindent UMAP separates some haplogroups, but their connections are
crowded in the centre. Euclidean RGD spreads the groups out more. In the
hyperbolic representations, the main branches are easier to follow:
\lf{L3} connects to M and N, with R within the N lineage.

\medskip
\noindent The disk plots use RSRS, a reconstructed ancestral sequence, and rCRS,
the revised Cambridge reference sequence. The reference changes the mutation
encodings and which sequences pass filtering, but the broad arrangement
of haplogroups is similar.

\clearpage
\enlargethispage{1.4\baselineskip}
\noindent\textbf{A tree from learned distances.}
We construct a tree by applying neighbour joining \parencite{saitou1987neighbor}
to Lorentz distances between 300 sampled representations. Many haplogroups
form branches similar to the reference lineages
(\cref{fig:rgd-mitochondrial-tree}), although the tree uses only distances
learned through reconstruction.

\vspace{-4.5mm}
\RGDWideBlock{figure}{\raggedleft\captionsetup{skip=3pt}%
\includegraphics[trim=19bp 3bp 2bp 4bp,clip,width=130mm]{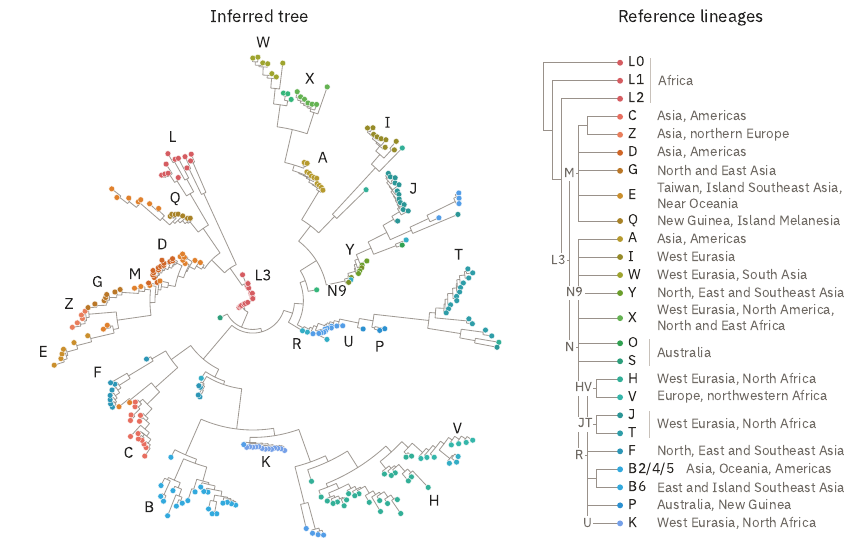}}{Tree inferred from learned Lorentz distances, compared with reference
mitochondrial lineages and their broad geographic distributions. Colours
follow the reference-tree order. Inferred tree adapted from Paper~II,
Figure~6.}{fig:rgd-mitochondrial-tree}
\vspace{-6pt}

\section{Scaling to higher dimensions}
\label{sec:rgd-scaling}

We tested 5, 50 and 500 latent dimensions on all 10,789 fibroblast genes.
RGD's runtime grew modestly in all three geometries. The spherical and
hyperbolic variational baselines broke down numerically at higher dimensions
(\cref{tab:rgd-scaling}). Paper~II also reports evaluations of generative
fidelity, reconstruction accuracy and downstream predictions from representations.

\RGDWideBlock{table}{\centering
\fontsize{9}{10.8}\selectfont
\addfontfeatures{Numbers={Lining,Tabular}}
\setlength{\tabcolsep}{3.5pt}
\setlength{\heavyrulewidth}{.5pt}
\setlength{\lightrulewidth}{.3pt}
\setlength{\cmidrulewidth}{.25pt}
\newcommand{\RGDTime}[2]{#1{\fontsize{6.5}{7.7}\selectfont\color{muted}\,$\pm$\,#2}}
\begin{tabularx}{\linewidth}{@{}r
 *{3}{>{\columncolor{black!4}\centering\arraybackslash}X}
 *{4}{>{\centering\arraybackslash}X}@{}}
\toprule
 & \multicolumn{3}{c}{RGD} & \multicolumn{2}{c}{$\Delta$VAE}
 & $\mathcal P$-VAE & Expl.\ RGD\\
\cmidrule(lr){2-4}\cmidrule(lr){5-6}
Latent $d$ & Eucl. & Sphere & Hyp. & Eucl. & Sphere & Hyp. & Hyp.\\
\midrule
5 & \RGDTime{0.21}{0.01} & \RGDTime{0.23}{0.02} & \RGDTime{0.25}{0.00}
  & \RGDTime{0.41}{0.02} & \RGDTime{0.60}{0.06} & \RGDTime{1.70}{0.11} & \RGDTime{7155}{174}\textsuperscript{3}\\
50 & \RGDTime{0.23}{0.03} & \RGDTime{0.24}{0.01} & \RGDTime{0.27}{0.00}
   & \RGDTime{0.45}{0.05} & \RGDTime{0.89}{0.02} & breaks\textsuperscript{2} & infeasible\textsuperscript{3}\\
500 & \RGDTime{0.26}{0.01} & \RGDTime{0.33}{0.01} & \RGDTime{0.39}{0.01}
    & \RGDTime{0.70}{0.03} & breaks\textsuperscript{1} & breaks\textsuperscript{2} & infeasible\textsuperscript{3}\\
\bottomrule
\end{tabularx}
}{Seconds per epoch with geometric noise (mean $\pm$ s.d.\ over 100
 epochs after warm-up; one Xeon Gold 6430 core; decoder $[64,128,256]$).
 Baselines: $\Delta$VAE \parencite{perezrey2020diffusion}, $\mathcal P$-VAE
 \parencite{mathieu2019continuous} and explicit RGD \parencite{lee2023explicit}.
 \textsuperscript{1}\,Manifold volume involves a factorial in $d$.
 \textsuperscript{2}\,Numerical instability.
 \textsuperscript{3}\,Prohibitively slow. Paper~II, Table~5.}{tab:rgd-scaling}

\endgroup

\ChapterPaper{III}
\titlespacing*{\chapter}{0pt}{-6mm}{2mm}
\chapter[Attention across genomes]{Attention\\across genomes}
\label{ch:ragenome}
\titlespacing*{\chapter}{0pt}{9mm}{6mm}
\ChapterLead{Combining long sequences with evolutionary context.}

\begingroup
\setlength{\textfloatsep}{12pt plus 2pt minus 2pt}
\setlength{\intextsep}{6pt plus 2pt minus 2pt}
\captionsetup{skip=4pt}
\setlength{\abovedisplayskip}{6pt plus 2pt minus 2pt}
\setlength{\belowdisplayskip}{6pt plus 2pt minus 2pt}
\enlargethispage{\baselineskip}

\noindent The genomes of other species help us interpret our own. Comparing
homologous sequences reveals which regions have been conserved through
evolution, providing clues to their function and to the effects of
mutations. But interpreting DNA also requires enough sequence context
to recognise structures such as genes, whose features can lie thousands
of bases apart. Existing models that learn directly from alignments
have largely been limited to short windows.

\medskip
\noindent In Paper~III, we develop RAGenome\sidenote{My main contributions were to the attention mechanism and
species conditioning.}
to learn from long human DNA sequences together with aligned homologues
\parencite{ragenome2026}. The model retrieves sequences from a
whole-genome alignment of 100 vertebrates and uses them alongside the
human sequence to predict masked bases.

\section{Attention within and between species}
\label{sec:ragenome-attention}

Local attention first builds representations within each species using
a sliding window of 512 bases. Each retrieved base thus carries
information about its surroundings. Cross-attention then updates only
the human query using all retrieved representations; further local
layers combine this information with the query context
(\cref{fig:ragenome-attention}). The model uses six local layers, three
cross-attention layers and six further local layers.

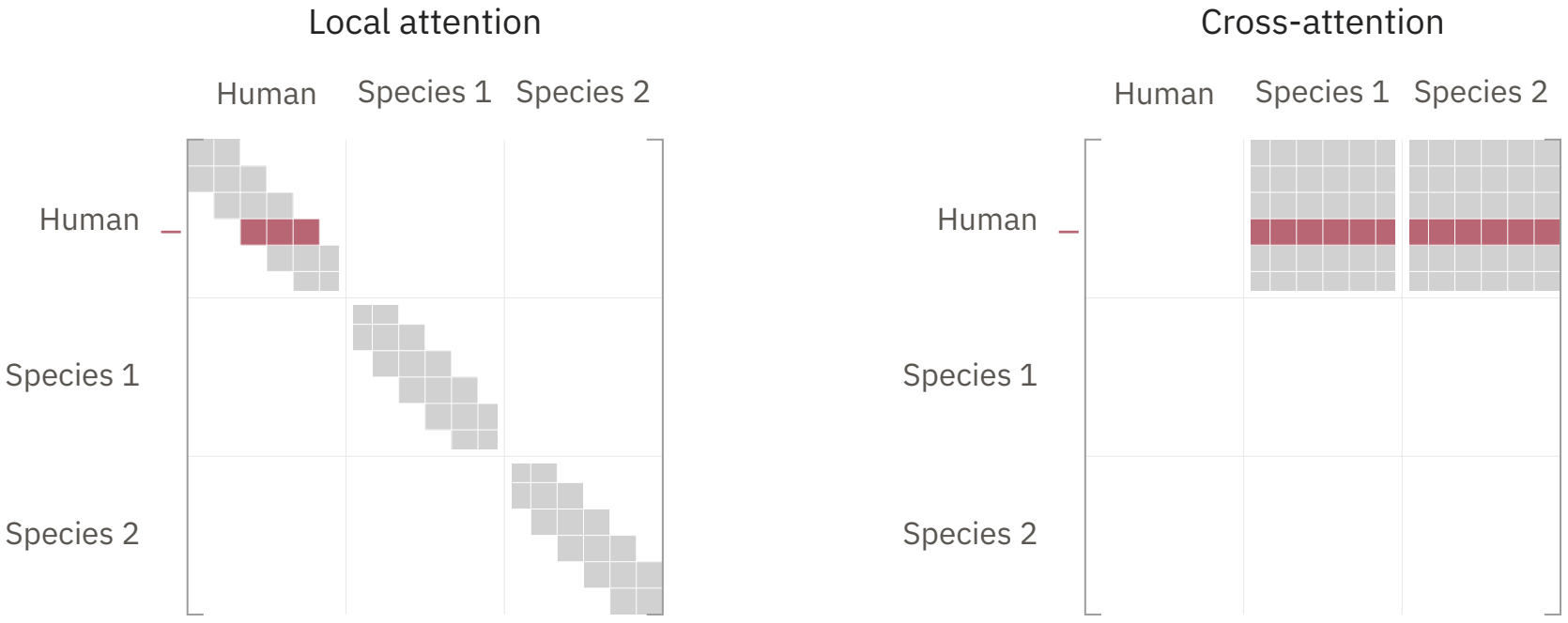
\begin{figure}[!ht]
\strictpagecheck
\begin{adjustwidth*}{0pt}{-\dimexpr\marginparwidth+\marginparsep\relax}
\centering
\scalebox{0.93}{
\begin{tikzpicture}[x=1mm,y=1mm,inner sep=0pt,
  title/.style={font=\footnotesize\sffamily,text=ink},
  lab/.style={font=\scriptsize\sffamily,text=muted},
  bracket/.style={draw=ink!45,line width=.4pt,line cap=rect}]
  \foreach \offset/\heading in {22/{Local attention},90/{Cross-attention}}{
    \node[title] at ({\offset+18},45) {\heading};
    \foreach \x/\txt in {6/Human,18/{Species 1},30/{Species 2}}{
      \node[lab] at ({\offset+\x},39.5) {\txt};
    }
    \foreach \y/\txt in {30/Human,18/{Species 1},6/{Species 2}}{
      \node[lab,anchor=east] at ({\offset-3.5},\y) {\txt};
    }
  }

  \foreach \s in {0,1,2}{
    \foreach \i in {0,...,5}{
      \foreach \j in {0,...,5}{
        \ifnum\numexpr\i-\j\relax<2
          \ifnum\numexpr\j-\i\relax<2
            \fill[ink!21] ({22+12*\s+2*\j},{36-12*\s-2*\i})
              rectangle ++(2,-2);
          \fi
        \fi
      }
    }
  }
  \fill[accent!72] (26,28) rectangle (32,30);
  \fill[ink!21] (102,24) rectangle (126,36);
  \fill[accent!72] (102,28) rectangle (126,30);

  \foreach \v in {1,...,17}{
    \draw[white,line width=.2pt] ({22+2*\v},0)--({22+2*\v},36);
    \draw[white,line width=.2pt] (22,{2*\v})--(58,{2*\v});
  }
  \foreach \j in {1,...,11}{
    \draw[white,line width=.2pt] ({102+2*\j},24)--({102+2*\j},36);
  }
  \foreach \i in {1,...,5}{
    \draw[white,line width=.2pt] (102,{24+2*\i})--(126,{24+2*\i});
  }

  \foreach \offset in {22,90}{
    \foreach \boundary in {12,24}{
      \fill[white] ({\offset+\boundary-.5},0) rectangle ++(1,36);
      \fill[white] (\offset,{\boundary-.5}) rectangle ++(36,1);
    }
    \foreach \boundary in {12,24}{
      \draw[ink!10,line width=.2pt] ({\offset+\boundary},0)--({\offset+\boundary},36);
      \draw[ink!10,line width=.2pt] (\offset,\boundary)--({\offset+36},\boundary);
    }
    \draw[bracket] ({\offset+1.15},36)--(\offset,36)--(\offset,0)--({\offset+1.15},0);
    \draw[bracket] ({\offset+34.85},36)--({\offset+36},36)--({\offset+36},0)--({\offset+34.85},0);
    \draw[accent!72,line width=.55pt] ({\offset-2},29)--({\offset-.5},29);
  }
\end{tikzpicture}}\par
\caption{Local and cross-attention masks. Local attention links nearby bases
within each species; cross-attention lets the human query attend across all
retrieved species. Red marks one human base.}
\label{fig:ragenome-attention}
\end{adjustwidth*}
\end{figure}

\noindent Taxonomy embeddings are added to each base's representation so
that the model can distinguish species. For one attention head, with
species $s=0$ denoting the human query,
\begin{equation}
\begin{aligned}
 \operatorname{Local}^{(s)}_i
  &=\operatorname{Attn}\!\left(q_i^{(s)},K_{\mathcal W(i)}^{(s)},V_{\mathcal W(i)}^{(s)}\right),\\
 \operatorname{Cross}_i
  &=\operatorname{Attn}\!\left(q_i^{(0)},K^{\mathrm{ret}},V^{\mathrm{ret}}\right).
\end{aligned}
\label{eq:ragenome-attention}
\end{equation}
Here $q$, $K$ and $V$ are queries, keys and values computed from hidden
representations. $\mathcal W(i)$ selects a window within the gap-free
sequence; ``ret'' denotes all retrieved positions. Attention forms a
softmax-weighted average of values using the scores below.

\section{Removing gaps, preserving alignment}
\label{sec:ragenome-alignment}
\enlargethispage{\baselineskip}

In the whole-genome alignment, 73\% of entries are gaps. RAGenome removes
them while keeping each base's original alignment column $c_i$.
\Cref{fig:ragenome-alignment} shows why positions in the packed sequences
alone would no longer identify aligned bases.

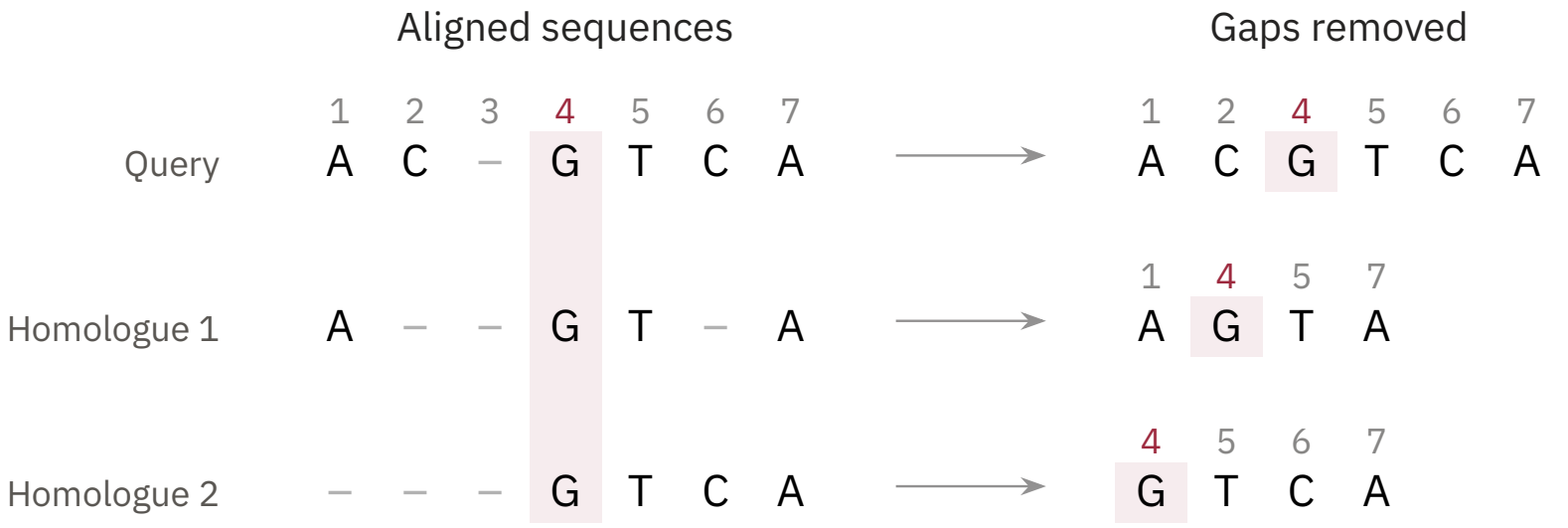
\begin{figure}[!ht]
\centering
\begin{tikzpicture}[x=1mm,y=1mm,inner sep=0pt,outer sep=0pt,
  title/.style={font=\footnotesize\sffamily,text=ink,
    text height=.7em,text depth=0pt},
  lab/.style={font=\scriptsize\sffamily,text=muted,
    text height=.7em,text depth=0pt},
  base/.style={font=\small\sffamily,text height=.7em,text depth=0pt},
  colnum/.style={font=\scriptsize\sffamily\addfontfeatures{Numbers=Tabular},
    text=ink!55,text height=.7em,text depth=0pt}]
  \node[title] at (39,31) {Aligned sequences};
  \node[title] at (90.5,31) {Gaps removed};
  \foreach \y/\name in {22/Query,11/{Homologue 1},0/{Homologue 2}}{
    \node[lab,anchor=east] at (16,\y) {\name};
  }
  \fill[accent!9] (36.6,-2.4) rectangle (41.4,23.6);
  \foreach \x/\y in {88/22,83/11,78/0}{
    \fill[accent!9] ({\x-2.4},{\y-2.4}) rectangle ++(4.8,4.0);
  }
  \foreach \c in {1,...,7}{
    \ifnum\c=4
      \node[colnum,text=accent] at ({19+5*\c},25.5) {\c};
    \else
      \node[colnum] at ({19+5*\c},25.5) {\c};
    \fi
  }
  \foreach \c/\b in {1/A,2/C,3/{\textcolor{ink!35}{--}},4/G,5/T,6/C,7/A}{
    \node[base] at ({19+5*\c},22) {\b};
  }
  \foreach \c/\b in {1/A,2/{\textcolor{ink!35}{--}},3/{\textcolor{ink!35}{--}},4/G,5/T,6/{\textcolor{ink!35}{--}},7/A}{
    \node[base] at ({19+5*\c},11) {\b};
  }
  \foreach \c/\b in {1/{\textcolor{ink!35}{--}},2/{\textcolor{ink!35}{--}},3/{\textcolor{ink!35}{--}},4/G,5/T,6/C,7/A}{
    \node[base] at ({19+5*\c},0) {\b};
  }
  \foreach \y in {22,11,0}{
    \draw[-{Stealth[length=1.7mm,width=1.2mm]},ink!50,line width=.45pt]
      (61,\y)--(71,\y);
  }
  \foreach \y/\sequence in {
    22/{1/A,2/C,4/G,5/T,6/C,7/A},
    11/{1/A,4/G,5/T,7/A},
    0/{4/G,5/T,6/C,7/A}}{
    \foreach \c/\b [count=\i from 0] in \sequence{
      \node[base] at ({78+5*\i},\y) {\b};
      \ifnum\c=4
        \node[colnum,text=accent] at ({78+5*\i},{\y+3.5}) {\c};
      \else
        \node[colnum] at ({78+5*\i},{\y+3.5}) {\c};
      \fi
    }
  }
\end{tikzpicture}
\caption{Removing gaps while preserving the original alignment positions.}
\label{fig:ragenome-alignment}
\end{figure}

\noindent Both attention types use the alignment columns in rotary position
embeddings \parencite[RoPE;][]{su2024roformer}. For query $i$ and key $j$, the score is
\begin{equation}
 a_{ij}=\frac{(R_{c_i}q_i)^{\mathsf T}(R_{c_j}k_j)}{\sqrt d},
 \label{eq:ragenome-score}
\end{equation}
where $R_c$ rotates the positional dimensions and $d$ is the head width.
The relative rotation depends on $c_j-c_i$, so aligned bases still have
zero positional offset even after packing.

\medskip
\noindent Species are sampled across phylogenetic clades, excluding the query's
clade. With query length $L$, retrieved length $B$ and window width $w$,
local attention evaluates $O(w(L+B))$ token pairs per layer and
cross-attention $O(LB)$, versus $O((L+B)^2)$ for dense attention.
The final model uses a 13,312-base query and an 80,000-base retrieval
budget, without truncating the last species.

\section{The effect of context}
\label{sec:ragenome-results}

For gene finding on BEND \parencite{marin2024bend}, a small classifier uses
frozen RAGenome representations to label each base by its role in a gene.
For ClinVar missense variants
\parencite{landrum2014clinvar}, the log-likelihood ratio of reference and
alternate alleles ranks pathogenic against benign variants, without
fitting a classifier.

\medskip
\noindent Training starts with 1,024-base sequences from conserved regions.
Later stages expand genome coverage and extend the context to 4,096
and 13,312 bases. Gene-finding performance improves across these stages,
while \mbox{variant} classification stays close to $0.87$ AUROC
(\cref{fig:ragenome-stages}).\sidenote{MCC (Matthews correlation
coefficient) measures agreement between predicted and true labels;
1 is perfect agreement.
\par
AUROC (area under the receiver operating characteristic curve) measures
how well pathogenic variants rank above benign ones;
0.5 is chance level.}
\par\enlargethispage{\baselineskip}

\begin{figure}[!ht]
\centering
\input{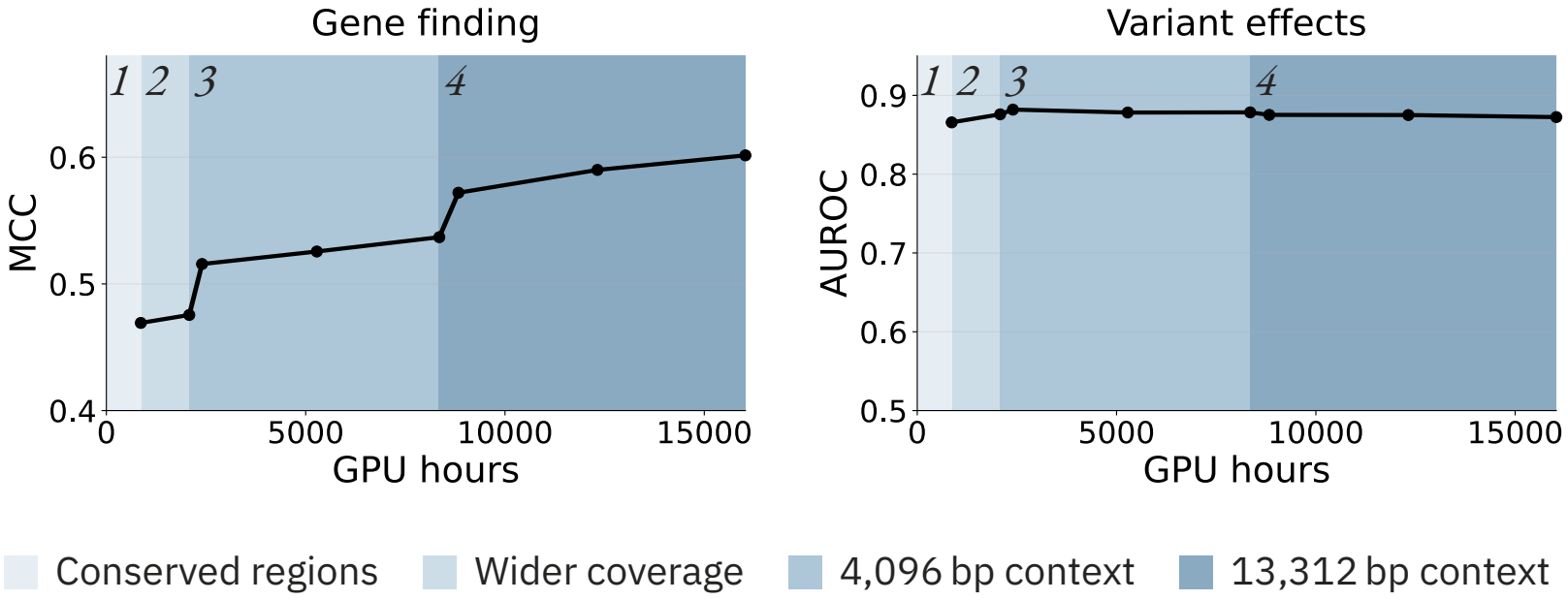}
\caption{Gene finding and variant classification across four training
stages. The first two stages use a 1,024\,bp context. Adapted from Paper~III.}
\label{fig:ragenome-stages}
\end{figure}

\noindent Giving the final trained model more sequence context also improves
gene finding: MCC rises from $0.53$ to $0.57$ to $0.60$ as the input length
increases from 1,024 to 4,096 to 13,312 bases.

\begin{table}[!ht]
\centering
\normalsize\sffamily
\setlength{\tabcolsep}{2.5pt}
\begingroup
\addfontfeatures{Numbers={Lining,Tabular}}
\renewcommand{\arraystretch}{1.00}
\arrayrulecolor{ink!55}
\begin{tabular*}{\linewidth}{@{\extracolsep{\fill}}lcccc@{}}
\toprule[.5pt]
& GPN-Star & NT-MS & Evo2 & RAGenome\\[-4pt]
& {\footnotesize\color{muted}200\,M}
& {\footnotesize\color{muted}2.5\,B}
& {\footnotesize\color{muted}7\,B}
& {\footnotesize\color{muted}168\,M}\\[1pt]
\midrule[.3pt]
Gene finding & 0.45 & 0.66 & \textbf{0.81} & 0.60\\
ClinVar & \textbf{0.92} & 0.57 & 0.80 & 0.87\\
Chromatin accessibility & 0.77 & 0.75 & {\color{muted}--} & \textbf{0.80}\\
Histone modification & 0.79 & 0.77 & {\color{muted}--} & \textbf{0.81}\\
CpG methylation & 0.93 & 0.92 & {\color{muted}--} & \textbf{0.95}\\
\bottomrule[.5pt]
\end{tabular*}
\arrayrulecolor{black}
\endgroup
\rmfamily
\caption{Genomic prediction performance (AUROC; MCC for gene finding).
The last three tasks use shared subsets. From Paper~III and its rebuttal.}
\label{tab:ragenome-comparison}
\end{table}

\noindent RAGenome improves gene finding over the 128-base GPN-Star model, though
GPN-Star is stronger on ClinVar and \lf{Evo2} leads on gene finding.
On the three additional BEND tasks, RAGenome scores higher than both
GPN-Star and NT-MS (\cref{tab:ragenome-comparison}).
\endgroup

\ChapterPaper{IV}
\titlespacing*{\chapter}{0pt}{-9mm}{3mm}
\chapter{Joint discrete diffusion}
\label{ch:jodd}
\titlespacing*{\chapter}{0pt}{9mm}{6mm}
\ChapterLead{Generating text in fewer steps.}

\noindent Language does not have to be generated one token at a time.
Diffusion models\marginpar{\vspace*{0.5mm}%
\begin{tikzpicture}[x=1mm,y=1mm,line cap=round,line join=round,
  hdr/.style={font=\sffamily\fontsize{7.8}{9}\selectfont,
    text=ink,inner sep=0pt},
  tok/.style={font=\sffamily\fontsize{7.4}{8.5}\selectfont,
    inner sep=0pt},
  mask/.style={draw=rulegray,line width=.35pt,densely dashed,
    fill=ink!2,rounded corners=.65pt},
  fixed/.style={draw=ink!24,line width=.3pt,
    fill=ink!5,rounded corners=.65pt},
  newtok/.style={draw=accent!75,line width=.42pt,
    fill=accent!11,rounded corners=.65pt}]


 \node[hdr,anchor=south west] at (0,43.8) {Autoregressive LLM};

 \foreach \ry/\sA/\sB/\sC/\sD in {
   38.2/1/0/0/0,
   33.1/2/1/0/0,
   28.0/2/2/1/0,
   22.9/2/2/2/1}{
   \foreach \tx/\tw/\word/\st in {
     0.0/6.8/The/\sA,
     7.7/6.6/sea/\sB,
     15.2/4.8/is/\sC,
     20.9/8.6/calm/\sD}{
     \pgfmathsetmacro{\cx}{\tx+0.5*\tw}
     \pgfmathsetmacro{\cy}{\ry+2.0}
     \ifnum\st=1
       \draw[newtok] (\tx,\ry) rectangle ++(\tw,4.0);
       \node[tok,text=accent!90!ink] at (\cx,\cy) {\word};
     \else\ifnum\st=2
       \draw[fixed] (\tx,\ry) rectangle ++(\tw,4.0);
       \node[tok,text=ink!78] at (\cx,\cy) {\word};
     \fi\fi
   }
 }

 \draw[rulegray!80,line width=.3pt] (0,19.7) -- (29.5,19.7);

 \node[hdr,anchor=south west] at (0,15.8) {Diffusion LLM (dLLM)};

 \foreach \ry/\sA/\sB/\sC/\sD in {
   10.2/0/0/0/0,
    5.1/0/1/0/1,
    0.0/1/2/1/2}{
   \foreach \tx/\tw/\word/\st in {
     0.0/6.8/The/\sA,
     7.7/6.6/sea/\sB,
     15.2/4.8/is/\sC,
     20.9/8.6/calm/\sD}{
     \pgfmathsetmacro{\cx}{\tx+0.5*\tw}
     \pgfmathsetmacro{\cy}{\ry+2.0}
     \ifnum\st=0
       \draw[mask] (\tx,\ry) rectangle ++(\tw,4.0);
       \node[tok,text=ink!38] at (\cx,\cy) {?};
     \else\ifnum\st=1
       \draw[newtok] (\tx,\ry) rectangle ++(\tw,4.0);
       \node[tok,text=accent!90!ink] at (\cx,\cy) {\word};
     \else
       \draw[fixed] (\tx,\ry) rectangle ++(\tw,4.0);
       \node[tok,text=ink!78] at (\cx,\cy) {\word};
     \fi\fi
   }
 }

 \pgfresetboundingbox
 \path[use as bounding box] (0,0) rectangle (29.5,46.2);
\end{tikzpicture}%
\par
 \vspace{1.4mm}%
 \NoteTextStyle\hyphenpenalty=50\exhyphenpenalty=50
 Autoregressive LLMs write one token left to right; masked dLLMs reveal
 several per step (red) in any order. Other types may instead revise
 random tokens rather than unmasking.\par} can predict many missing tokens with a single network
evaluation, but typically sample them independently. Often, this means combining incompatible words, even when individual predictions might be accurate. Revealing fewer tokens at a time reduces this problem --- but naturally at the cost of
more model evaluations. We keep the large language model fixed and train a
small joint model to predict which tokens belong together. The aim is
to generate coherent text in fewer network calls while keeping the
additional computation small enough to give a speedup in practice.

\section{A joint distribution at each step}

In Paper~IV, we introduce joint discrete diffusion (JoDD), which learns
a joint distribution over the missing tokens while keeping sampling
inexpensive \parencite{joint2026}.

\begingroup
\setlength{\intextsep}{4pt plus 2pt minus 2pt}
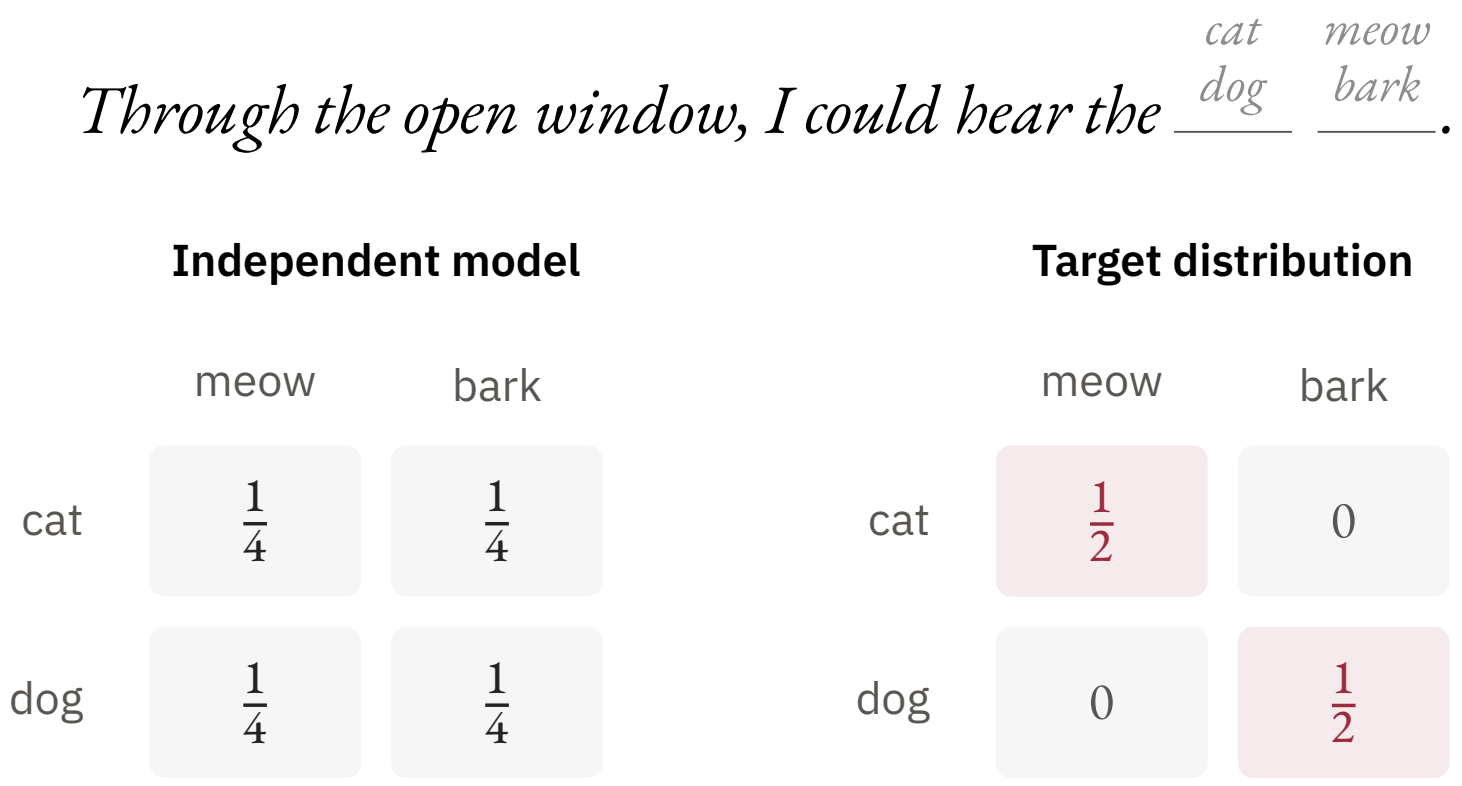
\begin{figure}[!ht]
\centering
{%
\fontsize{13}{16}\selectfont\itshape
\newcommand{\wordblank}[2]{%
  \vbox{\offinterlineskip\hsize=7.8mm
    \fontsize{9.5}{9.8}\selectfont\color{ink!52}%
    \hbox to \hsize{\hfil\strut#1\hfil}%
    \hbox to \hsize{\hfil\strut#2\hfil}%
    \kern2.5pt{\color{ink!78}\hrule height .35pt}}}
Through the open window, I could hear the
\wordblank{cat}{dog}\hspace{1.7mm}\wordblank{meow}{bark}\kern.09em.\par}
\vspace{3mm}
\begin{tikzpicture}[x=1mm,y=1mm,line cap=round]
\path[use as bounding box] (0,0) rectangle (107,39);
\foreach \offset/\heading/\matchedfill in {0/Independent model/ink!4,56/Target distribution/accent!10}{
 \begin{scope}[xshift=\offset mm]
  \node[font=\sffamily\bfseries\small] at (28,35) {\heading};
  \node[font=\sffamily\small,text=muted] at (20,27) {meow};
  \node[font=\sffamily\small,text=muted] at (36,27) {bark};
  \node[anchor=east,font=\sffamily\small,text=muted] at (10,18) {cat};
  \node[anchor=east,font=\sffamily\small,text=muted] at (10,6) {dog};
  \foreach \x/\y in {20/18,36/6}{
   \fill[\matchedfill,rounded corners=1mm] (\x-7,\y-5) rectangle (\x+7,\y+5);
  }
  \foreach \x/\y in {36/18,20/6}{
   \fill[ink!4,rounded corners=1mm] (\x-7,\y-5) rectangle (\x+7,\y+5);
  }
 \end{scope}
}
\foreach \x/\y in {76/18,92/6}{
 \node[text=accent,font=\fontsize{13}{15}\selectfont] at (\x,\y) {$\tfrac12$};
}
\foreach \x/\y in {92/18,76/6}{
 \node[text=muted,font=\small] at (\x,\y) {$0$};
}
\foreach \x in {20,36}{\foreach \y in {6,18}{
 \node[text=ink,font=\fontsize{13}{15}\selectfont] at (\x,\y) {$\tfrac14$};
}}
\end{tikzpicture}
\caption{Independent versus target joint distributions over the two masked
words above. Both share the same single-word frequencies, but only the
target distribution excludes incompatible pairs such as \emph{cat bark}.}
\label{fig:joint-distinction}
\end{figure}
\endgroup

\noindent For a masked input $z$, $u_i$ is the frozen network's token distribution
at missing positions, or a point mass at visible tokens. A trained head
adds neighbouring-pair weights $K_i$, giving the conditional random field
\begin{equation}
 Q_\theta(x\mid z)=\frac{1}{Z(z)}
 \prod_{i=1}^{L}u_i(x_i;z)
 \prod_{i=1}^{L-1}K_i(x_i,x_{i+1};z),
 \label{eq:joint-model}
\end{equation}
where $Z(z)$ is the normalising constant. We sample selected positions
jointly, holding visible tokens fixed. Pair weights are set to one across
fixed block boundaries; setting them all to one recovers independent sampling.

\medskip
\noindent For \emph{cat meow}, the head looks up \emph{cat} in table $A$ and
\emph{meow} in table $B$. Both tables are learned from frozen token
embeddings. Each row has 16 non-negative ReLU features. For
neighbouring tokens $c,d$, the pair weight is
\begin{equation}
 K_i(c,d;z)=1+16\eta_i\,A(c)^{\mathsf T} B(d).
 \label{eq:joint-kernel}
\end{equation}
The token features $A$ and $B$ are shared across positions. The head
sets the gate $\eta_i$ from the frozen network's hidden state at $i$.

\begingroup
\setlength{\intextsep}{4pt plus 2pt minus 2pt}
\begin{figure}[!ht]
\strictpagecheck
\begin{adjustwidth*}{0pt}{-\dimexpr\marginparwidth+\marginparsep\relax}
\centering
\resizebox{.85\linewidth}{!}{
\begin{tikzpicture}[x=1mm,y=1mm,inner sep=0pt,
  entry/.style={font=\footnotesize},
  matrixtitle/.style={anchor=base,font=\footnotesize\sffamily,text=ink!80},
  dimension/.style={anchor=north east,font=\scriptsize,text=ink!52},
  bracket/.style={draw=ink!85,line width=.48pt,line cap=rect}]
  \def\featurespan{30}
  \def\vocabspan{48}
  \newcommand{\factoroutline}[2]{%
    \draw[bracket] (1.2,{#2/2}) -- (0,{#2/2}) --
      (0,{-#2/2}) -- (1.2,{-#2/2});
    \draw[bracket] ({#1-1.2},{#2/2}) -- (#1,{#2/2}) --
      (#1,{-#2/2}) -- ({#1-1.2},{-#2/2});
  }
  \node[anchor=east] at (-1.6,0) {$K_i={}$};

  \begin{scope}
    \node[matrixtitle] at (15,27) {Tokens-to-features};
    \node[dimension] at (30,-25.4) {$V\times\mathit{17}$};
    \fill[ink!6] (0,-24) rectangle (3.8,24);
    \fill[accent!6] (3.8,-24) rectangle (30,24);
    \fill[ink!14] (0,15.5) rectangle (3.8,24);
    \fill[accent!16] (3.8,15.5) rectangle (30,24);
    \foreach \y/\token in {19.75/{\textit{cat}},10.5/{\textit{dog}},1.25/{c_3},-19.75/{c_V}}{
      \node[entry] at (1.9,\y) {$1$};
      \node[entry] at (9,\y) {$A_1(\token)$};
      \node[entry] at (16,\y) {$\cdots$};
      \node[entry] at (23.7,\y) {$A_{16}(\token)$};
    }
    \foreach \x in {1.9,9,23.7}{\node[entry] at (\x,-9.2) {$\vdots$};}
    \factoroutline{\featurespan}{\vocabspan}
  \end{scope}

  \node at (34,0) {$\cdot$};
  \begin{scope}[xshift=38mm]
    \node[matrixtitle] at (15,18) {Interaction strength};
    \node[dimension] at (30,-16.4) {$\mathit{17}\times\mathit{17}$};
    \foreach \k/\value/\shade in {0/{1}/ink,1/{16\eta_i}/accent,
                                    2/{\ddots}/accent,3/{16\eta_i}/accent}{
      \fill[\shade!7] ({7.5*\k},{15-7.5*\k})
        rectangle ++(7.5,-7.5);
      \node[entry,text=\shade] at ({7.5*\k+3.75},{11.25-7.5*\k}) {$\value$};
    }
    \node[entry,text=muted] at (26.25,11.25) {$0$};
    \node[entry,text=muted] at (3.75,-11.25) {$0$};
    \factoroutline{\featurespan}{\featurespan}
  \end{scope}

  \node at (72,0) {$\cdot$};
  \begin{scope}[xshift=76mm]
    \node[matrixtitle] at (24,18) {Features-to-tokens};
    \node[dimension] at (48,-16.4) {$\mathit{17}\times V$};
    \fill[ink!6] (0,7.5) rectangle (48,15);
    \fill[accent!6] (0,-15) rectangle (48,7.5);
    \fill[ink!14] (0,7.5) rectangle (15.4,15);
    \fill[accent!16] (0,-15) rectangle (15.4,7.5);
    \foreach \x/\token in {7.7/{\textit{meow}},22.0/{\textit{bark}},41.8/{d_V}}{
      \node[entry] at (\x,11.25) {$1$};
      \node[entry] at (\x,3.75) {$B_1(\token)$};
      \node[entry] at (\x,-3.75) {$\vdots$};
      \node[entry] at (\x,-11.25) {$B_{16}(\token)$};
    }
    \foreach \y in {11.25,3.75,-11.25}{\node[entry] at (32,\y) {$\cdots$};}
    \factoroutline{\vocabspan}{\featurespan}
  \end{scope}
\end{tikzpicture}}\par
\captionsetup{width=.96\linewidth,skip=4pt}
\caption{Rank-17 factorisation of $K_i$: a baseline channel (weight $1$) plus
16 feature channels scaled by $16\eta_i$. The highlighted \emph{cat} row and
\emph{meow} column give the pair weight (\cref{eq:joint-kernel}).}
\label{fig:joint-head}
\end{adjustwidth*}
\end{figure}

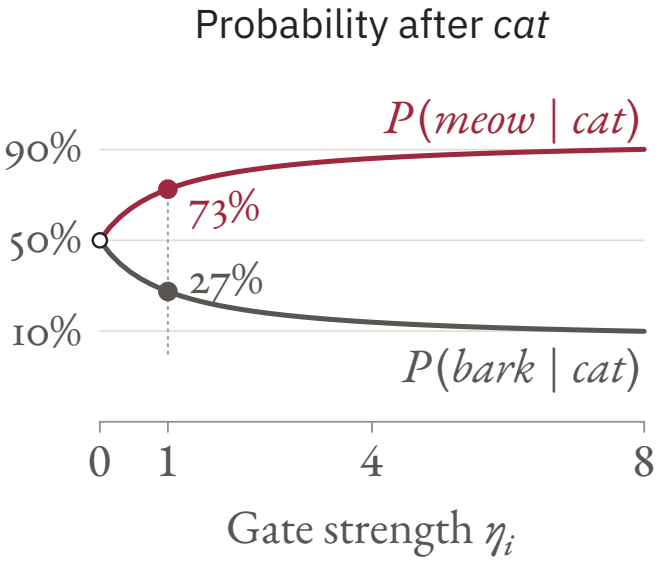
\begin{figure}[!ht]
\centering
\begin{minipage}[c]{.49\linewidth}
  \centering\begin{tikzpicture}[x=4.5mm,y=15mm,line cap=round,
  tick/.style={font=\footnotesize,text=muted,inner sep=0pt},
  outcome/.style={font=\footnotesize,inner sep=0pt}]
  \def\contrast{.95}
  \path (-1.65,0) (9.65,0);
  \node[anchor=base,font=\sffamily\footnotesize,text=ink,inner sep=0pt]
    at (4,1.39) {Probability after \textit{cat}};
  \foreach \p/\percent in {.1/10,.5/50,.9/90}{
    \node[tick,anchor=east] at (-.26,\p) {\percent\%};
    \draw[rulegray!75,line width=.3pt] (0,\p) -- (8,\p);
  }
  \foreach \sign/\shade in {1/accent,-1/muted}{
    \draw[\shade,line width=.95pt] plot[domain=0:8,samples=55]
      (\x,{(1+\sign*\contrast^2*\x/(1+\x))/2});
  }
  \node[outcome,anchor=south east,text=accent] at (8,.92)
    {$P(\textit{meow}\mid\textit{cat})$};
  \node[outcome,anchor=north east,text=muted] at (8,.035)
    {$P(\textit{bark}\mid\textit{cat})$};
  \filldraw[fill=white,draw=ink,line width=.45pt] (0,.5) circle[radius=.47mm];
  \pgfmathsetmacro{\atOne}{(1+\contrast^2/2)/2}
  \draw[muted!55,densely dotted,line width=.4pt] (1,0) -- (1,\atOne);
  \fill[accent] (1,\atOne) circle[radius=.65mm];
  \fill[muted] (1,{1-\atOne}) circle[radius=.65mm];
  \node[tick,anchor=west] at (1.29,{1-\atOne+.045}) {27\%};
  \node[tick,anchor=west,text=accent] at (1.29,{\atOne-.085}) {73\%};
  \draw[muted!65,line width=.35pt] (0,-.30) -- (8,-.30);
  \foreach \g in {0,1,4,8}{
    \draw[muted!65,line width=.35pt] (\g,-.30) -- ++(0,-.045);
    \node[tick,anchor=north] at (\g,-.40) {$\g$};
  }
  \node[tick,anchor=north] at (4,-.68) {Gate strength $\eta_i$};
\end{tikzpicture}
\end{minipage}\hfill
\begin{minipage}[c]{.46\linewidth}
  \captionsetup{width=\linewidth,skip=0pt}
  \caption{Effect of the gate with fixed token features $A$ and $B$.
  At $\eta_i=0$, the words are independent. Here, increasing $\eta_i$
  strengthens their dependence.}
  \label{fig:joint-gate}
\end{minipage}
\end{figure}
\endgroup

\enlargethispage{\baselineskip}
\noindent Let $w_i(c)$ be the total weight of prefixes ending in $c$. Starting
from $w_1(c)=u_1(c;z)$, we compute $Z(z)$ from left to right,
\[
 w_{i+1}(d)=u_{i+1}(d;z)\sum_c w_i(c)\,K_i(c,d;z),
 \qquad Z(z)=\sum_d w_L(d).
\]
With a dense $K_i$, each of $V$ next tokens requires a sum over $V$
previous tokens. In \cref{fig:joint-head}, we first multiply the
prefix weights by the $V\times17$ matrix to get the total weight
and 16 weighted feature sums. The gate rescales the feature sums.
Multiplying by the $17\times V$ matrix then gives the sum above for
every next token. Each matrix--vector multiplication costs about $17V$
operations. At this fixed width, computing $Z(z)$ over $L$ positions takes $O(LV)$
operations, compared with $O(LV^2)$ for dense pair matrices.

\section{Learning to predict tokens together}
\enlargethispage{\baselineskip}

One way to train the head is to score the tokens that each denoising
step reveals. Summing their expected log probabilities over a denoising
schedule gives a lower bound on the log likelihood of the sequence.
For a masked passage $z$, let $Q$ be the model's joint prediction and
$R$ the revealed positions. The loss for this step is
\[
 \ell_R(Q;x)=-\log Q_R(x^R)
            =-\log\sum_{y:\,y^R=x^R}Q(y).
\]
The unrevealed tokens are summed out. This is the subset score used
in the finite-step diffusion objective.

In \cref{fig:joint-distinction}, the loss is the same for both independent
and joint models when we score only one word. Scoring the pair costs
the independent model an extra $\log 2$. If each missing position is
revealed independently with probability $r$,\marginpar{%
\includegraphics[width=\linewidth]{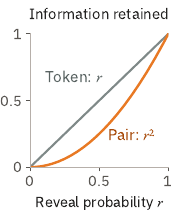}\par
\vspace{-1mm}
\NoteTextStyle The fraction of Fisher information kept when only some
tokens are revealed. Binary example from Paper~IV.\par}
regardless of the token's value,
the expected extra loss is only $r^2\log 2$.

For a true distribution $P$, the expected excess loss is
$\E_R[\KL(P_R\Vert Q_R)]$, where $P_R$ and $Q_R$ are the marginals
on the revealed positions. When $P$ and $Q$ are positive and factorise
over the same first-order Markov chain, Paper~IV proves
\begin{equation}
 r^2\KL(P\Vert Q)
 \;\le\;\E_R[\KL(P_R\Vert Q_R)]\;\le\;\KL(P\Vert Q).
 \label{eq:reveal-kl}
\end{equation}
The factor $r^2$ is sharp. The true joint distribution is still optimal for $r>0$,
but small reveal probabilities give dependence errors very little weight.

\medskip
\noindent Instead, we train with a reveal-all objective that scores all missing tokens together. Under this \emph{joint
reconstruction} loss, we draw $m$ uniformly from $1,\ldots,L$ and mask a
uniform set $U$ of $m$ positions in a sequence $x$ of length $L$.
For the resulting input $z$, the loss per missing token is
\begin{equation}
 \mathcal L_{\mathrm{JR}}
 =\E_{x,m,U}\!\left[-\frac1m\log Q_\theta(x^U\mid z)\right].
 \label{eq:joint-reconstruction}
\end{equation}
A single head can then be used with different numbers of denoising steps.

\clearpage
\section{Generation speed and quality}

Joint sampling adds work to each denoising step. We compared the time
needed to generate 256 tokens with the backbone model (Native)
and with JoDD, using one trained head per frozen backbone
across all step counts. We scored the continuations with \lf{Qwen2.5-7B} and
\lf{GPT-2-large}.
A lower negative log likelihood (NLL) means that the evaluator assigned
the text a higher probability. Scores are averaged per token for \lf{GPT-2}
and per byte for Qwen.

\begin{figure}[!ht]
\strictpagecheck
\begin{adjustwidth*}{0pt}{-\dimexpr\marginparwidth+\marginparsep\relax}
\centering
\captionsetup{width=\linewidth}
\includegraphics[width=\linewidth]{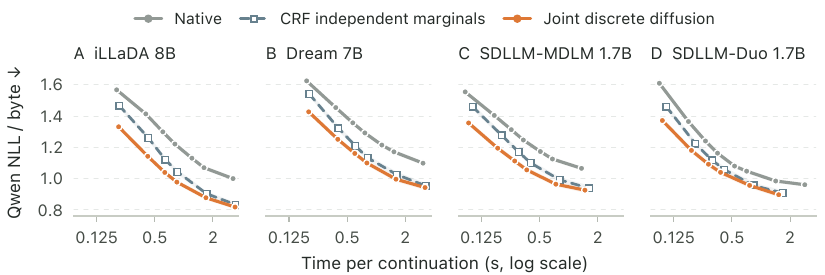}
\caption{Qwen NLL and generation time on four diffusion models
\parencite{illada2026,dream2025,sdllmmdlm2026,sdllmduo2026}. All methods
completed 32-token prefixes from the same 1,024 held-out passages. At
each step count the schedule was fixed within each backbone.
Time per continuation is the runtime of an eight-sequence batch divided
by eight, measured after warm-up on one \lf{MI250X} compute die. Intervals are pointwise 95\% bootstrap intervals.
From Paper~IV.}
\label{fig:joint-frontiers}
\end{adjustwidth*}
\end{figure}

\noindent On iLLaDA, Dream and SDLLM-MDLM, 16 JoDD steps gave lower NLL under
both evaluators than 32 Native steps. On SDLLM-Duo the corresponding
comparison was 64 against 128 steps.
Including the cost of the head, JoDD generated $1.84$--$1.91$ times as
many continuations per second in these comparisons.

\medskip
\noindent At four steps on iLLaDA, Native gave a Qwen NLL of $1.567$
nats per byte. Drawing the tokens independently from the trained head's
single-token marginals reduced this to $1.466$. Drawing them jointly
from the same head reduced it to $1.330$ (\cref{fig:joint-frontiers}).
Joint sampling thus accounted for more than half the improvement over Native
at this step count.

\clearpage
\begingroup
\setlength{\intextsep}{5pt plus 2pt minus 2pt}
\subsection{Maths, code, and human preference}
\enlargethispage{1.5\baselineskip}

In a separate experiment, we trained an iLLaDA head and low-rank adapters
together, using one checkpoint for text, maths and code. The maths and
code curves in \cref{fig:joint-shared-tasks} vary the confidence threshold
for revealing tokens after each network call.

\begin{figure}[!ht]
\strictpagecheck
\begin{adjustwidth*}{0pt}{-\dimexpr\marginparwidth+\marginparsep\relax}
\centering
\includegraphics[width=.91\linewidth,trim=4bp 4bp 2bp 3bp,clip]{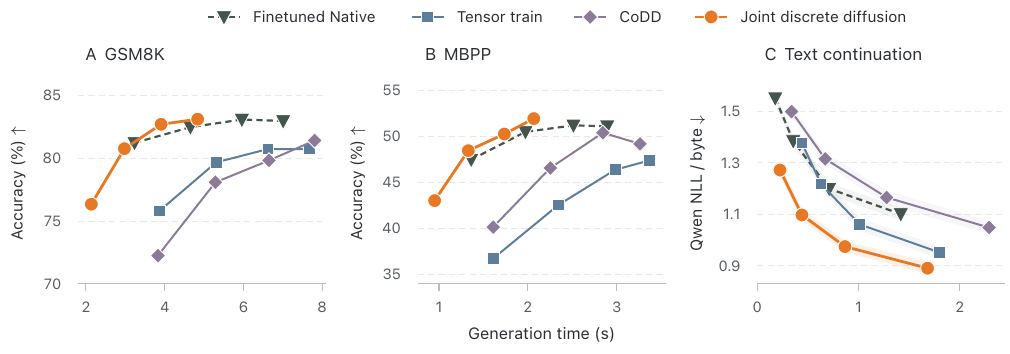}
\captionsetup{width=\linewidth}
\caption{\lf{iLLaDA 8B} across (A) maths on \lf{GSM8K}, (B) code on MBPP
and (C) text continuation (Qwen~NLL), comparing JoDD with fine-tuned
Native, Tensor train and CoDD. JoDD matched fine-tuned~Native on \lf{GSM8K}
(83.12\% vs.\ 83.09\% in 4.84 vs.\ 5.96\,s) and~\mbox{MBPP (51.94\% vs.\ 51.20\% in 2.07 vs.\ 2.51\,s)}. From~Paper~IV.}
\label{fig:joint-shared-tasks}
\end{adjustwidth*}
\end{figure}

\noindent Sixteen human participants compared text from JoDD and fine-tuned
baselines without knowing which model produced it. Against Native,
JoDD's win rate was 79\% at matched runtime and 69\% when Native
took $1.7$ times as long, with ties counted as half a win.
They preferred Native when it took $3.2$ times as long, and preferred
JoDD over competing joint approaches (\cref{fig:joint-readers}).

\vspace{0.5mm}
\begin{figure}[!ht]
\strictpagecheck
\begin{adjustwidth*}{0pt}{-\dimexpr\marginparwidth+\marginparsep\relax}
\centering
\includegraphics[width=.91\linewidth,trim=1bp 0 1bp 0,clip]{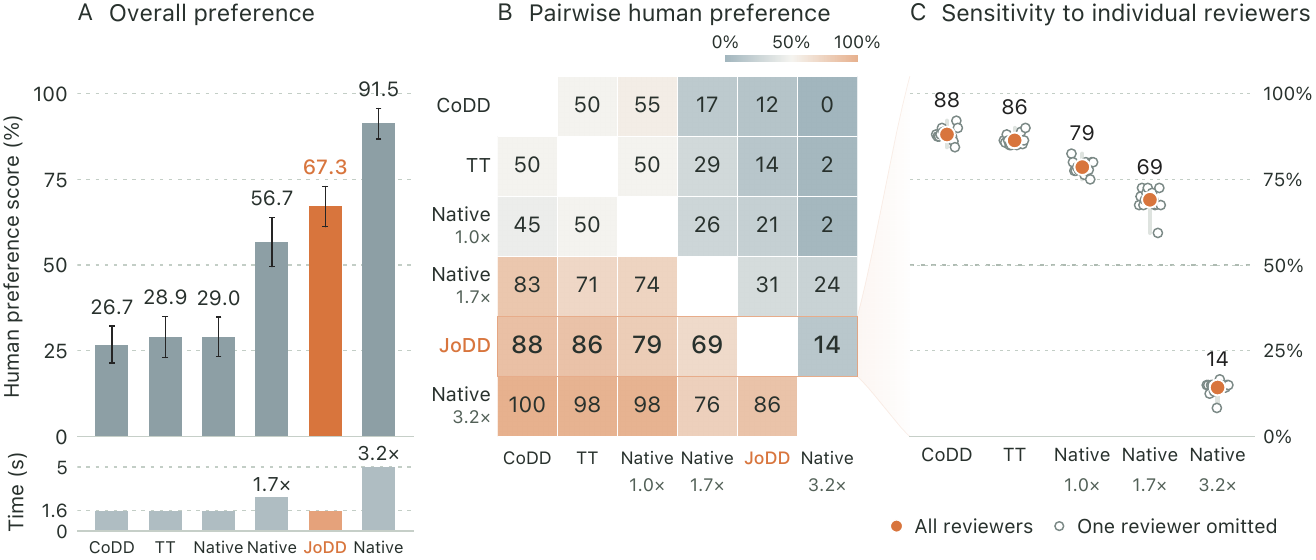}
\captionsetup{width=\linewidth}
\caption{Human readers saw the same prompt and the first 60 words of each
continuation (320 comparisons, ties worth half a win). (A) averages over
opponents and (B) compares pairs. (C) shows how the JoDD preference scores change
when individual participants are omitted. From Paper~IV.}
\label{fig:joint-readers}
\end{adjustwidth*}
\end{figure}

\clearpage
\endgroup
\subsection{Quality beyond lower token entropy}

A sampler that favours a few common tokens may produce text that is
easier for a language model to predict. We tested whether this could
explain JoDD's lower NLL. For each sampler, we pooled the tokens from
all its continuations and measured how concentrated their frequencies
were. If $\hat p(v)$ is the proportion of tokens equal to $v$, the
\emph{unigram entropy} is
\begin{equation}
 H_1 = -\sum_{v:\,\hat p(v)>0}\hat p(v)\log\hat p(v).
 \label{eq:joint-unigram-entropy}
\end{equation}

Holding JoDD's sampling temperature at one, we tuned each of the five
other samplers at every step count to match JoDD's unigram entropy
within $0.01$ nats, using only the token frequencies.

\begin{figure}[!ht]
\strictpagecheck
\begin{adjustwidth*}{0pt}{-\dimexpr\marginparwidth+\marginparsep\relax}
\centering
\includegraphics[width=\linewidth]{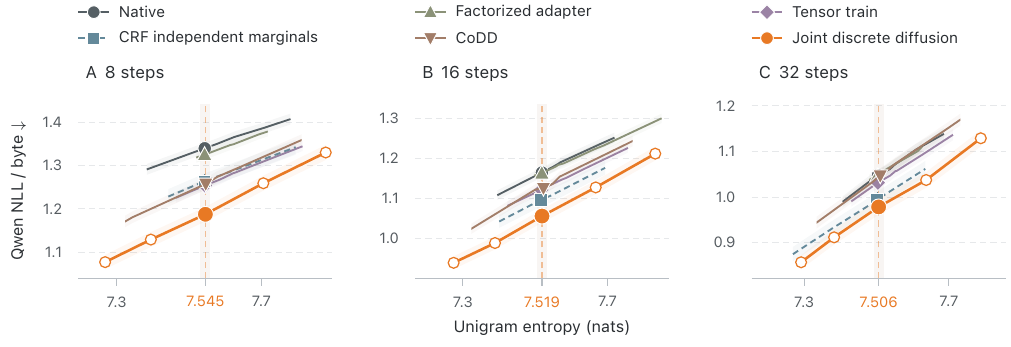}
\captionsetup{width=\linewidth}
\caption{Qwen NLL versus unigram entropy across temperature sweeps on
SDLLM-MDLM (1,024 prompts, 256-token continuations) at (A) 8, (B) 16 and
(C) 32 steps. Filled points mark all methods matched in \lf{GPT-2}
unigram entropy to JoDD at temperature one (dashed orange line).
From Paper~IV.}
\label{fig:joint-entropy-matched}
\end{adjustwidth*}
\end{figure}

\noindent At eight steps, the unigram entropies for JoDD and Native were $7.545$
and $7.543$ nats, yet Qwen NLL was still lower for JoDD ($1.187$ versus
$1.340$ nats per byte). Across
all three step counts, both Qwen and \lf{GPT-2} gave JoDD the lowest NLL of
the six methods, even at matched \mbox{unigram entropy}.

\clearpage
\subsection{Information from a revealed token}

The head assigns weights to neighbouring tokens, but a chain of such
pairs can also connect more distant positions. We measured how far
these dependencies extend in iLLaDA. First we calculated the mutual
information between two missing tokens under the fitted joint
distribution. This is the average reduction in uncertainty about one
token when the other is known. Adjacent tokens shared $1.00$ bit. At
a distance of three positions, this fell to $0.0068$ bits.

\begin{figure}[!ht]
\strictpagecheck
\begin{adjustwidth*}{0pt}{-\dimexpr\marginparwidth+\marginparsep\relax}
\centering
\captionsetup{width=\linewidth}
\includegraphics[width=\linewidth]{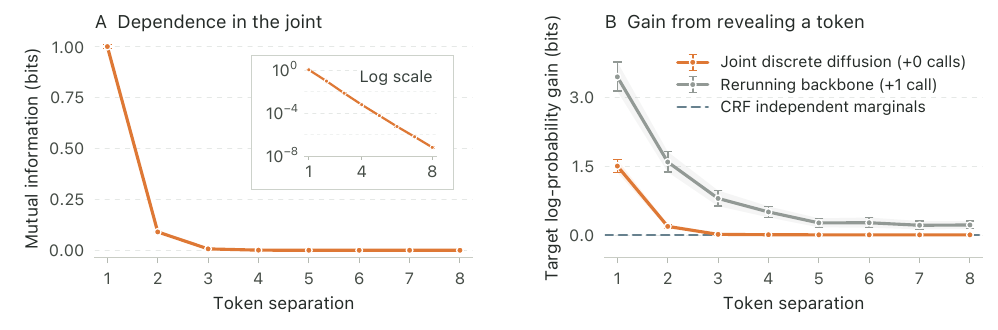}
\caption{Dependence between tokens at different distances in iLLaDA.
(A) shows mutual information under the model. (B) shows the change in log
probability of the correct token in held-out text. We used 256 passages
with a 32-token prefix and 128 masked positions, comparing tokens within
the same 32-token block. Bands show 95\% document-bootstrap intervals.
From Paper~IV.}
\label{fig:joint-locality}
\end{adjustwidth*}
\end{figure}

\noindent We then revealed a token from a held-out passage and measured how much
more likely the correct token $x_j$ became at another position. For
each method, the reduction in NLL, in bits, is
\begin{equation}
 \Delta\mathrm{NLL}_j
 =\log_2\frac{p_{\mathrm{after}}(x_j)}{p_{\mathrm{before}}(x_j)}.
 \label{eq:joint-reveal-gain}
\end{equation}
For the immediate neighbour, conditioning the joint distribution on the
revealed token gained $1.50$ bits on average, without running the
backbone again. Three positions away, the gain was only $0.011$ bits.
A fresh backbone evaluation gained $3.44$ and $0.79$ bits at those
same distances.

\medskip
\noindent These results suggest a useful division of work between the joint head and the backbone. The head coordinates nearby token choices at little additional cost, while a new backbone evaluation lets revealed tokens improve predictions further away. Modelling local dependencies is therefore enough for a small joint head to work well alongside a much larger diffusion model.

\ThesisPart
 {Models as scientific instruments}
 {Models as\\{\itshape scientific instruments}}
 {part:instruments}
 {instruments}
 {}
 {}
 {\PartRoute{ch:single-cell}{Interpreting single-cell models}
  \PartRoute{ch:oncodgd}{Interpreting a cancer model}
  \PartRoute{ch:bend2}{Can genomic models design DNA?}}

\ChapterPaper{V}
\titlespacing*{\chapter}{0pt}{-9mm}{3mm}
\chapter[Interpreting single-cell models]{Interpreting\\single-cell models}
\label{ch:single-cell}
\titlespacing*{\chapter}{0pt}{9mm}{6mm}
\ChapterLead{Looking beyond reconstruction to understand biology.}
\enlargethispage{6pt}

\noindent Single-cell models can learn from millions of cells, covering a vast amount of biological variation. In learning
to reconstruct gene expression, they capture how genes vary together
across different cell states. These relationships may contain information
about biological change that goes beyond the model's original task.
The aim of this work is to find out how much of that information we can
recover from a model that is already trained.

\medskip
\noindent In Paper V, we examine these relationships using derivatives of the decoder \parencite{cells2025}. Starting from a cell’s representation, we follow a direction that increases the predicted expression of one gene and examine how the other predictions change. Comparing these directions with observed differences between cell populations lets us investigate how individual genes relate to changes in cell state.

\section{Following a change in gene expression}

Let $y_i(z)$ be the decoder's predicted expression of gene $i$ at a
cell's latent position $z$.
Its gradient gives the direction in which
that prediction increases fastest. We take a small step in this direction,
\begin{equation}
 z_{t+1}=z_t+\delta\nabla_z y_i(z_t),\qquad \delta>0,
 \label{eq:cell-update}
\end{equation}
while keeping the decoder fixed. The arrows in \cref{fig:cells-census}
show directions of increasing predicted expression. A negative step
decreases expression instead.

For another gene $j$, the same step gives
\begin{equation}
 \Delta y_j=\delta\,\nabla y_j(z)^{\mathsf T}\nabla y_i(z)
 +O(\delta^2).
 \label{eq:cell-other-genes}
\end{equation}
Aligned gradients mean that the two predictions increase together;
opposing gradients mean that one increases as the other decreases.
These relationships vary with the cell's position.

\medskip
\noindent Paper~V studies 10,000 normal and type~2 diabetic pancreatic islet cells
using scVI, trained on 5.7 million mouse cells
\parencite{cellxgene_full}. We extract the cell embeddings and use the pretrained decoder.

\clearpage
\begin{figure}[!ht]
\strictpagecheck
\begin{adjustwidth*}{0pt}{-\dimexpr\marginparwidth+\marginparsep\relax}
\centering
\makebox[\linewidth][c]{\includegraphics[width=150mm]{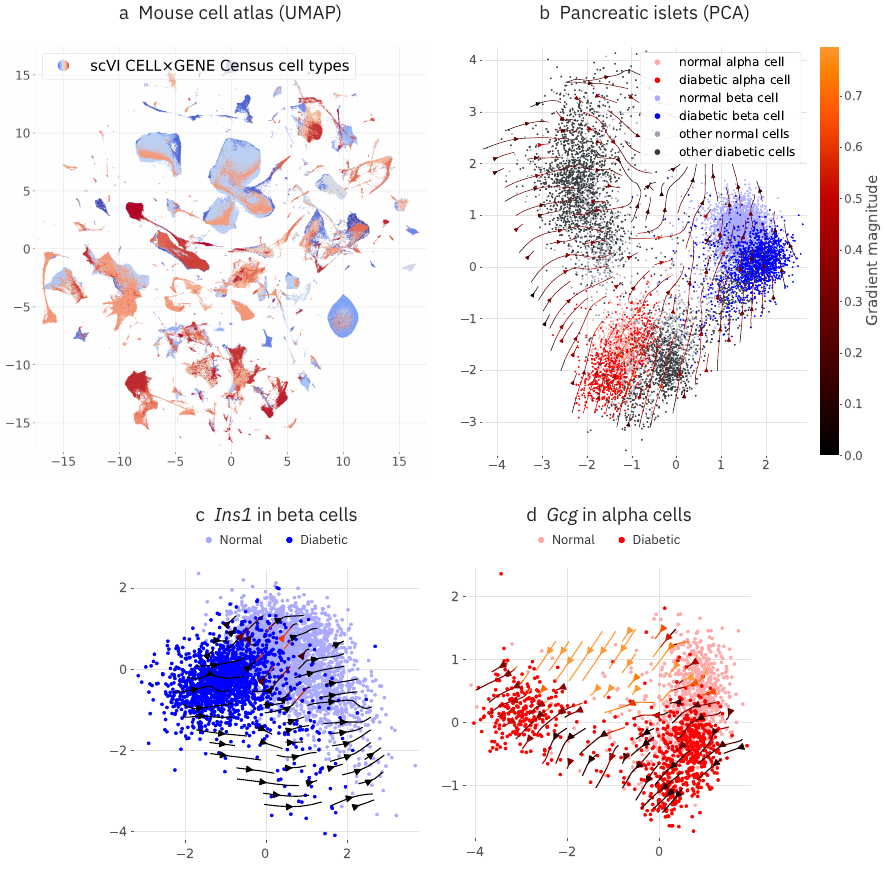}}
\captionsetup{width=\linewidth}
\caption{From the cell atlas to gene-specific changes. (a) UMAP of the
mouse-cell representations, coloured by cell type. (b) PCA of the
pancreatic islet cells, with arrows for increasing \textit{Ins1}.
(c, d) Increasing \textit{Ins1} in beta cells and \textit{Gcg} in alpha cells.
Light and dark points in (b--d) indicate normal and diabetic cells.
The PCAs are fitted separately; all gradients are calculated in
50 dimensions. Figures adapted from Paper~V.}
\label{fig:cells-census}
\end{adjustwidth*}
\end{figure}

\noindent Beta cells secrete insulin, which lowers blood glucose; alpha cells
secrete glucagon, which raises it. In \cref{fig:cells-census}(c, d),
increasing predicted \textit{Ins1} points towards normal beta cells,
whereas increasing \textit{Gcg} points towards diabetic alpha cells.

\clearpage
\section{Finding genes associated with diabetes}

We score genes by the mean cosine similarity between their gradients and
the difference in mean latent positions,
$a=\overline z_{\mathrm{diabetic}}-\overline z_{\mathrm{normal}}$,
over cells in a population $\mathcal Z$:
\begin{equation}
 s_i=\frac{1}{|\mathcal Z|}\sum_{z\in\mathcal Z}
 \frac{\nabla y_i(z)^{\mathsf T}a}
 {\norm{\nabla y_i(z)}_2\norm a_2}.
 \label{eq:cell-alignment}
\end{equation}
Ranking by $|s_i|$ separately in normal and diabetic cells picks up
alignment in either direction (diabetic-cell results are in Paper~V).

For comparison, we decode each population's median latent position and
rank genes by the magnitude of their relative expression difference.
We use the top 200 genes from each ranking for WikiPathways enrichment.

\begin{figure}[!ht]
\strictpagecheck
\begin{adjustwidth*}{0pt}{-\dimexpr\marginparwidth+\marginparsep\relax}
\centering
\input{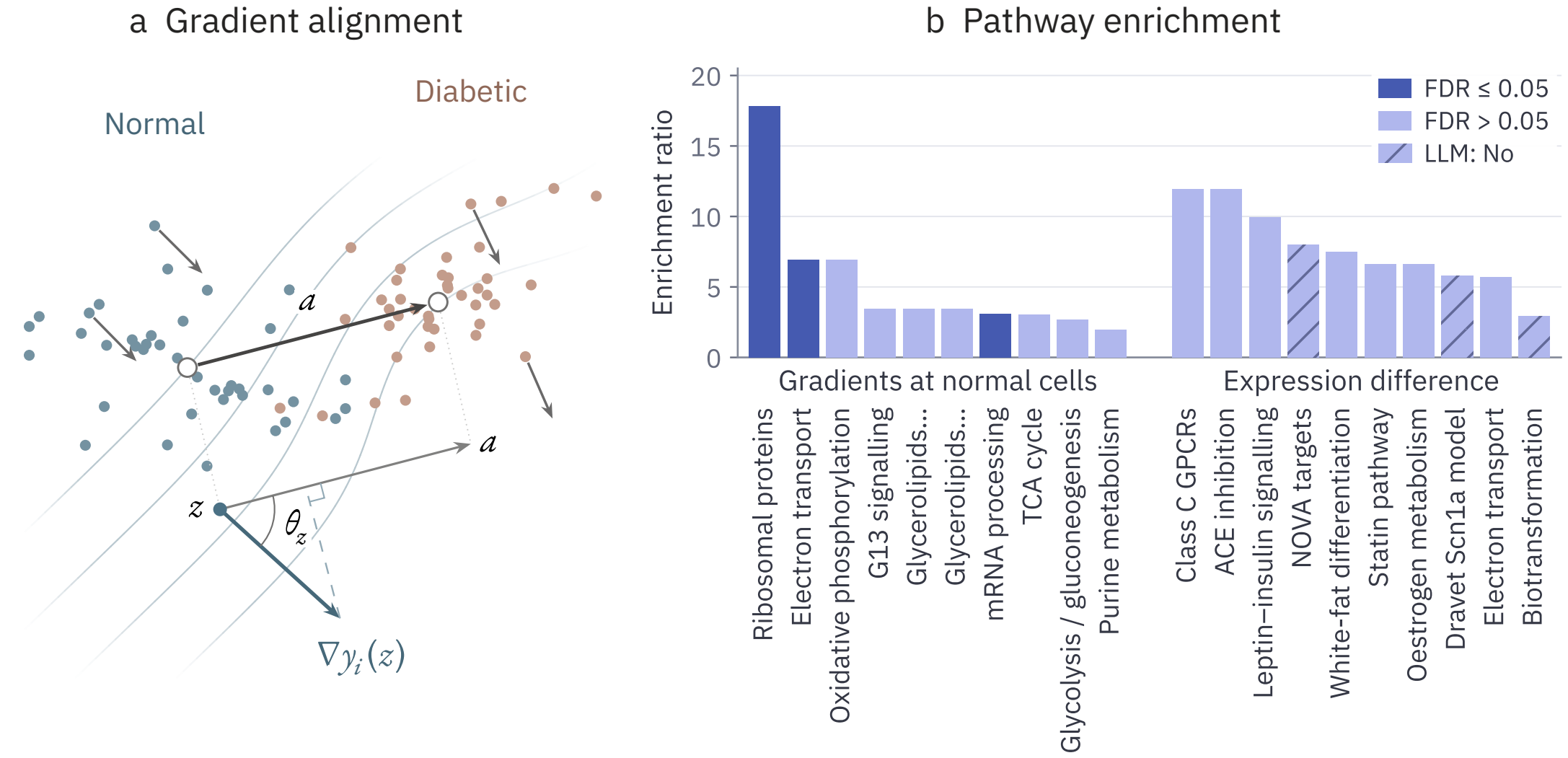}
\captionsetup{width=\linewidth}
\caption{(a) Angle $\theta_z$ between the gene gradient and the
population displacement $a$, shifted to $z$. The dashed line drops
perpendicularly from the gradient tip onto $a$. Gene-gradient arrows
point towards increasing expression; contours show equal expression (schematic).
(b) Pathway enrichment from Paper~V. Colour shows FDR; hatching marks
negative LLM relevance verdicts. Names abbreviated.}
\label{fig:cells-enrichment}
\end{adjustwidth*}
\end{figure}

\noindent Using web search across three separate runs, \lf{GPT-5} mini assesses
each pathway's relevance to type~2 diabetes in mice and combines the
responses into a final verdict. It marks all ten pathways from the
normal-cell ranking as relevant, compared with seven of ten for the
expression-difference baseline. Three pathways from the normal-cell
ranking are significantly enriched ($\mathrm{FDR}\leq0.05$), compared
with none from the baseline
(\cref{fig:cells-enrichment}(b)).

\clearpage
\begingroup
\setlength{\intextsep}{4pt plus 1pt minus 1pt}
\setlength{\belowdisplayskip}{4pt plus 1pt minus 1pt}
\section{Following developmental time}
\enlargethispage{\baselineskip}

Moving beyond gene expression alone, we follow the gradient of predicted
embryo age to examine how expression changes during development.

\medskip
\noindent We use 85,951 cells from developing \textit{C.~elegans} embryos
\parencite{packer2019lineage} to train and evaluate a negative-binomial VAE.
Its decoder reconstructs gene expression and predicts embryo age
$\widehat t(z)$, measured in minutes after first cleavage. The age prediction
is trained with an absolute-error loss using labels from only 10\% of the
training cells. A small step along the age gradient gives
\begin{equation}
 \Delta z=\delta\nabla\widehat t(z),\qquad
 \Delta y_i\approx\delta\,\nabla y_i(z)^{\mathsf T}\nabla\widehat t(z).
 \label{eq:cell-time}
\end{equation}

\begin{figure}[!ht]
\strictpagecheck
\begin{adjustwidth*}{0pt}{-\dimexpr\marginparwidth+\marginparsep\relax}
\centering
\includegraphics[width=130mm]{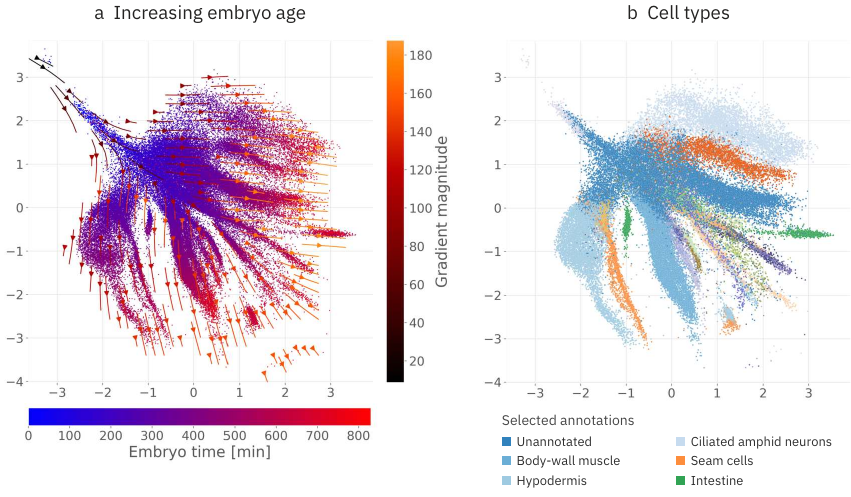}
\captionsetup{width=\linewidth}
\caption{Embryonic development in the learned representation space.
(a) Cells coloured by observed embryo age. Streamlines indicate directions
of increasing predicted age, with their colour showing gradient magnitude.
(b) The same cells coloured by cell type; the legend identifies selected
populations. Adapted from Paper~V.}
\label{fig:cells-time}
\end{adjustwidth*}
\end{figure}

\noindent The streamlines broadly follow the progression from earlier to later
samples, with distinct cell populations still clearly visible
(\cref{fig:cells-time}). Even with a single shared age head, the local
direction of increasing age varies across the latent space. In
\cref{ch:oncodgd}, we use a prediction of survival risk in the same way,
to ask which genes change with risk in tumours.

\medskip
\noindent After publication, we extended the
\href{https://github.com/yhsure/perturbations}{code} to project gradients
onto existing UMAP embeddings, using a neighbour-based method adapted
from RNA velocity \parencite{lamanno2018velocity,bergen2020velocity}.
\endgroup

\titlespacing*{\chapter}{0pt}{-9mm}{3mm}
\chapter[Interpreting a cancer model]{Interpreting\\a cancer model}
\label{ch:oncodgd}
\titlespacing*{\chapter}{0pt}{9mm}{6mm}
\ChapterLead{Using survival predictions to study tumour biology.}
\vspace{-3mm}
\enlargethispage{\baselineskip}

\noindent In \cref{ch:single-cell}, we followed gradients across single
cells, from individual genes to developmental time. Here we bring the
same idea to cancer, where a model can learn jointly from tumour gene
expression, clinical records and patient survival. Because all three are
decoded from each representation, we can ask which molecular and
clinical features the model links to increasing risk, and whether those
associations hold beyond its training data.

\medskip
\noindent We pursue this in OncoDGD\sidenote[-8mm]{OncoDGD
is a collaborative project with a manuscript in preparation. My
contributions are the gradient analyses and external validation
presented here.}
by comparing the local gradient of survival risk with the gradients of
its other outputs. Focusing on glioma, we identify clinical indicators
and biological programmes aligned with higher risk, then test whether
those gene and pathway associations hold against observed survival in
two independent cohorts.

\titlespacing*{\section}{0pt}{3mm}{2mm}
\section{Modelling gene expression and clinical records}
\titlespacing*{\section}{0pt}{5mm}{2mm}

Trained on bulk RNA-seq and clinical data from 33 cancer projects in
The Cancer Genome Atlas (TCGA)\sidenote{16,873 protein-coding genes
and 552 clinical variables. Missing clinical values are excluded from
the reconstruction loss.},
OncoDGD predicts gene expression, clinical variables and survival
log-risk from each sample's 50-dimensional representation. These
representations are learned jointly with a shared decoder and a
50-component Gaussian mixture prior \parencite{schuster2023deep}.
For new samples, we fit representations to observed measurements
with the model fixed and survival outcomes withheld.

\begingroup
\setlength{\intextsep}{4pt plus 1pt minus 1pt}
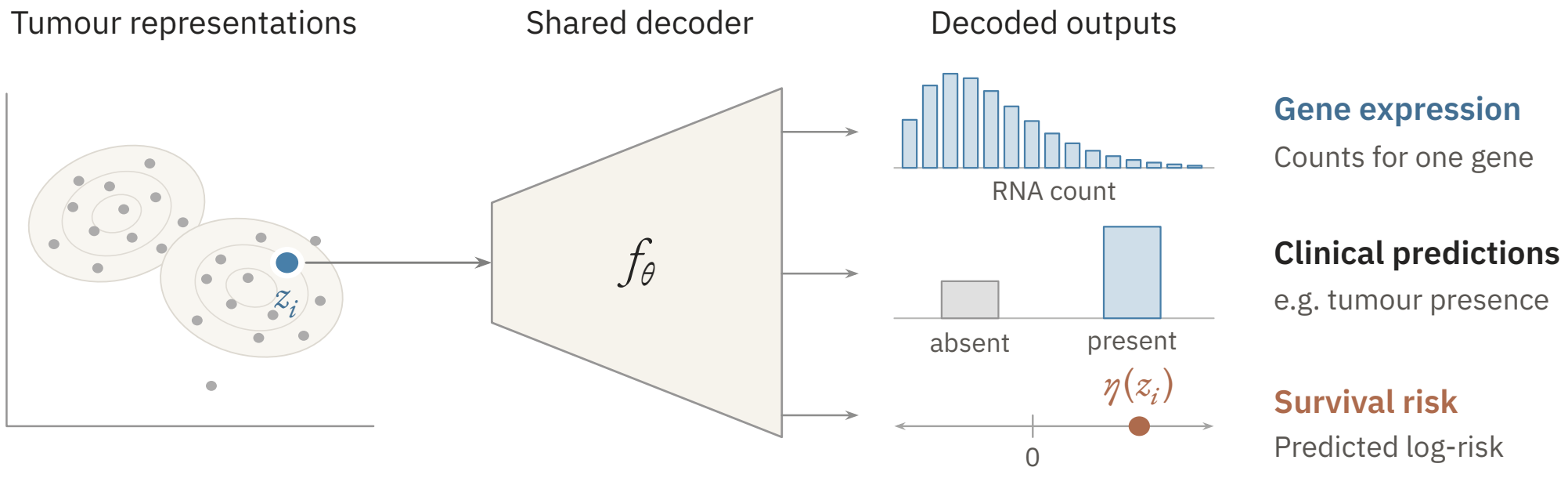
\begin{figure}[!ht]
\vspace*{3mm}
\strictpagecheck
\begin{adjustwidth*}{0pt}{-\dimexpr\marginparwidth+\marginparsep\relax}
\centering
\begin{tikzpicture}[x=1mm,y=.92mm,
  font=\sffamily\fontsize{9.2}{11}\selectfont,text=ink,
  line cap=round,line join=round,
  >={Stealth[length=1.45mm,width=1.0mm]}]
  \definecolor{oncoblue}{HTML}{487FA9}
  \definecolor{oncoclay}{HTML}{AD6B4D}
  \path[use as bounding box] (0,3) rectangle (144,49.5);

  \node[anchor=base] at (16.5,45.5) {Tumour representations};
  \node[anchor=base] at (55.0,45.5) {Shared decoder};
  \node[anchor=base] at (90.0,45.5) {Decoded outputs};

  \draw[ink!48,line width=.48pt] (1.5,40.0) -- (1.5,9.5) -- (32.5,9.5);

  \foreach \cx/\cy/\angle/\rx/\ry in {10.8/29.0/18/7.6/6.0,22.2/22.2/-14/7.8/6.2}{
    \begin{scope}[shift={(\cx,\cy)},rotate=\angle]
      \path[fill=stock!65,draw=rulegray!80,line width=.35pt]
        (0,0) ellipse [x radius=\rx,y radius=\ry];
      \draw[rulegray!75,line width=.3pt]
        (0,0) ellipse [x radius=.62*\rx,y radius=.62*\ry];
      \draw[rulegray!75,line width=.3pt]
        (0,0) ellipse [x radius=.28*\rx,y radius=.28*\ry];
    \end{scope}
  }

  \foreach \x/\y in {5.5/26.2,7.1/29.6,7.6/32.0,8.9/27.4,
    9.2/24.0,10.2/31.5,11.4/29.4,12.1/26.8,13.6/33.6,
    14.1/30.5,14.6/25.8,16.4/28.2,17.6/19.2,18.4/23.0,
    18.8/13.2,19.6/24.8,20.5/20.7,21.9/23.1,22.8/17.6,
    23.0/26.8,24.0/19.7,26.6/17.8,27.6/26.5,28.0/21.0}{
    \fill[ink!38] (\x,\y) circle (.46);
  }

  \coordinate (z) at (25.2,24.5);
  \draw[ink!58,->,line width=.55pt,shorten <=1.6mm] (z) -- (42.5,24.5);
  \fill[white] (z) circle (1.45);
  \fill[oncoblue] (z) circle (.95);
  \node[anchor=north,inner sep=1.2pt,font=\normalfont\fontsize{9.6}{10.5}\selectfont,text=oncoblue!85!ink]
    at (25.2,22.5) {$z_i$};

  \path[draw=ink!48,fill=stock!88,line width=.52pt,line join=round]
    (42.5,19.0) -- (42.5,30.0) -- (67.0,40.5) -- (67.0,8.5) -- cycle;
  \node[font=\normalfont\fontsize{12}{13}\selectfont,text=ink] at (55.0,24.5) {$f_\theta$};

  \foreach \height in {36.5,23.5,10.5}{
    \draw[ink!52,->,line width=.48pt,>={Stealth[length=1.15mm,width=.8mm]}]
      (67.0,\height) -- (73.5,\height);
  }

  \draw[ink!32,line width=.4pt] (76.5,33.2) -- (103.5,33.2);
  \foreach \k in {0,...,14}{
    \pgfmathsetmacro{\mass}{(\k+2)*(\k+1)/2*(3/7)^3*(4/7)^\k}
    \pgfmathsetmacro{\barheight}{\mass*56.0}
    \path[fill=oncoblue!26,draw=oncoblue,line width=.42pt]
      ({77.2+1.72*\k},33.2) rectangle ({78.4+1.72*\k},{33.2+\barheight});
  }
  \node[anchor=north,inner sep=0pt,font=\sffamily\fontsize{7.5}{9}\selectfont,text=muted]
    at (90.0,32.0) {RNA count};
  \node[anchor=west,inner sep=0pt,text=oncoblue!82!ink] at (108.5,38.4) {\textbf{Gene expression}};
  \node[anchor=west,inner sep=0pt,font=\sffamily\fontsize{8.3}{9.8}\selectfont,text=muted]
    at (108.5,34.0) {Counts for one gene};

  \draw[ink!32,line width=.4pt] (76.5,19.4) -- (103.5,19.4);
  \path[fill=ink!14,draw=ink!48,line width=.42pt]
    (80.5,19.4) rectangle (85.3,22.8);
  \path[fill=oncoblue!26,draw=oncoblue,line width=.42pt]
    (94.2,19.4) rectangle (99.0,27.8);
  \foreach \x/\lab in {82.9/absent,96.6/present}{
    \node[anchor=north,inner sep=0pt,font=\sffamily\fontsize{7.5}{9}\selectfont,text=muted]
      at (\x,18.2) {\lab};
  }
  \node[anchor=west,inner sep=0pt,text=ink] at (108.5,25.2) {\textbf{Clinical predictions}};
  \node[anchor=west,inner sep=0pt,font=\sffamily\fontsize{8.3}{9.8}\selectfont,text=muted]
    at (108.5,20.8) {e.g.\ tumour presence};

  \draw[ink!42,line width=.45pt,<->,>={Stealth[length=.95mm,width=.65mm]}]
    (76.5,9.5) -- (103.5,9.5);
  \draw[ink!42,line width=.45pt] (88.2,8.5) -- (88.2,10.5);
  \node[anchor=north,inner sep=0pt,font=\sffamily\fontsize{7.5}{9}\selectfont,text=muted]
    at (88.2,7.6) {0};
  \fill[oncoclay] (97.2,9.5) circle (.9);
  \node[anchor=south,inner sep=0pt,text=oncoclay,font=\normalfont\fontsize{9.2}{10}\selectfont]
    at (97.2,11.3) {$\eta(z_i)$};
  \node[anchor=west,inner sep=0pt,text=oncoclay] at (108.5,11.8) {\textbf{Survival risk}};
  \node[anchor=west,inner sep=0pt,font=\sffamily\fontsize{8.3}{9.8}\selectfont,text=muted]
    at (108.5,7.4) {Predicted log-risk};
\end{tikzpicture}
\captionsetup{width=\linewidth,skip=4pt}
\caption{Schematic of OncoDGD. The illustrative outputs show one gene's
RNA count distribution, the probabilities of tumour absence or presence,
and survival log-risk.}
\label{fig:onco-architecture}
\end{adjustwidth*}
\end{figure}
\endgroup

\clearpage
\section{Directions of increasing risk}
\enlargethispage{1.25\baselineskip}

We compare two views of the learned representation space (\cref{fig:onco-planes}). PCA captures the greatest variation between
tumour representations; the gradient plane is based on changes in
predicted risk.\sidenote{Log-risk $\eta(z)$ is the Cox model's log
relative hazard of death; higher values indicate poorer predicted
survival.}

At each tumour representation, the risk gradient $\nabla\eta(z)$ points
towards the fastest local increase in predicted log-risk. The mean
gradient defines the first axis. To obtain the second, we remove each
gradient's component along this axis and find the direction of greatest
remaining variation.

\begingroup
\setlength{\intextsep}{9pt plus 2pt minus 1pt}
\begin{figure}[!ht]
\strictpagecheck
\begin{adjustwidth*}{0pt}{-\dimexpr\marginparwidth+\marginparsep\relax}
\centering
\includegraphics[width=\linewidth]{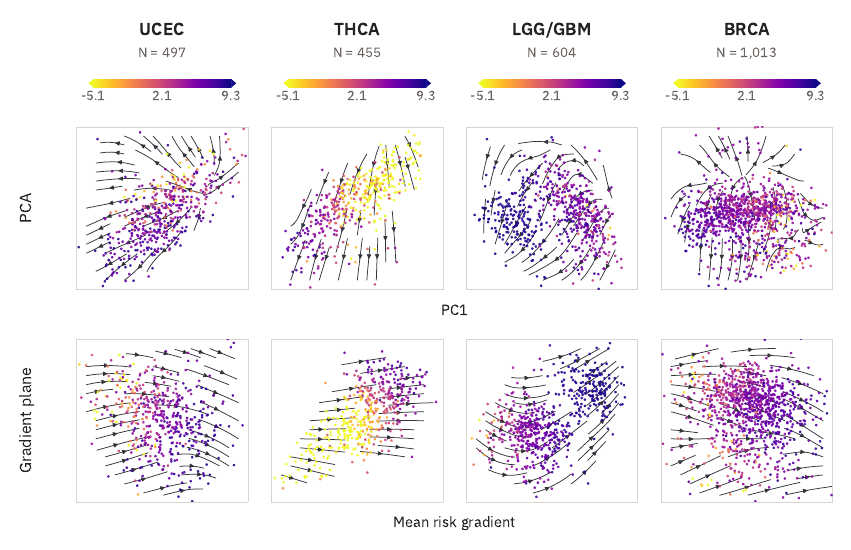}
\captionsetup{width=\linewidth,skip=4pt}
\caption{PCA (top) and risk-gradient (bottom) projections of primary
tumours across four TCGA cancer types (UCEC, THCA, LGG/GBM and BRCA).
Colour shows predicted log-risk; streamlines indicate increasing risk,
which aligns horizontally in the gradient plane.}
\label{fig:onco-planes}
\end{adjustwidth*}
\end{figure}

\setlength{\intextsep}{4pt plus 1pt minus 1pt}
\begin{figure}[!ht]
\strictpagecheck
\begin{adjustwidth*}{0pt}{-\dimexpr\marginparwidth+\marginparsep\relax}
\begin{minipage}[t]{35mm}
\vspace{0pt}
\centering
\includegraphics[width=35mm]{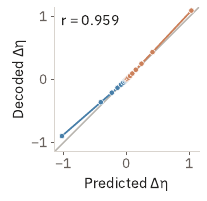}
\captionsetup{font=footnotesize,skip=3pt,width=35mm}
\caption{Predicted versus decoded log-risk changes.}
\label{fig:onco-calibration}
\end{minipage}\hfill
\begin{minipage}[t]{\textwidth}
\vspace{0pt}
For a small step $\Delta z$, the gradient predicts
$\Delta\eta\approx\nabla\eta(z)^{\mathsf T}\Delta z$.
Across 190,464 random perturbations of 992 held-out primary tumours
from 32 cancers, this agrees closely with the decoder's actual change
($r=0.959$; \cref{fig:onco-calibration}). Step sizes range from
0.01 to 0.04 latent units in either direction. The plot shows median
changes across 17 bins; the grey line marks exact agreement.
\end{minipage}
\end{adjustwidth*}
\end{figure}
\endgroup

\clearpage
\noindent We focus on 604 primary brain tumours from two glioma groups:
464 lower-grade gliomas (LGG) and 140 glioblastomas (GBM).
In \cref{fig:onco-directions}, point colours
distinguish the two groups and the background shows predicted log-risk.
GBM samples lie mainly in the higher-risk region, while LGG samples
occupy a broader, overlapping region. The curved streamlines show how
the local direction of increasing risk varies across the plane.

\begin{figure}[!ht]
\centering
\includegraphics[width=104mm]{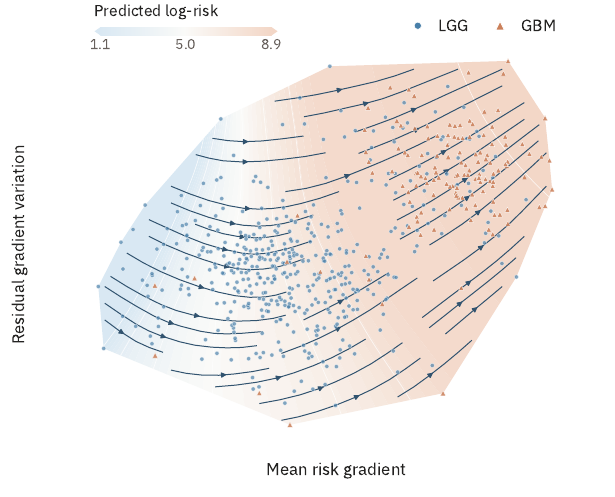}
\caption{Glioma gradient plane for primary tumours (GBM and LGG; 582 of
604 tumours fall within the plotted view). Background colour shows
predicted log-risk, and streamlines follow the local direction of
increasing risk.}
\label{fig:onco-directions}
\end{figure}

\noindent To compare risk with another predicted output $f_j(z)$, we take the
cosine of their gradients. Averaging over tumours gives
\begin{equation}
 C_j=\frac{1}{N}\sum_{i=1}^{N}
 \frac{\nabla f_j(z_i)^{\mathsf T}\nabla\eta(z_i)}
 {\|\nabla f_j(z_i)\|_2\,\|\nabla\eta(z_i)\|_2}.
 \label{eq:onco-cosine}
\end{equation}
A positive $C_j$ means that the output tends to increase with risk;
a negative value indicates the opposite. This comparison uses all
50 latent coordinates of all 604 tumours, independently of the plane
chosen for the figure.

\clearpage
\section{Tracing the biology of poor prognosis}
\enlargethispage{\baselineskip}

Across 604 gliomas, mean cosine alignment links poorer predicted
survival to indicators of active disease (\cref{fig:onco-clinical-programs}(a)).
Alignment is strongest for tumour presence ($C_j=0.64$) and follow-up
or new tumour events; radiation and targeted therapy also align
positively with risk. Mean alignments are positive in LGG and GBM
separately.

\medskip
\noindent We then ask which changes in predicted gene expression
accompany increasing risk. Cosine alignment captures direction without
magnitude, so we combine it with gradient size and the observed
GBM--LGG contrast in the signed score
\begingroup
\setlength{\abovedisplayskip}{6pt plus 2pt minus 2pt}
\setlength{\belowdisplayskip}{6pt plus 2pt minus 2pt}
\begin{equation}
 B_g=\operatorname{sign}(C_g)
 \left(|C_g|\,R_g^{\nabla}\,R_g^{\Delta}\right)^{1/3}.
 \label{eq:onco-combined}
\end{equation}
\endgroup
Here, $R_g^{\nabla}$ ranks the mean gradient norm of unscaled predicted
expression and $R_g^{\Delta}$ ranks the absolute GBM--LGG difference
in mean observed \mbox{$\log(1+x)$} expression, both as percentile ranks.

\smallskip
\noindent Testing the 200 genes with the largest positive scores
against the 50 Hallmark gene sets finds 25 enriched
programmes at \mbox{FDR $<0.05$}
\parencite{liberzon_hallmark_2015}.\sidenote[-20mm]{Enrichment tests whether
genes from a set are more common among the selected genes than among
all scored genes.}
The strongest enrichments are the cell-cycle programmes \lf{G2/M} checkpoint
and \lf{E2F} targets, followed by epithelial--mesenchymal transition (EMT)
and mitotic spindle. The selected genes include \textit{\lf{MKI67}} and
\textit{\lf{TOP2A}} alongside \textit{VIM} and \textit{\lf{SPP1}}, linking the
risk-aligned genes to established features of tumour biology
(\cref{fig:onco-clinical-programs}(b)).

\begingroup
\setlength{\intextsep}{4pt plus 2pt minus 2pt}
\begin{figure}[!ht]
\strictpagecheck
\begin{adjustwidth*}{0pt}{-\dimexpr\marginparwidth+\marginparsep\relax}
\includegraphics[width=\linewidth]{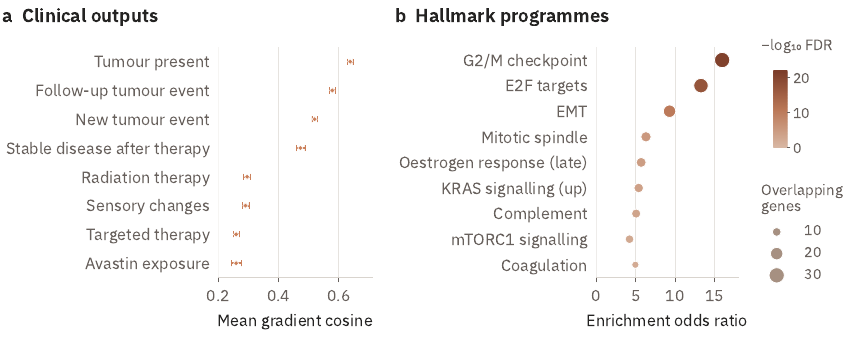}
\captionsetup{width=\linewidth,skip=4pt}
\caption{(a) Mean clinical log-odds gradient alignment $C_j$
(95\% patient-bootstrap intervals; FDR $<0.05$; positive in LGG and GBM).
(b) Top nine TCGA Hallmark enrichments (14,743-gene background).
Dot area shows gene overlap; colour shows $-\log_{10}$ FDR.
All except oestrogen response (late) also enrich positively in
\lf{CGGA-693} and \lf{CGGA-325} Cox-score rankings for gliomas (FDR $<0.05$).}
\label{fig:onco-clinical-programs}
\end{adjustwidth*}
\end{figure}
\endgroup

\clearpage
\section{Molecular associations beyond TCGA}
\enlargethispage{6pt}

We next ask whether these molecular associations extend beyond TCGA.
In two glioma cohorts from the Chinese Glioma Genome Atlas (CGGA)
\parencite{zhao_cgga_2021}, we compare each gene's gradient alignment
with the association between its measured expression and patient survival.
A positive Cox score means that higher expression is associated with
poorer survival.

Among 13,351 shared genes, we highlight the 200 genes with
the largest $|B_g|$, chosen using TCGA alone. This includes both
positive and negative gradient alignments.

\begingroup
\setlength{\intextsep}{8pt plus 2pt minus 2pt}
\begin{figure}[!ht]
\centering
\includegraphics[width=\linewidth]{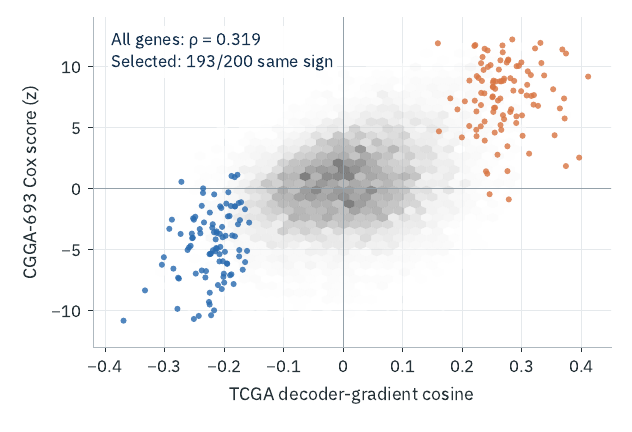}
\captionsetup{width=\linewidth,skip=4pt}
\caption{TCGA gradient alignment and univariable Cox scores in
\lf{CGGA-693} (404 primary gliomas; 209 recorded deaths).
Orange and blue points mark positive and negative alignments among
the 200 selected genes; grey shading shows the remaining genes.}
\label{fig:onco-external}
\end{figure}
\endgroup

\noindent In \lf{CGGA-693}, 193 of the 200 top genes agree in direction
with the model. Higher expression of positively aligned genes is
associated with poorer survival; negatively aligned genes show the
opposite pattern. In \lf{CGGA-325}, 197 of the same 200 genes agree in direction.
Across all genes, Spearman's correlations are $0.32$ and $0.35$,
respectively.

\medskip
\noindent This agreement extends to biological programmes. When genes
are ranked by their CGGA Cox scores, \lf{G2/M} checkpoint, \lf{E2F} targets and
EMT are among the four strongest positive Hallmark enrichments in
both cohorts (FDR $<0.005$). The survival gradients therefore identify
molecular associations with prognosis that hold up in independent
glioma cohorts.

\ChapterPaper{VI}
\chapter[Can genomic models design DNA?]{Can genomic models\\design DNA?}
\label{ch:bend2}
\ChapterLead{Benchmarking the capabilities needed for design.}

\noindent If genomic models truly understand how DNA encodes function,
they should be able to help us design it. For example, we might want to
edit a regulatory sequence to increase a gene's expression in one cell
type while leaving another unchanged. Choosing which edits to try from
hundreds of candidates means knowing how a single base change behaves in
different cells and alongside other mutations. A model can score well on
average without getting those differences right, so standard evaluations
leave open how close current models really are to guiding experiments.

\medskip
\noindent In Paper~VI, we introduce \lf{BEND~2.0} to test this directly
\parencite{bend2026}. Building on BEND \parencite{marin2024bend}, we
use experimental libraries of related DNA sequences to separate average
mutation effects from cell-type differences and genetic interactions,
and to test the responses of sequences chosen by the
models.\sidenote{Code and reference results for all eight tasks are
available in the
\href{https://github.com/MachineLearningLifeScience/BEND2}{\lf{BEND~2.0} repository}.
The complete study is included as Paper~VI.}

\section{Looking past average mutation effects}

The Siraj assay tests mutations in regulatory DNA across two cell types,
\lf{HepG2} and \lf{K562} \parencite{siraj2026functional}. Each sequence drives a
reporter gene, so comparing an edited sequence $x_a$ with its parent $x$
gives the mutation effect $\Delta_c(a)=y(x_a,c)-y(x,c)$ in cell type
$c$. We split this response into the average effect across cells and the
difference between them:
\begin{equation}
 \overline\Delta(a)=\tfrac12\bigl[\Delta_H(a)+\Delta_K(a)\bigr],
 \qquad
 \Delta_{\mathrm{cell}}(a)=\Delta_H(a)-\Delta_K(a).
 \label{eq:bend2-cell-contrast}
\end{equation}
A model that predicts the same effect in both cell types can get the
average right while missing the cell difference altogether. Scoring the
two separately shows whether a model actually captures that difference.

\clearpage
\enlargethispage{\baselineskip}
\begin{figure}[!t]
\strictpagecheck
\begin{adjustwidth*}{0pt}{-\dimexpr\marginparwidth+\marginparsep\relax}
\centering
\includegraphics[trim=0bp .7bp 0bp 5bp,clip,width=\linewidth]{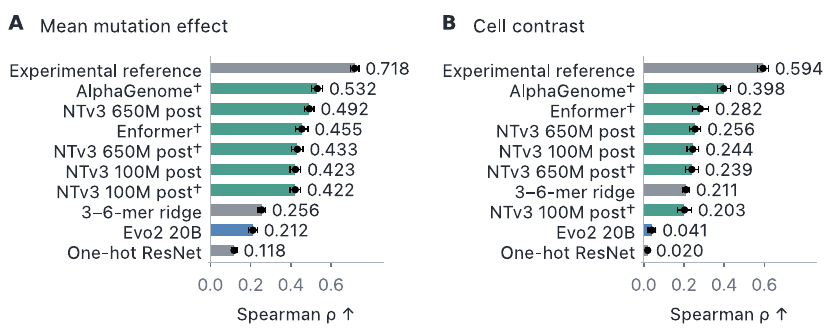}
\captionsetup{width=\linewidth,skip=4pt}
\caption{Predicting mean mutation effects (A) and differences between
\lf{HepG2} and \lf{K562} (B). Scores average within-element Spearman correlations
over 128 regulatory elements. The experimental reference compares
independent groups of repeats on 127 elements. Daggers mark native
outputs; whiskers show 95\% element-bootstrap intervals. From Paper~VI.}
\label{fig:bend2-contrasts}
\end{adjustwidth*}
\end{figure}

\noindent On held-out elements, we compare native functional outputs
with linear readouts fitted to frozen representations. Calculating
correlations within each element tests how well a model ranks edits of
the same parent sequence, rather than separating different elements.

\medskip
\noindent Across 128 elements, every model predicts the average effect
better than the cell-type difference (\cref{fig:bend2-contrasts}).
After functional training, \lf{NTv3 650M} drops from $0.492$ on the mean
effect to $0.256$ on the cell contrast. AlphaGenome's native
accessibility outputs reach $0.532$ and $0.398$ without fitting to
Siraj data, though still short of the experimental reference ($0.594$).
Pure sequence models fare worst on the contrast: \lf{Evo2 20B} falls from
$0.212$ to $0.041$, below the 3--6-mer ridge baseline ($0.211$).

\section{Genetic interactions beyond additivity}

A mutation's effect can depend on the surrounding sequence as well as
the cell type. Because the Siraj assay tests each mutation $a$ on pairs
of backgrounds differing by a second mutation $b$, we can compare what
$a$ does with and without $b$:
\begingroup
\setlength{\abovedisplayskip}{6pt plus 2pt minus 2pt}
\setlength{\belowdisplayskip}{6pt plus 2pt minus 2pt}
\begin{equation}
 \begin{aligned}
 I_{ab}
 &=\bigl[\overline y(x_{ab})-\overline y(x_b)\bigr]
    -\bigl[\overline y(x_a)-\overline y(x)\bigr] \\
 &=\overline\Delta(ab)-\overline\Delta(a)-\overline\Delta(b),
 \end{aligned}
 \label{eq:bend2-interaction}
\end{equation}
\endgroup
averaging across the two cell types. When $I_{ab}=0$, the two mutations
simply add; otherwise, $b$ alters the effect of $a$. Just as
$\Delta_{\mathrm{cell}}$ measures how an edit depends on cell type,
$I_{ab}$ measures how it depends on genetic background.

\clearpage
\enlargethispage{1.25\baselineskip}
\begin{figure}[!t]
\strictpagecheck
\begin{adjustwidth*}{0pt}{-\dimexpr\marginparwidth+\marginparsep\relax}
\centering
\includegraphics[width=0.95\linewidth]{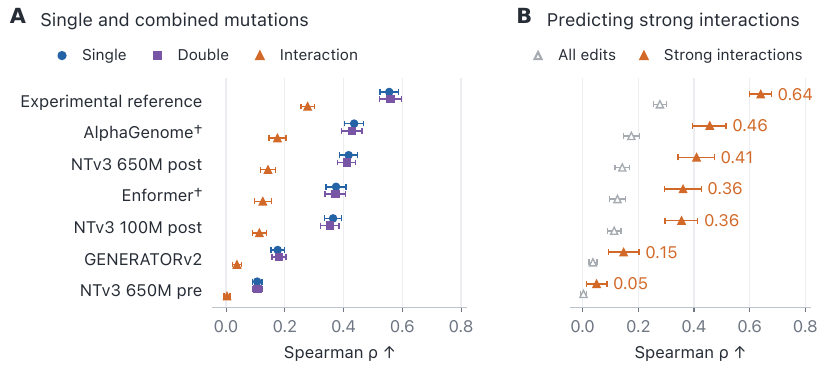}
\captionsetup{width=\linewidth,skip=4pt}
\caption{Mutation effects and interactions on 89 regulatory elements.
(A) compares predictions of single effects, combined effects and
interactions. (B) compares interaction predictions across all double edits
versus the subset with strong interactions, identified using separate
experimental repeats. Experimental references measure agreement between
repeats. Daggers mark native outputs; whiskers show 95\%
element-bootstrap intervals. From Paper~VI.}
\label{fig:bend2-interactions}
\end{adjustwidth*}
\end{figure}

\noindent Combined effects hide weak interaction prediction in the same
way (\cref{fig:bend2-interactions}(A)). \lf{NTv3 650M} post scores $0.417$ on
single edits and $0.411$ on double edits, but only $0.143$ on their
interaction, since double-mutation responses are mostly additive.

\medskip
\noindent Assay noise explains part of that drop: most mutation pairs
interact weakly, leaving repeat agreement at $0.278$. Selecting strong
interactions with three repeats and evaluating them on the remaining two
raises repeat agreement to $0.639$, with AlphaGenome reaching $0.456$
and functional training improving \lf{NTv3 650M} from $0.050$ to $0.409$
(\cref{fig:bend2-interactions}(B)).

\section{Selecting ON/OFF expression programmes}

We next test a multi-cell design goal: selecting enhancers active in
chosen cell types and silent elsewhere. Using the twelve-cell Atlas
assay \parencite{castillohair2025atlas}, we evaluate 16 ON/OFF
programmes (eight with two cells ON, eight with three ON). For each
programme, a model chooses ten sequences from 2,411 held-out
145-nucleotide enhancers, scored by
\begingroup
\setlength{\abovedisplayskip}{6pt plus 2pt minus 2pt}
\setlength{\belowdisplayskip}{6pt plus 2pt minus 2pt}
\begin{equation}
 U_{\mathrm{multi}}(x)
 =\min_{c\in\mathrm{ON}} y(x,c)
  -\max\!\left(0,\,\max_{c\in\mathrm{OFF}} y(x,c)\right),
 \label{eq:bend2-multicell-utility}
\end{equation}
\endgroup
where $y(x,c)$ is the $\log_2$ reporter activity relative to negative
controls. The score rewards the weakest ON-cell activity and penalises
the strongest OFF-cell activity above baseline.

\clearpage
\enlargethispage{6pt}
\begin{figure}[!t]
\strictpagecheck
\begin{adjustwidth*}{0pt}{-\dimexpr\marginparwidth+\marginparsep\relax}
\centering
\includegraphics[width=0.95\linewidth]{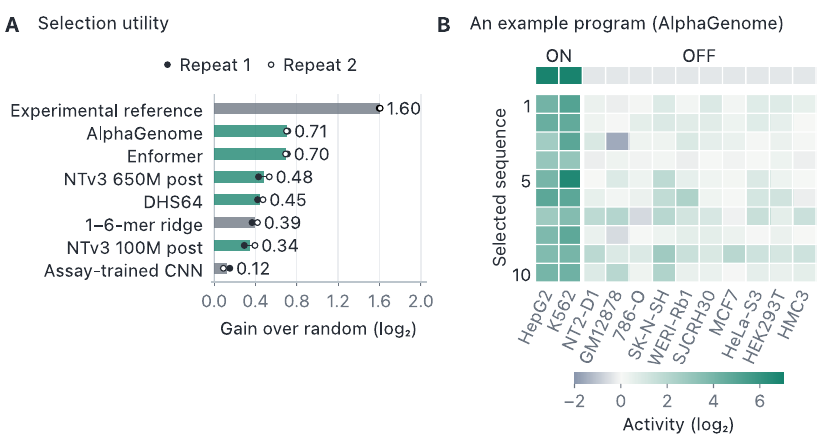}
\captionsetup{width=\linewidth,skip=4pt}
\caption{Selecting enhancers for multi-cell ON/OFF programmes (ten
sequences per request across 16 requests). (A) shows utility gain over
random selection among sequences designed for the same ON/OFF pattern;
dots mark the two repeats, and the experimental reference selects on one
repeat and evaluates on the other. (B) shows measured activities of ten
AlphaGenome choices for one of the stronger requests (\lf{HepG2} and
\lf{K562} ON). From Paper~VI.}
\label{fig:bend2-selection}
\end{adjustwidth*}
\end{figure}

\noindent Linear readouts fitted to AlphaGenome and Enformer native
outputs\sidenote{Readouts are fitted on 5,246 source sequences covering
all twelve cell types, excluding sequence families shared with the
2,411 candidates.}
raise utility by $0.707$ and $0.700$ $\log_2$ units over random
selection, ahead of \lf{NTv3 650M} post ($0.482$), a 1--6-mer ridge
baseline ($0.394$) and \lf{NTv3 100M} post ($0.344$;
\cref{fig:bend2-selection}(A)). Across all four genomic models,
penalising OFF-cell predictions outperforms ranking by ON cells alone
in all 16 programmes and both repeats. When selection works well, the
chosen sequences closely match the target pattern (\cref{fig:bend2-selection}(B)).

\medskip
\noindent Across all 16 programmes, however, mean absolute utility
is negative: $-0.222$ for AlphaGenome and $-0.228$ for Enformer.
Fitting the readout to AlphaGenome's frozen embeddings raises the gain
over random selection to $0.833$, yet mean utility is still $-0.096$.
Selecting on one experimental repeat and evaluating on the other
reaches $+0.673$ (a gain of $1.602$), showing that better ON/OFF
sequences exist in the same candidate pool.

\medskip
\noindent For future genomic models, we would make cell contrasts and genetic
interactions explicit training targets alongside mutation effects.
Training would then reward accurate predictions of these differences,
even when shared effects dominate the overall response. \lf{BEND~2.0} lets
us test whether learning them improves the sequences a model chooses.

\EndThesisPart
\chapter{Perspectives}
\label{ch:perspectives}
\ChapterLead{Learning what to look for.}

\noindent Writing a thesis makes it possible to step back and look at
each work with the power of retrospect (and with discussions from the
presentation venues as well as unpublished further experiments). This
retrospect shaped the individual chapters, but a few overarching
reflections are worth bringing together here.

\medskip
\noindent\textit{First and foremost}, data comes first --- in every
project. Models rarely reach much further than the data they are given,
which sets both the lower and upper bounds on what we can learn and
build. Which structures are represented well enough to learn from, and
which questions would require different measurements altogether?

Understanding the data also means finding out how far a simple,
carefully tuned method can go. We call these methods ``baselines'' as
though they were only there to be passed on the way to the main result.
A strong, data-centric baseline gives an interpretable anchor that
surprisingly few papers prioritise. Too often, I am left unconvinced
that a new method has faced a seriously tuned baseline. Without one, it
is hard to tell how good a method actually is --- and easy to get
sidetracked.

\medskip
\noindent\textit{Second}, it is nearly always possible to frame an
evaluation where your own model comes out on top, whether through the
choice of metric, the experimental setting, or over-engineering a method
around that specific target (overfitting, \textit{Goodharting}, or, more
recently, \textit{bench-maxxing}).

Even when every modelling choice is entirely reasonable, we still have
to ask whether success in a given setting answers the question we
actually care about. Are we confident that we are measuring the right
thing? Simply working out what counts as success, and what a useful
model ought to do, can be far more influential than inventing a new
method. That was much of the motivation behind \lf{BEND~2.0}
(\cref{ch:bend2}), where aggregate accuracy on DNA sequences turned out
to hide whether models captured cell specificity and genetic
interactions, or could choose selective enhancers.

In a similar way, evaluations often brush aside overheads, scaling
limits, or other practical costs (often accidentally). All too often,
promising ideas that look strong in controlled comparisons lose their
advantage once real compute is accounted for.

In JoDD (\cref{ch:jodd}), the baseline diffusion model was already very
fast, which made practical gains hard to come by: you could simply call
the base model a few more times. Getting a genuine speedup meant making
the joint model extremely cheap to evaluate, so that every bit of
modelling flexibility had to justify its computational cost. This made us much more pragmatic and needed many more low-level design
choices before gaining anything from modelling the joint distribution. On text, prioritising
practical efficiency ultimately gave nearly a $2\times$ speedup across
all tested models.

\medskip
\noindent\textit{Third}, what does an improvement actually tell us?
Better numbers can come from additional information, useful
assumptions, or training choices that would help competing
approaches just as much. Those explanations carry very different
implications, yet they are rarely isolated one by one, whether in model
design or when interpreting what a trained model has learned about
biology.

Often, it may not even be feasible to check, leaving much to intuitions,
gut reactions, and a sixth ``ML-researcher'' sense. If anything, my PhD
has developed my nose and made me more skeptical towards both others'
and my own results.

\medskip
\noindent Every model builds a simplified world from the data and
assumptions we give it. In the end, whether designing a model or using
one to study biology, much of the work is simply learning what to look
for.

\backmatter
\begingroup
\ifAfourPaper
 \newgeometry{inner=29mm,outer=29mm,top=27mm,bottom=29mm,
  headheight=14pt,headsep=9mm,footskip=14mm}
 \fancyhfoffset[LE,RO]{18mm}
\else
 \newgeometry{inner=23mm,outer=23mm,top=24mm,bottom=26mm,
  headheight=14pt,headsep=8mm,footskip=13mm}
 \fancyhfoffset[LE,RO]{14mm}
\fi
\titlespacing*{\chapter}{0pt}{2mm}{5mm}
\printbibliography[heading=bibintoc,title={References}]

@article{protein2025,
  author = {Bjerregaard, Andreas and Groth, Peter M{\o}rch and Hauberg, S{\o}ren and Krogh, Anders and Boomsma, Wouter},
  title = {Foundation models of protein sequences: A brief overview},
  journaltitle = {Current Opinion in Structural Biology},
  year = {2025},
  volume = {91},
  eid = {103004},
  doi = {10.1016/j.sbi.2025.103004}
}

@article{rgd2026,
  author = {Bjerregaard, Andreas and Hauberg, S{\o}ren and Krogh, Anders},
  title = {Riemannian Generative Decoder},
  journaltitle = {Transactions on Machine Learning Research},
  date = {2026-04},
  url = {https://openreview.net/forum?id=vuPMXg1FDT}
}

@article{krioukov2010hyperbolic,
  author = {Krioukov, Dmitri and Papadopoulos, Fragkiskos and Kitsak, Maksim and Vahdat, Amin and Bogu{\~n}{\'a}, Mari{\'a}n},
  title = {Hyperbolic geometry of complex networks},
  journaltitle = {Physical Review E},
  year = {2010},
  volume = {82},
  eid = {036106},
  doi = {10.1103/PhysRevE.82.036106}
}

@inproceedings{mathieu2019continuous,
  author = {Mathieu, Emile and Le Lan, Charline and Maddison, Chris J. and Tomioka, Ryota and Teh, Yee Whye},
  title = {Continuous hierarchical representations with {Poincar\'e} variational auto-encoders},
  booktitle = {Advances in Neural Information Processing Systems},
  year = {2019},
  volume = {32},
  url = {https://proceedings.neurips.cc/paper_files/paper/2019/hash/0ec04cb3912c4f08874dd03716f80df1-Abstract.html}
}

@inproceedings{perezrey2020diffusion,
  author = {P{\'e}rez Rey, Luis A. and Menkovski, Vlado and Portegies, Jim},
  title = {Diffusion variational autoencoders},
  booktitle = {Proceedings of the Twenty-Ninth International Joint Conference on Artificial Intelligence},
  year = {2020},
  pages = {2704--2710},
  doi = {10.24963/ijcai.2020/375}
}

@article{schuster2023deep,
  author = {Schuster, Viktoria and Krogh, Anders},
  title = {The Deep Generative Decoder: {MAP} estimation of representations improves modelling of single-cell {RNA} data},
  journaltitle = {Bioinformatics},
  year = {2023},
  volume = {39},
  number = {9},
  eid = {btad497},
  doi = {10.1093/bioinformatics/btad497}
}

@article{riba2022cell,
  author = {Riba, Andrea and Oravecz, Attila and Durik, Matej and Jim{\'e}nez, Sara and Alunni, Violaine and Cerciat, Marie and Jung, Matthieu and Keime, C{\'e}line and Keyes, William M. and Molina, Nacho},
  title = {Cell cycle gene regulation dynamics revealed by {RNA} velocity and deep-learning},
  journaltitle = {Nature Communications},
  year = {2022},
  volume = {13},
  eid = {2865},
  doi = {10.1038/s41467-022-30545-8}
}

@article{saitou1987neighbor,
  author = {Saitou, Naruya and Nei, Masatoshi},
  title = {The neighbor-joining method: a new method for reconstructing phylogenetic trees},
  journaltitle = {Molecular Biology and Evolution},
  year = {1987},
  volume = {4},
  number = {4},
  pages = {406--425},
  doi = {10.1093/oxfordjournals.molbev.a040454}
}

@article{cells2025,
  author = {Bjerregaard, Andreas and Prada-Luengo, I{\~n}igo and Das, Vivek and Krogh, Anders},
  title = {What Do Single-Cell Models Already Know About Perturbations?},
  journaltitle = {Genes},
  year = {2025},
  volume = {16},
  number = {12},
  eid = {1439},
  doi = {10.3390/genes16121439}
}

@inproceedings{bend2026,
  author = {Bjerregaard, Andreas and DeVries, Rachael and Brilli, Dionysia Danai and Antoniadis, Panagiotis and Li, Yan and Krogh, Anders and Boomsma, Wouter and Winther, Ole and Marin, Frederikke Isa},
  title = {{BEND 2.0}: Benchmarking the Capabilities Needed to Design {DNA}},
  shorttitle = {{BEND 2.0}},
  booktitle = {International Conference on Learning Representations (ICLR)},
  year = {2027},
  eprint = {2611.03806},
  eprinttype = {arxiv},
  url = {https://arxiv.org/abs/2611.03806}
}

@inproceedings{joint2026,
  author = {Bjerregaard, Andreas and Winther, Ole},
  title = {Joint Discrete Diffusion},
  booktitle = {International Conference on Learning Representations (ICLR)},
  year = {2027},
  eprint = {2612.29437},
  eprinttype = {arxiv},
  url = {https://arxiv.org/abs/2612.29437}
}

@inproceedings{ragenome2026,
  author = {Marin, Frederikke Isa and Antoniadis, Panagiotis and Brilli, Dionysia Danai and Bjerregaard, Andreas and DeVries, Rachael and Li, Yan and Winther, Ole and Boomsma, Wouter},
  title = {{RAGenome}: Scaling Retrieval-Based Genomic Language Models to Long Contexts},
  booktitle = {International Conference on Learning Representations (ICLR)},
  year = {2027},
  eprint = {2610.11761},
  eprinttype = {arxiv},
  url = {https://arxiv.org/abs/2610.11761}
}

@article{lopez2018deep,
  author = {Lopez, Romain and Regier, Jeffrey and Cole, Michael B and Jordan, Michael I and Yosef, Nir},
  title = {Deep generative modeling for single-cell transcriptomics},
  journaltitle = {Nature Methods},
  year = {2018},
  volume = {15},
  number = {12},
  pages = {1053--1058},
  publisher = {Nature Publishing Group US New York},
  doi = {10.1038/s41592-018-0229-2}
}

@article{luecken2019current,
  author = {Luecken, Malte D. and Theis, Fabian J.},
  title = {Current best practices in single-cell {RNA}-seq analysis: a tutorial},
  journaltitle = {Molecular Systems Biology},
  year = {2019},
  volume = {15},
  number = {6},
  eid = {e8746},
  doi = {10.15252/msb.20188746}
}

@article{packer2019lineage,
  author = {Packer, Jonathan S. and Zhu, Qin and Huynh, Chau and Sivaramakrishnan, Priya and Preston, Elicia and Dueck, Hannah and Stefanik, Derek and Tan, Kai and Trapnell, Cole and Kim, Junhyong and Waterston, Robert H. and Murray, John I.},
  title = {A lineage-resolved molecular atlas of {C. elegans} embryogenesis at single-cell resolution},
  journaltitle = {Science},
  year = {2019},
  volume = {365},
  number = {6459},
  eid = {eaax1971},
  publisher = {American Association for the Advancement of Science},
  doi = {10.1126/science.aax1971}
}

@article{cellxgene_full,
  author = {{CZI Cell Science Program} and Abdulla, Shibla and Aevermann, Brian and Assis, Pedro and Badajoz, Seve and Bell, Sidney M and Bezzi, Emanuele and Cakir, Batuhan and Chaffer, Jim and Chambers, Signe and Cherry, J Michael and Chi, Tiffany and Chien, Jennifer and Dorman, Leah and Garcia-Nieto, Pablo and Gloria, Nayib and Hastie, Mim and Hegeman, Daniel and Hilton, Jason and Huang, Timmy and Infeld, Amanda and Istrate, Ana-Maria and Jelic, Ivana and Katsuya, Kuni and Kim, Yang Joon and Liang, Karen and Lin, Mike and Lombardo, Maximilian and Marshall, Bailey and Martin, Bruce and McDade, Fran and Megill, Colin and Patel, Nikhil and Predeus, Alexander and Raymor, Brian and Robatmili, Behnam and Rogers, Dave and Rutherford, Erica and Sadgat, Dana and Shin, Andrew and Small, Corinn and Smith, Trent and Sridharan, Prathap and Tarashansky, Alexander and Tavares, Norbert and Thomas, Harley and Tolopko, Andrew and Urisko, Meghan and Yan, Joyce and Yeretssian, Garabet and Zamanian, Jennifer and Mani, Arathi and Cool, Jonah and Carr, Ambrose},
  title = {{CZ CELLxGENE} Discover: a single-cell data platform for scalable exploration, analysis and modeling of aggregated data},
  journaltitle = {Nucleic Acids Research},
  year = {2025},
  volume = {53},
  number = {D1},
  pages = {D886--D900},
  publisher = {Oxford University Press},
  doi = {10.1093/nar/gkae1142}
}

@article{siraj2026functional,
  author = {Siraj, Layla and Castro, Rodrigo I. and Dewey, Hannah B. and Kales, Susan and Butts, John C. and Nguyen, Thanh Thanh L. and Kanai, Masahiro and Berenzy, Daniel and Mouri, Kousuke and Wang, Qingbo S. and Fiziev, Petko P. and Tsuo, Kristin and McCaw, Zachary R. and Gosai, Sager J. and Aguet, François and Cui, Ran and Kassam, Irfahan and McRae, Jeremy and Vockley, Christopher M. and Lareau, Caleb A. and Abramov, Sergey and Boystov, Alexandr and Vierstra, Jeff and Okada, Yukinori and Gusev, Alexander and Jones, Thouis R. and Lander, Eric S. and Sabeti, Pardis C. and Finucane, Hilary K. and Reilly, Steven K. and Ulirsch, Jacob C. and Tewhey, Ryan},
  title = {Functional dissection of complex trait variants at single-nucleotide resolution},
  journaltitle = {Nature},
  year = {2026},
  doi = {10.1038/s41586-026-10121-6}
}

@article{castillohair2025atlas,
  author = {Castillo-Hair, Sebastian M. and Yin, Christopher H. and VandenBosch, Leah and Cherry, Timothy J. and Meuleman, Wouter and Seelig, Georg},
  title = {Programming Human Cell Type-Specific Gene Expression via an Atlas of {AI}-Designed Enhancers},
  journaltitle = {bioRxiv},
  year = {2025},
  doi = {10.1101/2025.09.30.679565}
}

@inproceedings{marin2024bend,
  author = {Marin, Frederikke Isa and Teufel, Felix and Horlacher, Marc and Madsen, Dennis and Pultz, Dennis and Winther, Ole and Boomsma, Wouter},
  title = {{BEND}: Benchmarking {DNA} language models on biologically meaningful tasks},
  booktitle = {International Conference on Learning Representations},
  year = {2024},
  url = {https://openreview.net/forum?id=uKB4cFNQFg}
}

@article{landrum2014clinvar,
  author = {Landrum, Melissa J and Lee, Jennifer M and Riley, George R and Jang, Wonhee and Rubinstein, Wendy S and Church, Deanna M and Maglott, Donna R},
  title = {{ClinVar}: public archive of relationships among sequence variation and human phenotype},
  journaltitle = {Nucleic Acids Research},
  year = {2014},
  volume = {42},
  number = {D1},
  pages = {D980--D985},
  publisher = {Oxford University Press},
  doi = {10.1093/nar/gkt1113}
}

@unpublished{illada2026,
  author = {Nie, Shen and Min, Qiyang and Xu, Shaoxuan and Huang, Zihao and Song, Yuxuan and Shan, Yong and Lin, Yankai and Zhao, Wayne Xin and Li, Chongxuan and Wen, Ji-Rong},
  title = {Improved Large Language Diffusion Models},
  year = {2026},
  eprint = {2606.25331},
  eprinttype = {arxiv},
  url = {https://arxiv.org/abs/2606.25331}
}

@unpublished{dream2025,
  author = {Ye, Jiacheng and Xie, Zhihui and Zheng, Lin and Gao, Jiahui and Wu, Zirui and Jiang, Xin and Li, Zhenguo and Kong, Lingpeng},
  title = {{Dream 7B}: Diffusion Large Language Models},
  year = {2025},
  eprint = {2508.15487},
  eprinttype = {arxiv},
  url = {https://arxiv.org/abs/2508.15487}
}

@misc{sdllmmdlm2026,
  author = {{NVIDIA}},
  title = {{SDLLM-MDLM-1.7B-Base}},
  year = {2026},
  url = {https://huggingface.co/nvidia/SDLLM-MDLM-1.7B-Base},
  howpublished = {Model release}
}

@misc{sdllmduo2026,
  author = {{NVIDIA}},
  title = {{SDLLM-Duo-1.7B-Base}},
  year = {2026},
  url = {https://huggingface.co/nvidia/SDLLM-Duo-1.7B-Base},
  howpublished = {Model release}
}

@article{zhao_cgga_2021,
  author = {Zhao, Zheng and Zhang, Ke-Nan and Wang, Qiangwei and Li, Guanzhang and Zeng, Fan and Zhang, Ying and Wu, Fan and Chai, Ruichao and Wang, Zheng and Zhang, Chuanbao and Zhang, Wei and Bao, Zhaoshi and Jiang, Tao},
  title = {Chinese Glioma Genome Atlas ({CGGA}): A Comprehensive Resource with Functional Genomic Data from Chinese Glioma Patients},
  journaltitle = {Genomics, Proteomics \& Bioinformatics},
  year = {2021},
  volume = {19},
  number = {1},
  pages = {1--12},
  doi = {10.1016/j.gpb.2020.10.005}
}

@article{lamanno2018velocity,
  author = {La Manno, Gioele and Soldatov, Ruslan and Zeisel, Amit and Braun, Emelie and Hochgerner, Hannah and Petukhov, Viktor and Lidschreiber, Katja and Kastriti, Maria E. and Lönnerberg, Peter and Furlan, Alessandro and Fan, Jean and Borm, Lars E. and Liu, Zehua and van Bruggen, David and Guo, Jimin and He, Xiaoling and Barker, Roger and Sundström, Erik and Castelo-Branco, Gonçalo and Cramer, Patrick and Adameyko, Igor and Linnarsson, Sten and Kharchenko, Peter V.},
  title = {{RNA} velocity of single cells},
  journaltitle = {Nature},
  year = {2018},
  volume = {560},
  pages = {494--498},
  doi = {10.1038/s41586-018-0414-6}
}

@article{bergen2020velocity,
  author = {Bergen, Volker and Lange, Marius and Peidli, Stefan and Wolf, F. Alexander and Theis, Fabian J.},
  title = {Generalizing {RNA} velocity to transient cell states through dynamical modeling},
  journaltitle = {Nature Biotechnology},
  year = {2020},
  volume = {38},
  pages = {1408--1414},
  doi = {10.1038/s41587-020-0591-3}
}

@article{liberzon_hallmark_2015,
  author = {Liberzon, Arthur and Birger, Chet and Thorvaldsd{\'o}ttir, Helga and Ghandi, Mahmoud and Mesirov, Jill P. and Tamayo, Pablo},
  title = {The Molecular Signatures Database ({MSigDB}) hallmark gene set collection},
  journaltitle = {Cell Systems},
  year = {2015},
  volume = {1},
  number = {6},
  pages = {417--425},
  doi = {10.1016/j.cels.2015.12.004}
}

@inproceedings{lee2023explicit,
  author = {Lee, Yonghyeon and Park, Frank C},
  title = {On explicit curvature regularization in deep generative models},
  booktitle = {Proceedings of 2nd Annual Workshop on Topology, Algebra, and Geometry in Machine Learning (TAG-ML)},
  series = {Proceedings of Machine Learning Research},
  year = {2023},
  volume = {221},
  pages = {505--518},
  publisher = {PMLR},
  url = {https://proceedings.mlr.press/v221/lee23a.html}
}

@article{su2024roformer,
  author = {Su, Jianlin and Ahmed, Murtadha and Lu, Yu and Pan, Shengfeng and Bo, Wen and Liu, Yunfeng},
  title = {{RoFormer}: Enhanced transformer with rotary position embedding},
  journaltitle = {Neurocomputing},
  year = {2024},
  volume = {568},
  eid = {127063},
  doi = {10.1016/j.neucom.2023.127063}
}
\clearpage
\endgroup
\restoregeometry
\fancyhfoffset[LE,RO]{\dimexpr\marginparsep+\marginparwidth\relax}
\ifIncludePapers
\PaperOpening[Foundation models of\\protein sequences:\\A brief overview][32]
 {I}
 {Foundation Models of Protein Sequences: A Brief Overview}
 {\mbox{Andreas Bjerregaard}, \mbox{Peter M\o rch Groth},
  \mbox{S\o ren Hauberg},\\ \mbox{Anders Krogh}, and \mbox{Wouter Boomsma}}
 {\textit{Current Opinion in Structural Biology} (2025)}
 {Review how biological context shapes protein sequence models
  and their use in prediction and design.}

\PaperManuscript{01-protein-foundation-models.pdf}
\PaperOpening[Riemannian\\Generative Decoder]
 {II}
 {Riemannian Generative Decoder}
 {\mbox{Andreas Bjerregaard}, \mbox{S\o ren Hauberg}, and \mbox{Anders Krogh}}
 {\textit{Transactions on Machine Learning Research} (2026)}
 {Learn latent representations on a chosen Riemannian manifold
  so that their geometry reflects the structure of the data.}

\PaperManuscript{02-riemannian-generative-decoder.pdf}
\PaperOpening[RAGenome:\\Scaling Retrieval-Based\\Genomic Language Models\\to Long Contexts][32][7]
 {III}
 {RAGenome: Scaling Retrieval-Based Genomic Language Models to Long Contexts}
 {\mbox{Frederikke Isa Marin}, \mbox{Panagiotis Antoniadis},
  \mbox{Dionysia Danai Brilli}, \mbox{Andreas Bjerregaard}, \mbox{Rachael DeVries}, \mbox{Yan Li},
  \mbox{Ole Winther}, and \mbox{Wouter Boomsma}}
 {Accepted at \textit{ICLR 2027} (earlier version at \textit{\lf{ML4Molecules} Workshop}, NeurIPS 2026)}
 {Enable efficient genomic language models to capture both long-range
  relationships within DNA sequences and evolutionary relationships between species.}

\PaperManuscript{03-ragenome.pdf}
\PaperOpening[Joint Discrete\\Diffusion]
 {IV}
 {Joint Discrete Diffusion}
 {Andreas Bjerregaard and Ole Winther}
 {Accepted at \textit{ICLR 2027}}
 {Learn an efficient joint distribution over missing tokens to improve
  the speed and quality of diffusion language models.}

\PaperManuscript{04-joint-discrete-diffusion.pdf}
\PaperOpening[What Do Single-Cell\\Models Already Know\\About Perturbations?][38]
 {V}
 {What Do Single-Cell Models Already Know About Perturbations?}
 {\mbox{Andreas Bjerregaard}, \mbox{I\~nigo Prada-Luengo}, \mbox{Vivek Das}, and \mbox{Anders Krogh}}
 {\textit{Genes} (2025)}
 {Determine what information about perturbations is already present
  in trained single-cell models and whether it corresponds to observed cellular changes.}

\PaperManuscript{05-single-cell-perturbations.pdf}
\PaperOpening[BEND~2.0:\\Benchmarking the\\Capabilities Needed\\to Design DNA][34][7]
 {VI}
 {BEND 2.0: Benchmarking the Capabilities Needed to Design DNA}
 {\mbox{Andreas Bjerregaard}, \mbox{Rachael DeVries}, \mbox{Dionysia Danai Brilli},
  \mbox{Panagiotis Antoniadis}, \mbox{Yan Li}, \mbox{Anders Krogh}, \mbox{Wouter Boomsma},
  \mbox{Ole Winther}, and \mbox{Frederikke Isa Marin}}
 {Accepted at \textit{ICLR 2027}}
 {Test whether genomic models have the predictive capabilities needed
  to select DNA sequences that produce a desired biological response.}

\PaperManuscript{06-dna-design-benchmark.pdf}

\fi
\clearpage\thispagestyle{empty}
\vspace*{\fill}
\noindent{\displayfont\fontsize{22}{25}\selectfont Colophon\par}
\vspace{5mm}
\noindent{\small
This thesis was typeset in \LaTeX{} with the
{\fontsize{8.8}{11}\selectfont
 {\fontspec{IBMPlexSans-Medium.otf}[Scale=0.84,LetterSpace=1.0]\color{ink}nordic}%
 \kern.02em%
 {\sffamily\addfontfeatures{LetterSpace=1.0}\color{accent}thesis}}
template. The main text is set in EB Garamond, a digital revival based on
the Egenolff--Berner specimen of 1592, whose roman and italic letterforms
derive from Claude Garamont (c.~1510--1561) and Robert Granjon
(c.~1513--1590). Figures and labels are set in IBM Plex Sans, and
diagrams were prepared with TikZ and Python. Generative AI was used for
brainstorming and composing during the preparation of this thesis.\par}
\vspace{4mm}
\noindent{\small
The engraving on the cover and title page depicts Christian III, who
re-established the University of Copenhagen after the Reformation in 1537.
The seal bears the founding year, 1479, and was redrawn by Kontrapunkt in 2000.\par}
\vspace{6mm}
\noindent{\fontsize{9}{11}\selectfont\color{muted}Copenhagen, November 2026 (updated December 2026)\par}
\vspace*{10mm}

\fi
\end{document}